\documentclass[10pt,twocolumn,letterpaper]{article}

\usepackage[pagenumbers]{cvpr} 
\usepackage{amsthm}

\newtheorem{definition}{Definition}
\newtheorem{lemma}{Lemma}

\newtheorem{remark}{Remark}
\newtheorem{assumption}{Assumption}

\newcommand\E{\mathbb E}

\newcommand\cC{\mathcal C}
\newcommand\cN{\mathcal N}
\newcommand\cF{\mathcal F}
\newcommand\cA{\mathcal A}
\usepackage{amssymb}

\usepackage{placeins}

\usepackage{algorithm}
\usepackage{bbm}
\usepackage{algorithmic}
\usepackage{colortbl}
\usepackage{fontawesome5}
\definecolor{cvprblue}{rgb}{0.21,0.49,0.74}
\definecolor{rowhl}{gray}{0.92}
\usepackage[pagebackref,breaklinks,colorlinks,allcolors=cvprblue]{hyperref}
\usepackage{thm-restate}

\def\confName{CVPR}
\def\confYear{2027}

\title{Just Add Noise: Renoise-Denoise is a Universal Primitive for Generative Control}

\author{Emile Anand$^*$\\
Google Research \& Georgia Tech\\
{\tt\small emile@gatech.edu}
\and
Sarah Liaw$^*$\\
Harvard University\\
{\tt\small sliaw@g.harvard.edu}
\and
Richard Hoffmann\\
Caltech\\
{\tt\small rhoffman@caltech.edu}
\and {} \\ {} \\ {}
\and
Jan van den Brand\\
Georgia Tech\\
{\tt\small vdbrand@gatech.edu}
\and
Jacob Abernethy\\
Google Research \& Georgia Tech\\
{\tt\small abernethyj@google.com}
}

\begin{document}
\twocolumn[{
\renewcommand\twocolumn[1][]{#1}
\maketitle

\begin{center}
    \captionsetup{type=figure}
    \includegraphics[width=\textwidth]{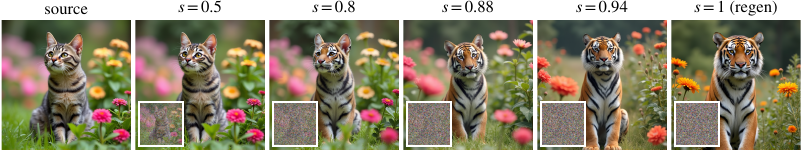}
    \captionof{figure}{\textbf{Just add noise.} Renoise-denoise (RD) corrupts an existing sample to $x_s=(1-s)x+s\epsilon$ (insets) and resumes sampling under the new condition ``a photograph of a tiger sitting in a flower garden''. Columns are separate runs with a shared $\epsilon$. At $s=0.8$-$0.88$ the output is a tiger with the source's pose and background, although $x_s$ looks almost like pure noise. Regeneration ($s=1$) loses the source.}
    \label{fig:cat2tiger}
\end{center}
}]

\begin{abstract}
    Pretrained diffusion and flow models typically generate every sample from noise, even when an existing one already satisfies much of a new condition. In this work, we study \emph{generative control}, the problem of updating a sample so that it meets a new condition while staying close to the original. We propose a simple training-free procedure that addresses this problem across modalities: partially corrupt the sample, then resume sampling under the new condition with the same pretrained model. Here, the amount of corruption balances accuracy to the new condition against faithfulness to the original sample. We analyze this process with tools from optimal transport and characterize the tradeoff between target accuracy and source faithfulness. We show how nested corruption channels reduce the divergence between source and target distributions, giving an explanation for the role of the noise level. Finally, our experiments, which sweep across image, video, and language generation, and robotic policy steering, show how pretrained generators can reuse existing samples across tasks and modalities, demonstrating the effectiveness of renoise-denoise for generative control.\footnote{\begin{tabular}[t]{@{}l@{}}
        \href{https://sarahliaw.github.io/renoise-denoise/}{\faGlobeAmericas~\textbf{Website:}~\nolinkurl{sarahliaw.github.io/renoise-denoise}}\\
        \href{https://github.com/emiletimothy/renoise-denoise}{\faGithub~\textbf{Code:}~\nolinkurl{github.com/emiletimothy/renoise-denoise}}
    \end{tabular}}\looseness=-1
\end{abstract}

\section{Introduction}

Pretrained diffusion and flow models generate images, videos, text, and action sequences by transporting noise to data under a given condition. In most pipelines each condition is handled in isolation: a condition is specified and a sample is drawn from noise. However, many uses of these models begin with a sample that already exists. For instance, in interactive image generation, successive instructions may require changing an object's appearance while preserving its composition and previous changes~\cite{Zhang2023MagicBrush,hertz2022prompt}.  Similarly, in videos, a new visual style might be needed while its motion stays the same, and in language generation, a paragraph may need a different tone while its content stays the same. Likewise, in robotic planning, new observations or execution errors may require updating a trajectory while keeping useful actions ~\cite{zhou2023adaptiveonline,janner2022diffuser,liu2026pi0eqmequilibriummatchingclosedloop}. Importantly, in each of these settings, sampling again from noise satisfies the new condition but  discards parts of the existing sample that were already correct, while paying the full cost of generation for what is often a small change~\citep{Zhang2023MagicBrush,zhou2023adaptiveonline}.

Diffusion and flow models learn generative dynamics that transport a shared noise prior to different conditional data distributions \cite{ho2020denoisingdiffusionprobabilisticmodels,lipman2023flowmatchinggenerativemodeling,song2021scorebasedgenerativemodelingstochastic}. At inference time, standard samplers generate each output independently from noise, offering limited control over the correspondence between samples under different conditions \cite{vargas2023denoisingdiffusionsamplers,zhang2024diffusiongenerativeflowsamplers}. Although the target distribution specifies which outputs are valid, it unfortunately does not determine \emph{which properties of a particular source sample should be preserved} \cite{kurtz2026generativepredictivecontrolflow,zhang2026generative}.   We refer to this problem as \textbf{generative control}, where conditional generation must account for both the target distribution and the state of an existing sample. 

In this setting, a pretrained model has produced a sample $X$ under a condition $c$, the condition changes to $c'$, and a controller must return a new sample $X'$ using only the pretrained model (\S\ref{sec: renoise-denoise}). The controller is judged on two criteria. In particular, the output should be \emph{accurate}, meaning that it is distributed like a sample for $c'$, and \emph{faithful}, meaning that it stays close to $X$. However, these criteria have some tension and present a natural tradeoff, since regenerating from noise is accurate but discards $X$, whereas returning $X$ unchanged is faithful but ignores $c'$. Swapping the condition partway through the trajectory is a middle ground, but the model must then continue from states that it did not encounter under $c'$ during training, and the output can keep features that the new condition excludes.

SDEdit~\cite{meng2022sdeditguidedimagesynthesis} demonstrated an approach to this problem for image editing by adding noise to an existing image and running target-conditioned denoising from an intermediate timestep. Related methods in language editing~\cite{reid2022diffuserdiscretediffusioneditbased,lee2025editextcontrollablecoarsetofinetext} and diffusion-based planning~\cite{janner2022diffuser} also reuse pretrained generative models through partial corruption and conditional resampling. However, the corruption level directly affects the distribution of revised samples. Too little corruption may preserve information that conflicts with the new condition, while too much may remove information that should remain unchanged. Understanding this tradeoff requires characterizing how the intermediate noisy distributions affect the accuracy of the resulting revision.

In this work, we study renoise-denoise, a simple universal controller for generative control. Given an existing sample $X$ and a target condition $c'$, we partially corrupt $X$ with a renoising strength $s\in[0,1]$, and run the pretrained sampler under $c'$ from the corresponding noise level to the end. Here, $s=0$ returns $X$ unchanged, and $s=1$ regenerates it from noise. This procedure requires no additional training, allows the same model to perform revisions ranging from small changes to full regeneration, and only costs a fraction $s$ of a full generation.  The only property renoise-denoise needs is that heavier corruption can be reached by further corrupting a lightly corrupted sample. We show that Gaussian noise has this property for images, video latents, and action sequences, while token masking has it for masked diffusion language models.

To characterize this, we analyze how corruption changes the distributional mismatch between source and target conditions. Under nested corruption channels, increasing the corruption level contracts the KL divergence between their intermediate noisy distributions. We relate this intermediate divergence to the accuracy of the revised output distribution under ideal generative dynamics, characterizing the accuracy-faithfulness tradeoff of renoise-denoise. Under some mild regularity assumptions on the target distribution, we show that no controller can make both errors small unless the source and target distributions are close in Wasserstein distance. Finally, by showing that the rate at which additional noise improves accuracy is the expected disagreement between the model's velocity fields under $c$ and $c'$ at the renoised point, we give a theoretical basis to choose the renoising strength  according to the desired target accuracy and faithfulness to the source.

We evaluate renoise-denoise with off-the-shelf models in four settings: text-to-image generation with FLUX.1~\citep{labs2025flux1kontextflowmatching}, text-to-video generation with LTX-Video~\citep{hacohen2024ltxvideorealtimevideolatent}, language generation with the masked diffusion model LLaDA~\citep{nie2025largelanguagediffusionmodels}, and robot policy steering with a diffusion policy~\citep{chi2024diffusionpolicyvisuomotorpolicy}. We discuss how task-specific verifiers can select the corruption level based on target satisfaction and faithfulness to the source. Our contributions are as follows:
\begin{itemize}\item \textbf{Framework.} We formalize generative control and define renoise-denoise for any pretrained flow model and nested corruption channel, showing that existing image and text editing procedures arise as special cases.
\item \textbf{Theory.} We characterize the accuracy-faithfulness tradeoff of renoise-denoise, and derive a training-free rule for the renoising strength from the model's velocity field.  
\item \textbf{Language.} We extend renoise-denoise to masked diffusion language models through the erasure channel.
\item \textbf{Video and robotics.} We apply the procedure to video generation and to robot policy steering, where a change of task becomes a renoise-denoise step on the current plan.
\end{itemize}

\noindent We do not aim to outperform editors designed for a single modality. Rather, our goal is to show that one procedure (with one parameter whose role the analysis explains) applies universally to images, video, text, and robot plans. More fundamentally, we show that pretrained models support a broader class of test-time transformations beyond one-shot generation, enabling existing samples to adapt to new objectives through their learned generative dynamics.

\subsection{Related Work}

\textbf{Flow matching and transport between distributions.}
Flow matching and rectified flow learn an ordinary differential equation (ODE) that transports a base distribution, usually Gaussian noise, to a data distribution~\citep{lipman2023flowmatchinggenerativemodeling,liu2022flowstraightfastlearning,lipman2024flow}. Stochastic interpolants extend this construction to transport between arbitrary pairs of distributions \cite{albergo2023buildingnormalizingflowsstochastic,albergo2025stochasticinterpolantsunifyingframework, negrel2026multitasklearningstochasticinterpolants}. OT-CFM uses optimal transport couplings to obtain straighter paths~\citep{tong2024improvinggeneralizingflowbasedgenerative}, and Schr\"odinger bridge methods learn stochastic transports between prescribed marginals~\citep{shi2023diffusionschrodingerbridgematching,liu2024generalized}, including between image domains with a pretrained latent diffusion model~\citep{kim2024latentschrodingerbridgeprompting}. While a direct transport from $p_c$ to $p_{c'}$ would address the accuracy side of generative control, it must be learned for each pair of conditions or computed from the model at additional cost. Renoise-denoise instead reuses the noise-to-data path that the pretrained model already follows. We use optimal transport as an analytic tool, showing that the Wasserstein distance between conditional distributions governs both how much noise renoise-denoise needs and the best tradeoff that any controller can achieve.

\textbf{Training-free image editing.} 
Most training-free methods for adapting an existing sample were developed for images. SDEdit corrupts an input image to an intermediate noise level and denoises it with a pretrained score model~\citep{meng2022sdeditguidedimagesynthesis}. Its authors observe that the noise level trades realism against faithfulness to the input, and they bound how far the output moves from the input. That bound concerns faithfulness. VENUS further shows that noise inversion can be used to preserve fidelity in unedited regions ~\citep{vo2026venusvisualeditingnoise}. On top of this, our analysis adds to the accuracy side, shows how the two sides combine, and that a tradeoff of this kind is unavoidable. Other methods manipulate cross-attention maps~\citep{hertz2022prompt}, optimize the image with differences between denoising estimates~\citep{hertz2023delta}, alter the reverse diffusion iterations by sampling unmasked regions ~\citep{lugmayr2022repaintinpaintingusingdenoising}, invert the image under rectified flow dynamics with an optimal control correction~\citep{rout2024semanticimageinversionediting}, or integrate an inversion-free ODE between the source and target conditionals~\citep{kulikov2025floweditinversionfreetextbasedediting}. Blended Diffusion combines text guidance with spatial blending of noised source-image information ~\citep{Avrahami_2022}. Instruction-based editors are instead fine-tuned on paired data such as MagicBrush~\citep{Zhang2023MagicBrush}. These methods are designed for image models, and several depend on a particular architecture. Renoise-denoise uses only the sampler, applies to any nested corruption channel, and comes with a rule for setting its single parameter.

\textbf{Partial corruption in other modalities.} Corruption followed by conditional reconstruction also appears outside images. For text, DiffusER generates and modifies sequences through discrete edit operations~\citep{reid2022diffuserdiscretediffusioneditbased}, and EdiText applies SDEdit-style noising to continuous text embeddings~\citep{lee2025editextcontrollablecoarsetofinetext}. Masked diffusion language models corrupt text by erasing tokens and learn to reconstruct them~\citep{sahoo2024simpleeffectivemaskeddiffusion,nie2025scalingmaskeddiffusionmodels,nie2025largelanguagediffusionmodels, kim2025anyorderflexiblelengthmasked}, which gives a discrete channel on which renoise-denoise acts directly. For video, TokenFlow propagates edits made by a pretrained image model across frames through inverted diffusion features~\citep{geyer2023tokenflowconsistentdiffusionfeatures}, and self-refining video sampling uses a pretrained video model to refine latents with iterative noise perturbations ~\citep{jang2026selfrefiningvideosampling}. In planning, Diffuser warm-starts replanning by partially noising the previous trajectory and denoising it again~\citep{janner2022diffuser}, and later work decides online when and how much to replan~\citep{zhou2023adaptiveonline}. These methods share the renoise-denoise structure but were developed and analyzed separately. We give them a common formulation and a common account of how the corruption level determines the result.

\textbf{Generative control and policy steering.} Diffusion Policy~\citep{chi2024diffusionpolicyvisuomotorpolicy, ren2024diffusionpolicypolicyoptimization} and Guided Flows~\citep{zheng2023guidedflowsgenerativemodeling} established diffusion and flow models as generators of action sequences and plans. \citet{zhang2026generative} formulate robotic control as optimization with a time-unconditional flow model, action learning studies generative control through reusable trajectory-level objectives for path inference~\citep{liaw2026actionlearningscientificsimulations}, and Diffusion-ES reuses partially noised trajectories for gradient-free planning ~\citep{yang2024diffusionesgradientfreeplanningdiffusion}. We adopt the term generative control from this line of work and use it for any setting in which a pretrained generator must update an existing sample after its condition changes. In robotics this setting is policy steering, where the plan under execution is the state and a new instruction or observation is the new condition. Guidance methods modify the sampling dynamics during generation from noise~\citep{zheng2023guidedflowsgenerativemodeling,fan2025cfgzeroimprovedclassifierfreeguidance,shi2023diffusionschrodingerbridgematching, petrović2026globaltransportcouplingsclassifierfree}. They are complementary to renoise-denoise, which changes where sampling starts.

\section{The Renoise-Denoise Framework}
\label{sec: renoise-denoise}
Let $\mathcal X=\mathbb R^d$ be the space in which the generator operates (pixel space, or the latent space of a VAE for latent models). Let $v_\theta:\mathcal X\times[0,1]\times \mathcal C\to \mathcal X$ be a pretrained conditional flow-matching velocity field. The generative ODE is given by\looseness=-1
\[\frac{\mathrm dx_t}{\mathrm dt} = v_\theta(x_t, t, c),\]
with $x_0\sim \mathcal N(0,I)$ and $t\in[0,1]$, where $c\in\mathcal C$ is a conditioning signal (such as a text prompt, label, measurement, etc.). Let $\Phi_{t\to 1}^c$ be the flow map from time $t$ to time $1$, denote $G_\theta(z,c):= \Phi_{0\to 1}^c(z)$ for the generator, and denote the model's conditional distribution via $p_c := \mathrm{law}(G_\theta(z,c))$ with $z\sim \mathcal N(0,I)$. We let $\mathrm{Enc}:\mathcal C\to \mathbb R^m$ be the condition encoder (e.g., a CLIP or T5 text encoder), and for two conditions $(c,c')$ we write $\delta e_{c\to c'} := \mathrm{Enc}(c') - \mathrm{Enc}(c)$.

\begin{algorithm}
    \caption{Renoise-Denoise update} \begin{algorithmic}
    \REQUIRE pretrained velocity field $v_\theta$ (or denoiser), renoising channel $K_s$, source sample $X$, target condition $c'$, and renoising strength $s\in[0,1]$
    \STATE \textbf{Renoise:} $Y\!\sim\! K_s(X,\cdot)$ \quad Gaussian: $Y\!=\!(1-s)X\!+\!s\epsilon$
    \STATE \textbf{Denoise:} run the sampler for $c'$ from flow time $1-s$ on $Y$ via the  ODE: $\dot x_t = v_\theta(x_t,t,c')$, with $x_{1-s}=Y$,
    \RETURN $X' = \Phi_{1-s\to 1}^{c'}(Y)$
    \end{algorithmic}\label{algorithm: renoise-denoise edit}
\end{algorithm}

\noindent \textbf{Conditional flow matching.} Given a coupling $(x_0,x_1)$ of $\mathcal N(0,I)$ and $p_c$, the linear path $x_t = (1-t)x_0 + tx_1$ has conditional velocity $x_1 - x_0$, and flow matching \cite{lipman2023flowmatchinggenerativemodeling,liu2022flowstraightfastlearning}  learns $v_\theta$ by minimizing the loss $\mathcal L_{\rm CFM}$ given by 
\[\mathcal L_{\rm CFM}(\theta) = \mathbb E_{t,x_0,x_1}\|v_\theta(x_t,t,c) - (x_1 - x_0) \|^2,\]
whose minimizer is the marginal velocity $v^*(x,t|c) = \mathbb E[x_1 - x_0 | x_t = x]$, whose flow carries $\mathcal N(0,I)$ to $p_c$ \cite{lipman2023flowmatchinggenerativemodeling}. Since $x_1 = x_t + (1-t)(x_1-x_0)$, the model has a prediction \[\hat x_1(x,t,c) = x+(1-t)v_\theta(x,t,c) \approx \mathbb E[x_1|x_t=x],\] which is its best estimate of the clean sample consistent with $c$ given the current state $x$. We note that the same framework can be used to bridge any two arbitrary distributions. \looseness=-1

\noindent \textbf{Notation.} Let $t\in[0,1]$ be the flow time (where $t=0$ is noise, and $t=1$ is data), and let $s\in[0,1]$ be the renoising strength of a single step, where $s=0$ keeps the sample and $s=1$ replaces it with noise. For the linear interpolant, renoising to level $s$ lands at flow time $t=1-s$. We use $c$ to denote the source condition with model distribution $p_c$, and $c'$ to denote the target condition where $X\sim p_c$ is the source sample and $X'$ is the updated one.

\subsection{Generative Control}
In conditional generation, the goal is to sample from $p_{c'}$, but the goal of generative control is broader: in this setting, the model already produced a sample $X$ under a condition $c$, and when the condition changed to $c'$, the sample must follow while staying close to where it was, mirroring the classic convex body chasing problem \cite{friedman1993convex,sellke2021chasingconvexbodiesoptimally} in online learning.

\begin{definition}
    [Generative control] A generative control problem consists of a pretrained conditional model with laws $(p_c)_{c\in\mathcal C}$, a current state $X\sim p_c$, and a new condition $c'$. A \emph{controller} is a (possibly stochastic) map $u$ that returns $X'=u(X,c')$, and it may query the pretrained model but not retrain it. A controller here is judged on the errors:
\begin{itemize}
    \item \textbf{Accuracy:} does $X'$ look like a sample for $c'$? We measure the accuracy error via $\mathcal A(u) = D_{\mathrm{KL}}(\mathrm{law}(X') \| p_{c'})$, and
    \item \textbf{Faithfulness:} how far did the state move? We measure the lack of faithfulness via $\mathcal F(u) =\mathbb E\| X' - X\|_2^2$.
\end{itemize}
\end{definition}
\noindent Under this lens, a full conditional generation is the case in which faithfulness is ignored: the best controller would discard $X$ and sample afresh from $p_{c'}$, which gives $\mathcal A=0$ but at a large $\mathcal F$. Further, generating a sample from $p_{c'}$ given a sample in $p_c$ might be infeasible since the pretrained models are typically trained on pairs from noise to distribution, rather than on the bridges between $c$ and $c'$, and since the interpolants are unlikely to have been seen during training, this approach would lead to a small $\mathcal F$ but large $\mathcal A$. Thus, the challenge is to satisfy both these conditions.

\subsection{Renoising Channels}
\begin{definition}[Renoising kernel and noised marginal]\label{def: renoising kernel}
For $s\in[0,1]$, the Gaussian renoising kernel $K_s$ maps $x$ to $x_s = (1-s) x + s\epsilon$, for $\epsilon\sim \mathcal N(0,I)$. For a distribution $\mu$ on $\mathcal X$, write $\mu K_s:= \mathrm{law}((1-s)X + s\epsilon)$ with $X\sim \mu$ independently of $\epsilon$. We call $p_c K_s$ the \emph{noised source marginal} and $p_{c'} K_{s}$ the \emph{target marginal} at  renoising strength $s$.
\end{definition}

\noindent We generalize the Gaussian kernel in Def.~\ref{def: renoising kernel} to nested renoising channels by using the fact that RD only needs it to be the case that heavier noise can be reached by noising a lightly noised sample further.

\begin{definition}
    [Nested renoising channel] A family of Markov kernels $(K_s)_{s\in[0,1]}$ on a sample space is a \emph{nested renoising channel} if $K_0$ is the identity, $K_1(x,\cdot)$ is a fixed reference law not depending on $x$, and for all $0\leq s\leq s'\leq 1$, there is a Markov kernel $L_{s\to s'}$ with $K_{s'} = K_s L_{s\to s'}$.
\end{definition}

\noindent The channels we consider in this paper are the Gaussian kernel of \cref{def: renoising kernel} (images, video, robot plans), the erasure channel of masked diffusion LMs (nested by erasing surviving tokens again with probability $\frac{s'-s}{1-s}$), and temporally correlated Gaussian noise on trajectories.

\cref{algorithm: renoise-denoise edit} uses that for the linear interpolant with independent coupling, $p_{c'} K_s$ is exactly the marginal at flow time $t=1-s$ of the probability path that $v_\theta(\cdot,\cdot,c')$  is trained to follow. Renoising with strength $s$ therefore gives a valid starting point for denoising under $c'$ precisely to the extent that $p_c K_s$ matches $p_{c'} K_s$. Moreover, we remark that the update is also cheap: on a uniform timestep grid, it costs an $s$ fraction of the NFEs of full generation, with $s=1$ recovering regeneration and $s=0$ returning $X$ unchanged. This suggests that the quality of a renoise-denoise update is governed by the gap between $p_c K_s$ and $p_{c'} K_s$.

\begin{restatable}[Accuracy-faithfulness tradeoff]{thm}{accuracyfaithfulnesstradeoff}
\label{thm:main-tradeoff}
Let $X\sim p_c$ with $m_2:=\E\|X\|^2$, and let $X'$ be the output of \cref{algorithm: renoise-denoise edit} with the Gaussian kernel at strength $s\in(0,1]$. Under Assumptions \ref{ass: exact model} and \ref{ass: bounded velocity}, we have that
\[\mathcal A(s) \leq \min\Big\{D_{\rm KL}(p_c\|p_{c'}),\ \tfrac{(1-s)^2}{2s^2}\,W_2^2(p_c,p_{c'})\Big\},\]
and $\mathcal A(s)$ is nonincreasing in $s$. Moreover, $\mathcal F(s)\leq s^2K^2$ with $K:=\sqrt{m_2+d}+B$.
\end{restatable}
We give the proof in Appendix \ref{sec: analyzing renoise-denoise via faithfulness-accuracy tradeoff}.
We show that the mismatch shrinks monotonically in $s$ for any nested channel, which covers token erasure, which together with a faithfulness bound gives the tradeoff of Theorem \ref{thm:main-tradeoff}, a lower bound for any controller, and a probe for choosing $s$.

\section{Generative Control of Images}
\label{sec:image}

Images are a natural setting for evaluating renoise-denoise, building on existing editing methods such as SDEdit~\citep{meng2022sdeditguidedimagesynthesis}. We instantiate our framework with the Gaussian renoising channel of \cref{def: renoising kernel}, the forward process of pretrained image diffusion and flow models, and study how the renoising strength controls the accuracy-faithfulness tradeoff.

\begin{figure}[t]
    \centering
    \includegraphics[width=\linewidth]{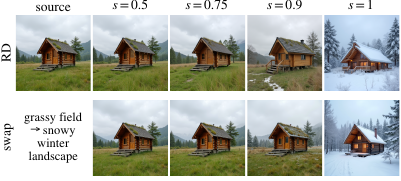}
    \includegraphics[width=\linewidth,trim=0 0 0 152.2,clip]{figures-image2/fig_swap_vs_rd.pdf}
    \caption{\textbf{Renoise-denoise (RD) vs.\ naive conditioning swap.} RD renoises the finished source to strength $s$, while the swap continues the source trajectory from the same noise level under $c'$. Both regenerate at $s=1$.}
    \label{fig:image-swap}
\end{figure}

\noindent \textbf{Setup.} We use FLUX.1-dev~\citep{labs2025flux1kontextflowmatching,rombach2022highresolutionimagesynthesislatent}, a pretrained flow-matching text-to-image model, at $512\times512$ with a 28-step Euler schedule and guidance scale $3.5$. Given a source $x$ generated under $c$, renoise-denoise denoises $x_s$ for the remaining steps under $c'$, e.g., $24$ of $28$ steps at $s=0.9$.

We evaluate $39$ prompt pairs over \emph{attribute}, \emph{style}, \emph{subject}, and \emph{scene} updates (Appendix~\ref{app:image}). We compare renoise-denoise with regeneration ($s=1$) and the conditioning swap (Fig.~\ref{fig:image-swap}), which follows the source trajectory under $c$ to the matching noise level and then continues under $c'$.

We evaluate the accuracy-faithfulness tradeoff of Theorem~\ref{thm:main-tradeoff} using CLIP ViT-L/14 text-image similarity to $c'$ for accuracy and LPIPS to the source for faithfulness. We call an output \emph{successful} if it is closer to $c'$ than to $c$ under CLIP.

\subsection{Results}

\begin{figure*}[t]
    \centering
    \begin{tabular}{@{}c@{\hspace{1pt}}c@{}}
    \multicolumn{2}{c}{\footnotesize neutral $\to$ smile}\\[-2pt]
    \includegraphics[width=0.096\textwidth]{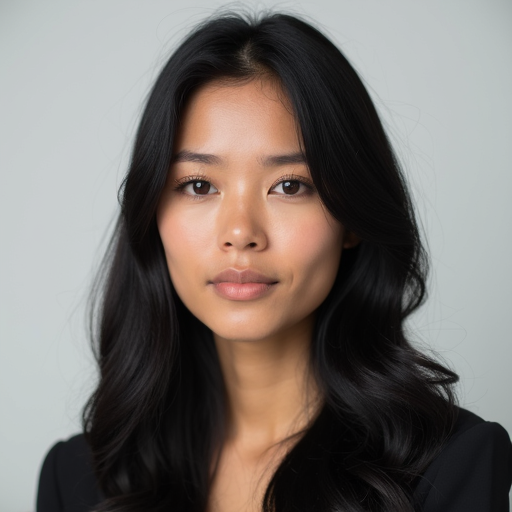} &
    \includegraphics[width=0.096\textwidth]{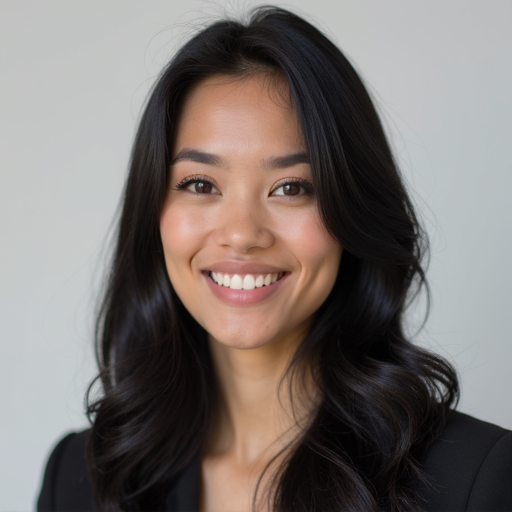}\\[-3pt]
    \footnotesize source & \footnotesize $s=0.85$
    \end{tabular}\hfill
    \begin{tabular}{@{}c@{\hspace{1pt}}c@{}}
    \multicolumn{2}{c}{\footnotesize photo $\to$ anime}\\[-2pt]
    \includegraphics[width=0.096\textwidth]{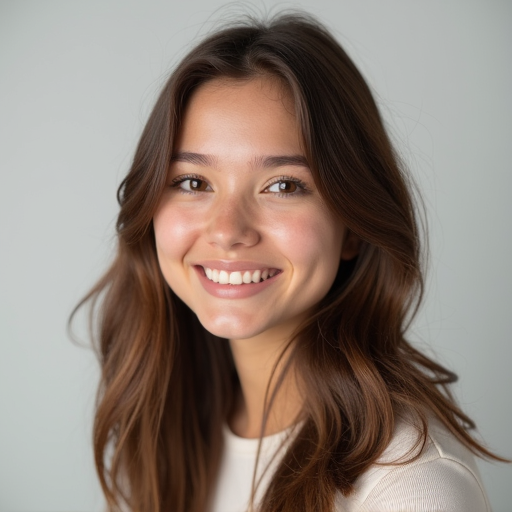} &
    \includegraphics[width=0.096\textwidth]{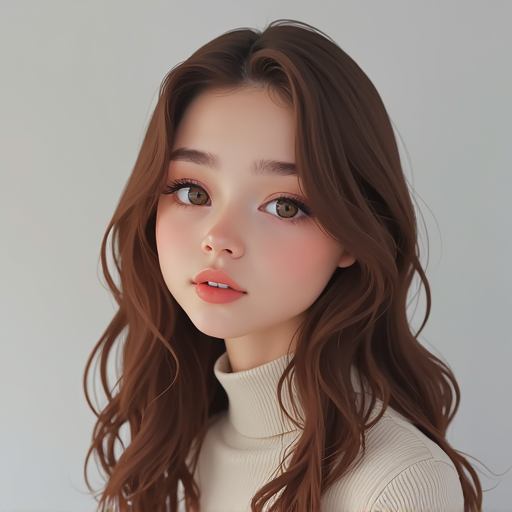}\\[-3pt]
    \footnotesize source & \footnotesize $s=0.9$
    \end{tabular}\hfill
    \begin{tabular}{@{}c@{\hspace{1pt}}c@{}}
    \multicolumn{2}{c}{\footnotesize cat $\to$ fox}\\[-2pt]
    \includegraphics[width=0.096\textwidth]{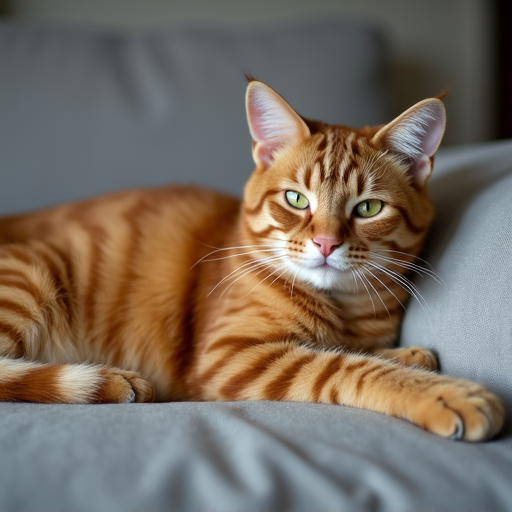} &
    \includegraphics[width=0.096\textwidth]{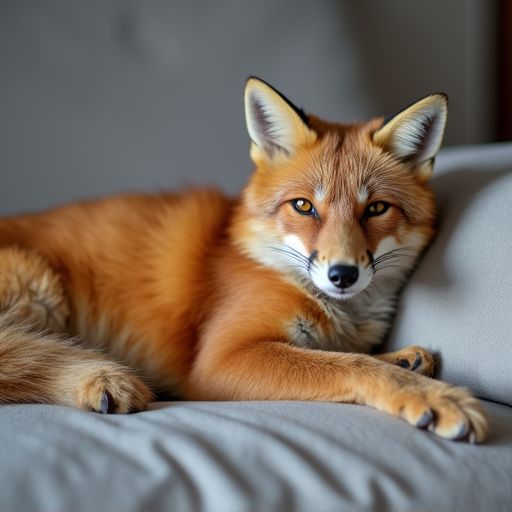}\\[-3pt]
    \footnotesize source & \footnotesize $s=0.8$
    \end{tabular}\hfill
    \begin{tabular}{@{}c@{\hspace{1pt}}c@{}}
    \multicolumn{2}{c}{\footnotesize sailboat $\to$ submarine}\\[-2pt]
    \includegraphics[width=0.096\textwidth]{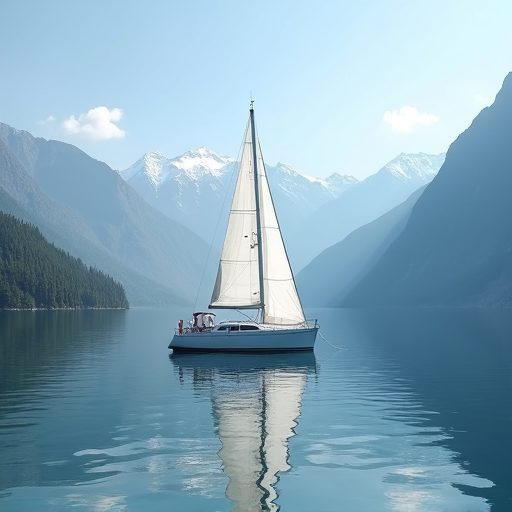} &
    \includegraphics[width=0.096\textwidth]{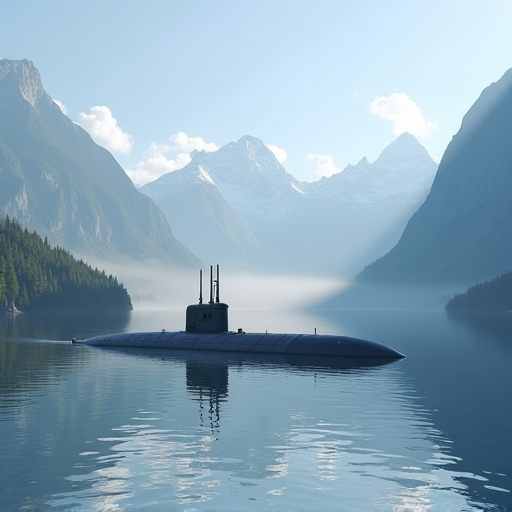}\\[-3pt]
    \footnotesize source & \footnotesize $s=0.88$
    \end{tabular}\hfill
    \begin{tabular}{@{}c@{\hspace{1pt}}c@{}}
    \multicolumn{2}{c}{\footnotesize grass $\to$ beach}\\[-2pt]
    \includegraphics[width=0.096\textwidth]{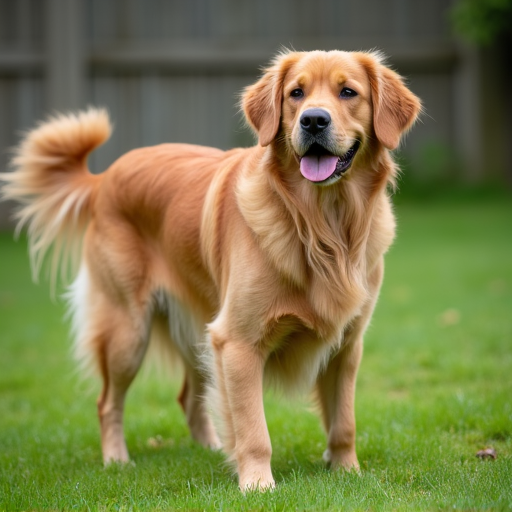} &
    \includegraphics[width=0.096\textwidth]{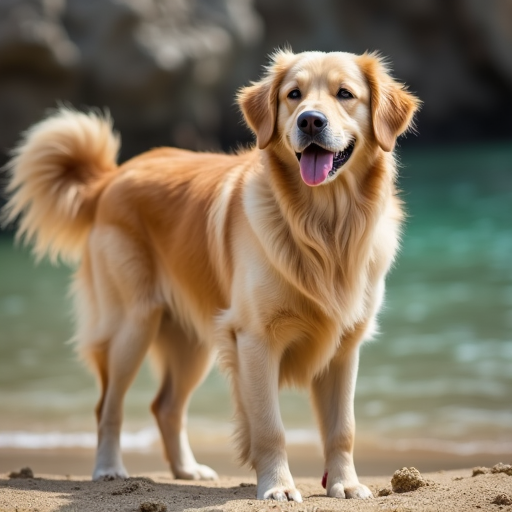}\\[-3pt]
    \footnotesize source & \footnotesize $s=0.94$
    \end{tabular}
    \caption{\textbf{Updates at low renoising strengths.} RD applies attribute, style, subject, and scene updates while keeping the identity, pose, and layout of the source. These strengths are below the $s^\ast$ selected by Algorithm~\ref{algorithm: backtracking choice of the renoising strength} at $\lambda=10^{-3}$ (Table~\ref{tab:image-examples}). Full sweeps are in Figs.~\ref{fig:image-all-a}-\ref{fig:image-all-d}.}
    \label{fig:image-pairs}
\end{figure*}

Fig.~\ref{fig:cat2tiger} shows how the output changes as the renoising strength grows. The pretrained model recovers much of the source structure from a heavily corrupted input, so renoise-denoise keeps information from an existing sample while adapting it to $c'$. Fig.~\ref{fig:image-pairs} shows that low strengths suffice across all update types, without regenerating the image.

Over all pairs, CLIP similarity to $c'$, the success rate, and LPIPS increase with $s$ (Table~\ref{tab:image-sweep}). At $s=0.94$, $68\%$ of updates succeed at LPIPS $0.45$, compared with $0.66$ for regeneration. The required strength depends on the \emph{condition gap}, from $s\approx0.88$ for subject to $s\approx0.93$ for scene updates, as predicted by Theorem~\ref{thm:main-tradeoff}. With $\lambda=10^{-3}$, Algorithm~\ref{algorithm: backtracking choice of the renoising strength} selects $s^\ast=0.95$ on average with a $78\%$ success rate, and a larger $\lambda$ selects smaller strengths (Lemma~\ref{lemma: structure rules}).
Fig.~\ref{fig:image-swap} compares renoise-denoise with the conditioning swap. At matched LPIPS, the swap reaches a slightly higher CLIP similarity to $c'$ ($+0.014$, Table~\ref{tab:image-tiers}). However, the swap requires the source's sampling trajectory and initial noise, while renoise-denoise only needs the finished sample.

\section{Generative Control of Video}
\label{sec:video}

\begin{figure} [t]
    \centering
    \includegraphics[width=1\linewidth]{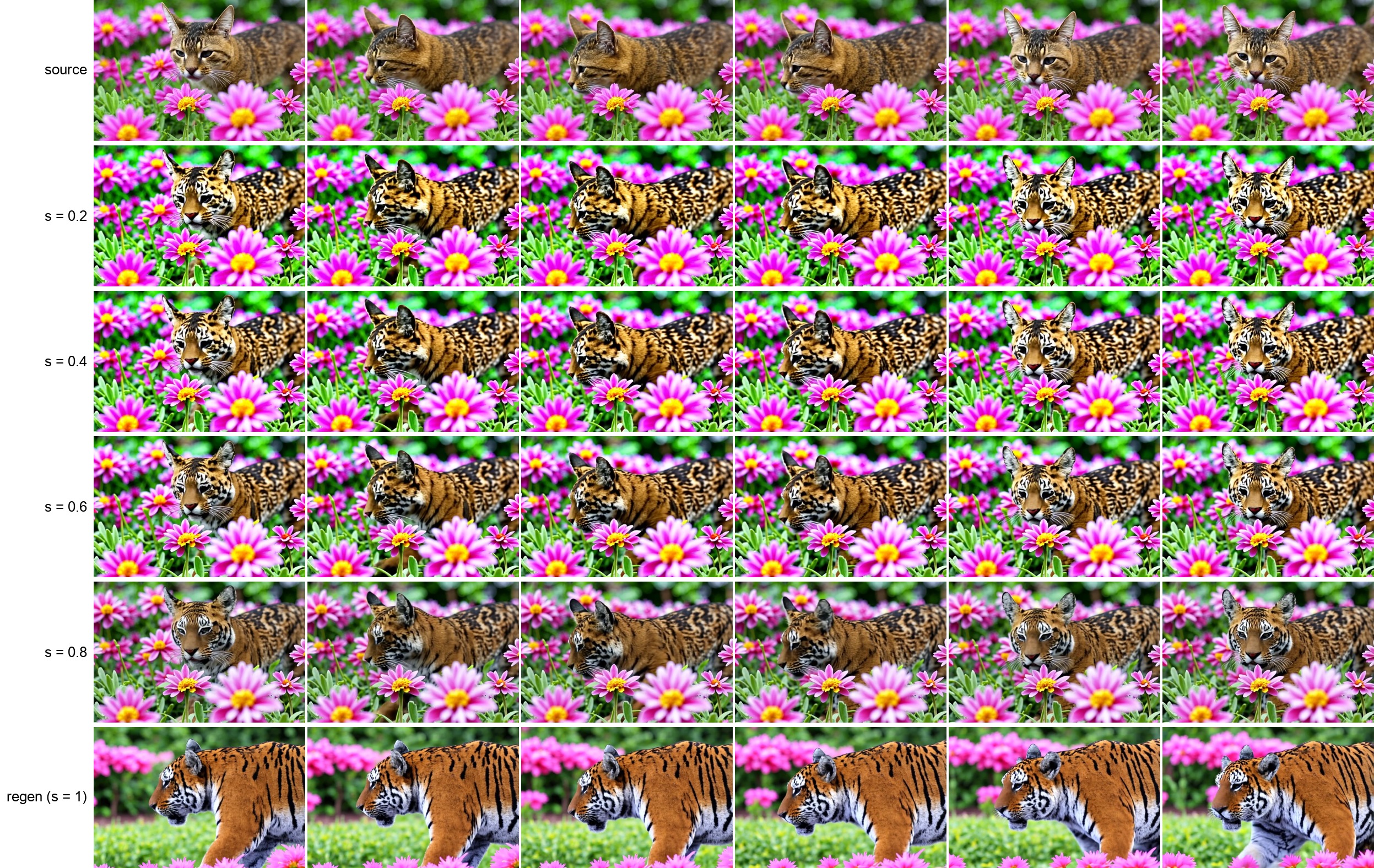}
    \caption{\textbf{Renoise-denoise on video (cat$\to$tiger).} Columns are frames of an LTX-Video clip. Row 1 is the source clip of a cat walking through a flower garden, the middle rows apply RD under a target prompt describing a target at the labeled strengths $s$, and row 6 regenerates the clip from noise $(s=1)$. RD adds tiger features while keeping the animal's pose and motion and the flower background, and regeneration yields a different animal and scene.}
    \label{fig:video}
\end{figure}
Extending renoise-denoise to video emphasizes the challenge of preserving temporal consistency while adapting a sequence to a new condition. Unlike image updates, video updates must also maintain coherence across frames, including object, motion, and scene consistency. Although independent renoising may destroy this inter-frame structure, per-latent independent renoising follows the model's own forward process, while temporal dependencies are learned by the denoiser. In particular, Theorem \ref{thm:main-tradeoff} characterizes the tradeoff between target accuracy and faithfulness to the source, but does not directly guarantee temporal consistency, which we evaluate separately.

\noindent \textbf{Setup.} We use LTX-Video~\citep{hacohen2024ltxvideorealtimevideolatent}, a DiT video diffusion model operating on a 3D-VAE latent. Its video-to-video pipeline is the Gaussian renoising channel of \cref{def: renoising kernel}.
Given source latents $x$, it initializes 
\begin{equation}x_{1-s} = (1-s)x + s\epsilon,\label{label: video renoise method}\end{equation} where $s$ is the pipeline's strength, and denoises the remaining schedule under $c'$. The noise is independent per latent rather than pixel, and the decoded video keeps the temporal dependencies learned by the model.

Following the image protocol, we evaluate attribute, style, subject and motion, and scene updates of increasing size on source clips generated by the model, and we also apply streams of 4-5 prompt updates to an evolving clip (Appendix~\ref{app:video-streams}). We compare renoise-denoise with regeneration and the conditioning swap, all with deterministic (ODE) denoising so that  no additional sampling noise enters the temporal metrics.
 
We evaluate the accuracy-faithfulness tradeoff of Theorem \ref{thm:main-tradeoff} via CLIP text-frame alignment under the target condition and LPIPS and DINO feature distances to the source video. For accuracy, we report the CLIP text-frame similarity to $c'$, averaged across frames and also taken over the worst frame to detect updates that fail on individual frames. Faithfulness is the LPIPS and DINO feature distance to the source clip. We also measure temporal consistency via optical-flow warp error and inter-frame feature variation, to capture changes in motion and temporal coherence.

\subsection{Results}
\label{sec:video-results}

Fig.~\ref{fig:video} shows how renoising strength affects target alignment and faithfulness across video updates. As in \S\ref{sec:language}, the curve reveals how the required renoising strength depends on the \emph{condition gap}: smaller updates keep high accuracy with less corruption, while scene-level changes require more substantial renoising. This is consistent with Theorem \ref{thm:main-tradeoff}, which bounds the accuracy error in terms of the distance between conditional distributions, and provides empirical evidence that the optimal stopping time $s^\ast$ depends on the \emph{condition gap} across modalities.

Denoising under $c_\tau$ commits global temporal structure as sampling progresses, and we observe that RD improves accuracy and faithfulness over conditioning swaps, showing the advantage of explicitly renoising an existing sample.

\section{Generative Control of Language}
\label{sec:language}
\begin{figure}[t]
    \centering
\includegraphics[width=0.9\linewidth]{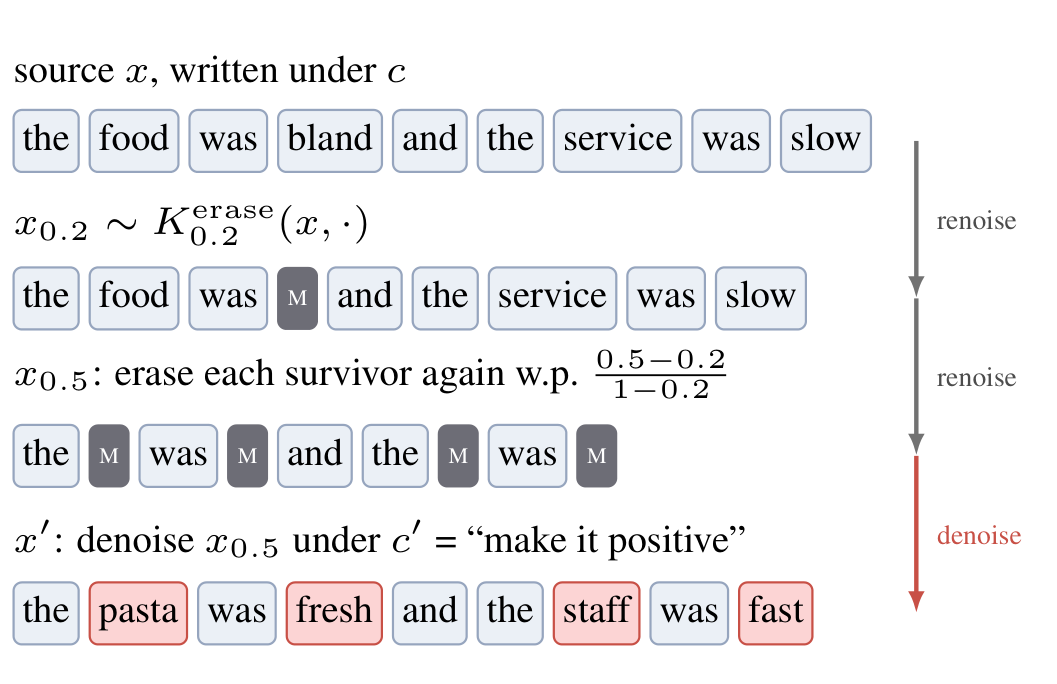}
    \caption{\textbf{Renoise-denoise with the erasure channel.} Renoising at strength $s$ replaces each token with $\textsc{[mask]}$ with probability $s$. The channel is nested: $x_{0.5}$ is obtained from $x_{0.2}$ by erasing surviving tokens again, so every token masked at $s=0.2$ stays masked at $s=0.5$. The masked diffusion model then fills only the masked positions under the new condition $c'$ and the unmasked tokens carry the structure of the source into the output.}
    \label{fig:mdlm demo}
\end{figure}
Unlike continuous image and video latents, discrete text sequences cannot be interpolated with Gaussian noise. Still, we show that RD applies to discrete sequences when Gaussian corruption is replaced by token erasure, which is the forward process for masked diffusion language models.

\subsection{The Erasure Channel as Renoising}

\textbf{Masked diffusion language models.}
A masked diffusion LM (MDLM) defines a forward process by corrupting an input token sequence $x = (x_1,\dots,x_L) \in \mathcal{V}^L$ by independently replacing each token with an absorbing $\textsc{[mask]}$ state, and it learns a reverse process that predicts all masked positions in parallel and commits a subset of them at each step. The forward process is therefore an \emph{independent erasure channel} applied coordinatewise.

\begin{definition}[Erasure renoising kernel]
\label{def:erasure}
For a renoising strength $s\in[0,1]$, define the Markov erasure kernel $K_s^{\mathrm{erase}}$ on $\mathcal{V}^L$ acting independently on each coordinate:
\begin{equation}x_{s,i} =
\begin{cases}
x_i & \mathrm{w.p.\ } 1-s,\\
\textup{\textsc{[mask]}} & \mathrm{w.p.\ } s.
\end{cases}\end{equation}
\end{definition}
\noindent Definition~\ref{def:erasure} is the discrete analogue of the noising map in Eq.~\eqref{label: video renoise method}: both are memoryless push-forwards $x\mapsto x_s$ indexed by a renoising strength. Under $K_s^{\mathrm{erase}}$, the noised marginal of a distribution $p$ on $\mathcal V^L$ is a \emph{mixture over mask patterns},
\[
\resizebox{\linewidth}{!}{$\displaystyle pK_s^{\mathrm{erase}}(x_s)\!=\!\!\!\! \sum_{M\subseteq[L]}\!\! s^{|M|}(1\!-\!s)^{L-|M|} p_{[L]\setminus M}\big(x_{[L]\setminus M}\big)\!\mathbbm{1}_M(x_s),$}
\]
where $\mathbbm{1}_M(x_s)=\mathbbm{1}\{x_{s,i}=\textsc{[mask]} \text{ for all } i\in M\}$ and where $M$ is the set of masked positions and $p_{[L]\setminus M}$ is the marginal of $p$ on the surviving positions. This parallels the Gaussian-mixture representation in Lemma~\ref{lemma: gaussian mixture representation}, where the erasure channel is a nested renoising channel.

Here, $K_0^{\text{erase}}$ is the identity, $K_1^{\text{erase}}$ masks every token, and a sequence erased at strength $s$ reaches strength $s'\geq s$ when each surviving token is erased again with probability $\frac{s'-s}{1-s}$. The contraction of the mismatch between noised marginals (Lemma~\ref{lemma: noising contracts the mismatch}) uses only this nesting, so it holds for $K_s^{\mathrm{erase}}$ (and, more generally, for any family of Markov kernels contracting to a constant) without modification. The renoising formalism is channel-agnostic since the additive Gaussian channel instantiates image, video, and policy experiments, while the erasure channel instantiates language.

An RD update then applies $K_s^{\text{erase}}$ to the previous output and runs the instruct-tuned MDLM's reverse sampler on the new prompt $c'$ followed by the partially masked text, unmasking positions from most to least confident. Here, $s=1$ recovers full generation, and only $\sim sL$ masked positions need denoising, so the update costs scale with $s$. 

As $K_s^{\mathrm{erase}}$ is condition-agnostic, it releases tokens without regard for which carry the old condition. One alternative is to mask the $sL$ positions with lowest model confidence $p(x_i|x)$, i.e., \emph{adaptive} erasure. We treat kernel choice as a design dimension. However, in Appendix~\ref{app:lang-erasure}, we show that masking the least confident tokens instead of a uniform random subset gives nearly the same tradeoff curve.

\begin{figure}
    \centering
    \includegraphics[width=0.9\linewidth]{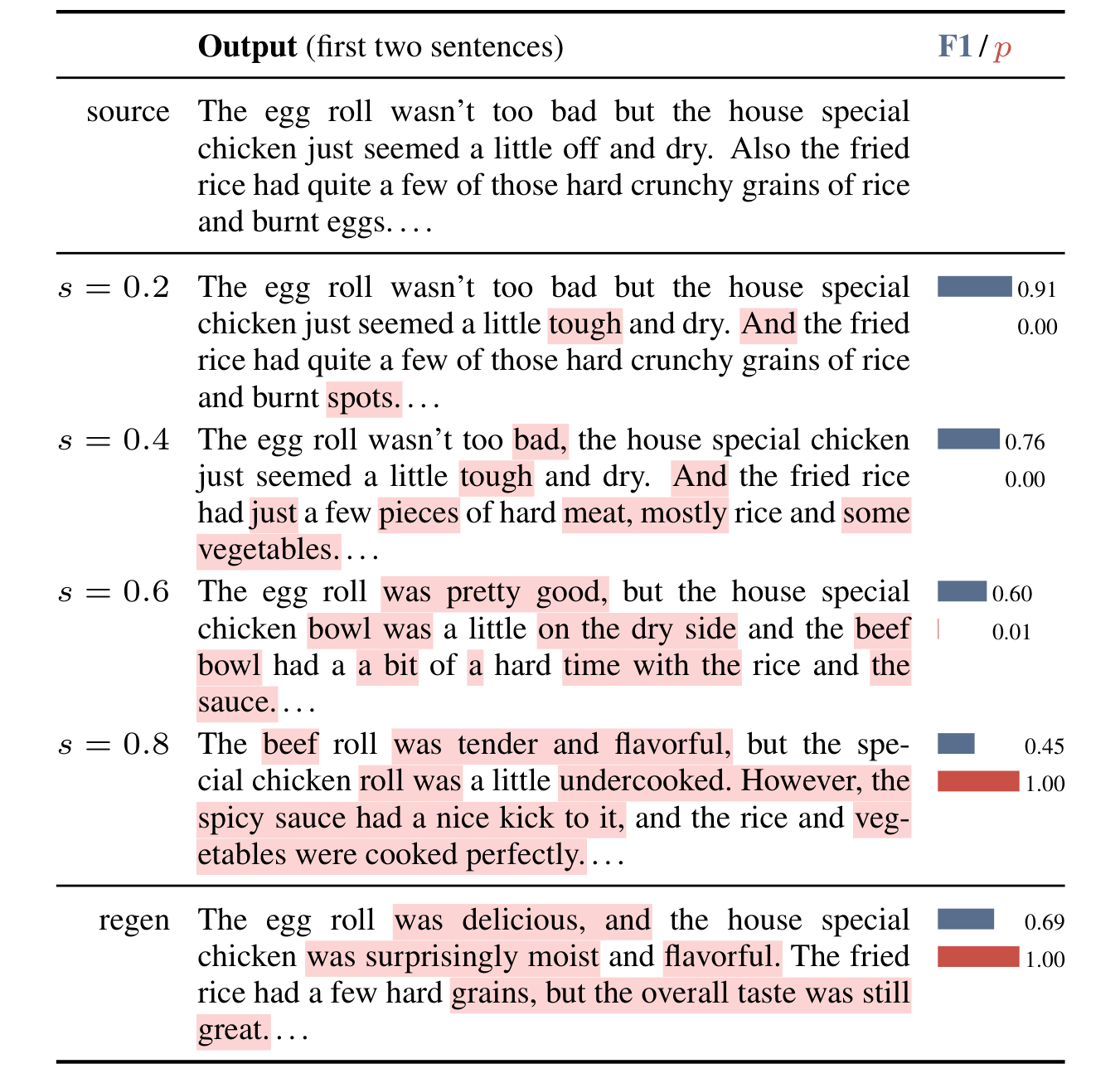}
    \caption{\textbf{Renoise-denoise on text (negative$\to$positive review).} LLaDA-8B-Instruct rewrites a mixed review to make it positive. Each row erases tokens of the source at strength $s$ and denoises under the new instruction. We measure token-level $F_1$ to the full source (faithfulness) and $p$ is the sentiment classifier's probability of the target class (accuracy). As $s$ grows, faithfulness decreases steadily, and the output flips to positive at $s=0.8$ while keeping the sentiment structure of the source. Regeneration here sees the source in its prompt, which explains its $F_1$ of $0.69$.}
    \label{fig:language example}
\end{figure}

\noindent \textbf{Setup.} We use LLaDA-8B-Instruct \citep{nie2025largelanguagediffusionmodels}, a masked diffusion LM trained from scratch with per-token masking rates drawn uniformly from $[0,1]$, so its forward process at masking rate $s$ is exactly $K_{s}^{\mathrm{erase}}$. The instruct variant accepts natural-language conditions $c_\tau$ as prompts. All our experiments use the released checkpoint with the low-confidence remasking sampler of \citet{nie2025largelanguagediffusionmodels}.

We consider three update regimes, ordered by size of the condition change: \emph{attribute} changes (e.g., softening the sentiment of a review), \emph{style} changes (informal to formal, plain to Shakespearean), and \emph{content} changes (topic substitution). Our source texts are Yelp-style reviews and curated seeds, and the conditions are phrased as rewrite instructions. We also evaluate \emph{sequential} streams $c_0\to\cdots\to c_T$ of $4$-$6$ updates (e.g., \emph{positive} $\to$ \emph{enthusiastic} $\to$ \emph{mention battery life} $\to$ \emph{formal}). We score accuracy by a style/sentiment classifier, and measure faithfulness by token-level $F_1$ and edit distance to the source, following the protocol of \citet{lee2025editextcontrollablecoarsetofinetext}. We also report fluency as autoregressive-LM perplexity, and NFEs and wall-clock time per update. We compare RD with uniform and confidence-ranked erasure over a sweep of $s$, and regeneration with the source visible in the prompt.\looseness=-1

\subsection{Results}
\label{sec:lang-results}

Fig.~\ref{fig: l1_faithfulness_accuracy} plots faithfulness vs. accuracy for $s\in[0,1]$. As $s$ grows, faithfulness falls and the target sentiment probability rises monotonically till $s=0.9$. At $s=1$ it drops again, as a fully masked canvas has no content of the source and the model writes unrelated text which the classifier scores unreliably. For intermediate $s$, RD has graded updates, e.g., \textit{``exceeded my expectations''}$\to$\textit{``works reasonably well''} at $s{=}0.5$, preserving sentence structure while releasing sentiment-carrying tokens. This trajectory strictly dominates the linear interpolant between the endpoints: partial preservation not only degrades faithfulness smoothly but also recovers most of it at a fraction of the cost.

Renoise-denoise also applies to streams of instructions $c_0\to\cdots\to c_T$, where each update renoises the previous output. In our experiments across $32$ streams, each update moves the text by a distance of $0.13$ to $0.17$ from the text before it and costs about $40\%$ of the NFEs needed to generate the initial sample (see Table~\ref{tab:l3} in Appendix~\ref{app: language}).

\section{Policy Steering in Robotics} 

Robotic planning introduces additional challenges for generative control, as plans must adapt to new instructions, observations, or changes in the environment while staying consistent with the motion under execution. Since parts of an original plan may still be valid, completely regenerating a plan from scratch may discard useful actions and lead to inefficient robot behavior. We study this setting through policy steering, in which a pretrained generative policy adapts its current plan to a new task condition through renoise-denoise (\S\ref{sec: renoise-denoise}). In particular, we partially renoise the current plan and denoise it under the updated condition, where the strength of renoising controls how much of the original trajectory is maintained. 

\begin{figure}[hbt!]
    \centering
\includegraphics[width=0.9\linewidth]{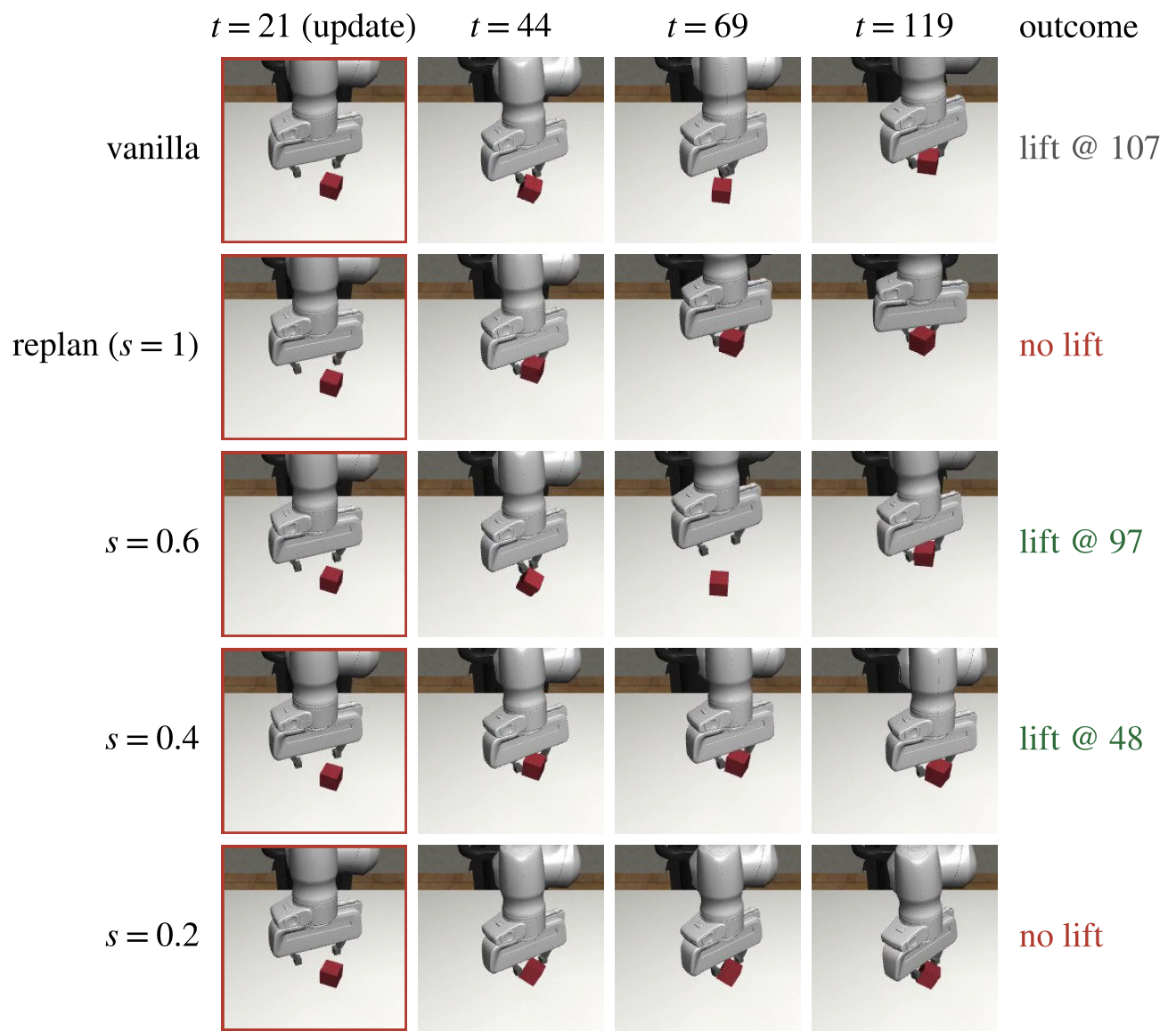}
    \caption{\textbf{Policy steering on Lift.} At $t=21$ (boxed) the condition changes, and the current plan of a pretrained diffusion policy is updated by renoise-denoise at strength $s$. Vanilla runs the policy without the update. Full replanning ($s=1$) discards the approach that is already under way and fails to lift the cube, and a light update ($s=0.2$) does not adapt the plan enough. Intermediate strengths reuse the approach and lift the cube, with $s=0.4$ lifting at step $48$ compared with $107$ for the vanilla policy.}
    \label{robotics lift main}
\end{figure}

\noindent \textbf{Problem Setup.} Let $x_\tau \in \mathcal X$ be the robot state at interaction time $\tau$, $o_\tau \in \mathcal O$ the corresponding observation (e.g., an RGB or depth image, or an object-state representation), and $c_\tau \in \mathcal C$ the task condition. 
A pretrained conditional generative policy produces a finite-horizon plan
\begin{equation}
    Y_\tau = (y_{\tau,1}, \ldots, y_{\tau,H}) 
    \sim p_\theta(Y| o_\tau, c_\tau),
\end{equation} which may be a sequence of actions, a latent skill plan, or a sequence of waypoints. Here, $H$ denotes the planning horizon, and the plan variable $Y_\tau$ may be instantiated in several spaces. For instance, in action space, $Y_\tau = A_\tau = (a_{\tau,1}, \ldots, a_{\tau,H})$. In latent skill space, $Y_\tau$ is a latent plan decoded into actions by a low-level controller. In subgoal space, $Y_\tau$ contains waypoints like pregrasp, grasp, and lift.

 When the task changes from $c_\tau$ to $c_{\tau+1}$, for example from ``reach the red object'' to ``reach the blue object,'' we revise $Y_\tau$ into a new plan compatible with $c_{\tau+1}$ that reuses as much of $Y_\tau$ as possible. 
Let $p_0(Y)$ denote a base noise distribution in the chosen plan space. For a renoising strength $s\in[0,1]$, the renoised plan is
\begin{equation}
    Y_{\tau,s} = (1-s)Y_\tau + s\epsilon, \qquad  \epsilon \sim p_0,
    \label{eq:robot_renoise}
\end{equation}
so $s=0$ keeps the plan and $s=1$  replaces it with noise, in which case denoising amounts to full replanning. The renoised plan is an internal corrupted plan representation and is not directly executed by the robot. For normalized actions or waypoint coordinates, we may use an isotropic Gaussian, $p_0(Y) = \mathcal N(0,I).$ For waypoint trajectories, we instead use temporally correlated noise, with $\epsilon \sim \mathcal N(0, \Sigma \otimes I_d)$, for $\Sigma_{ij} = \exp(-{|i-j|^2}/{2\ell^2})$ so that fully noised trajectories are random smooth curves rather than jagged waypoint sequences. Then, given a renoised plan $Y_{\tau,s}$ and the updated condition $c_{\tau+1}$, a denoising policy, given $o_\tau$ and $c_{\tau+1}$, produces a candidate revised plan $\widehat Y_{\tau+1}^{(s)} = D_\theta(Y_{\tau,s}, o_\tau,  c_{\tau+1})$, and we decode the candidate plan into actions $\widehat A_{\tau+1}^{(s)} = \mathrm{Decode}(\widehat Y_{\tau+1}^{(s)}, o_\tau)$. For plans represented in action space, $\mathrm{Decode}$ becomes the identity map. Therefore, executing or simulating action sequences from current robot states yields a candidate rollout $\widehat \tau_{\tau+1}^{(s)} = \mathrm{Rollout}(x_\tau, \widehat A_{\tau+1}^{(s)})$.

Since the appropriate renoising strength depends on the change of the task, we generate candidates over a finite set $\mathcal{S} \subset[0,1]$ of strengths, and select among them with a verifier that checks if each plan accomplishes the new task, is physically safe, and stays continuous with the previous plan, for example via collision checks or VLM feedback. 

Fig.~\ref{robotics lift main} gives an example of the Lift task where replanning from noise and a very light update both fail, whereas intermediate strengths reuse the approach under way and lift the cube, at $s=0.4$ in less than half the steps of the vanilla policy. We provide further details of the formulation and the rollouts at several strengths in Appendix \ref{app: robotics}.

Over $50$ seeds per arm (App.~\ref{app:rob-success}), a renoise-denoise update recovers from the disturbance as reliably as a full replan at a fraction of its cost. With long open-loop chunks on Lift, every strength $s\ge 0.2$ lifts the cube in $42$ or $43$ of $50$ episodes, like replanning ($42/50$) and unlike keeping the old plan ($37/50$), and $s=0.2$ is only $2.7$ steps slower than replanning while using $21$ instead of $100$ network calls. Under a fixed compute budget, the best strength depends on the task and the budget. Updates with $s\le 0.4$ succeed most often at small budgets (Lift at $B=7$: $43/50$ for $s=0.2$ and $0.4$, against $35/50$ for replanning), while full replanning is best on Push-T at $B=20$.

\section*{Conclusion and Future Work}

We studied generative control, the problem of updating a sample produced by a pretrained generator when its condition changes, and showed that renoise-denoise is a simple and general training-free controller for it. Our analysis shows that renoising contracts the mismatch between the source and target conditionals, so accuracy improves monotonically with $s$ while faithfulness degrades. Finally, our experiments on images with FLUX.1, videos with LTX-Video, text with LLaDA, and action plans with a diffusion policy model show that the same procedure and the same tradeoff appear across modalities and corruption channels.

We assume an exact model and a bounded velocity field. Bounding the model error in the accuracy bound would make the stopping rule more practically reliable. We study a single update, while many applications involve a stream of conditions, as in interactive generation and closed-loop control. Showing how errors accumulate under repeated updates, giving a notion of online regret in this setting, and how the strength should adapt over time, would be interesting directions. Finally, combining renoise-denoise with task verifiers, guidance, and learned bridges between conditions might offer improved accuracy, especially for policy steering on physical robots, where safety constraints make faithfulness to the  plan essential.

\section*{Acknowledgements}
Emile Anand is supported by NSF Grant CCF 2338816, Jan van den Brand is supported by NSF Grants CCF 2338816 and CCF 2504994, Jacob Abernethy is supported by NSF Grant CCF 2403390, and Sarah Liaw acknowledges the support of the Kempner Graduate Research Fellowship. We gratefully acknowledge discussions with Georgia Gkioxari, Viet Anh Nguyen, Abdullah Ateyeh, Julen Lujambio, Zedong Wang, and Haonan Chen.

\section*{LLM Usage Statement}
We used large language models as writing and coding assistants during this project. We used Cognition's Devin agent (with the SWE-2 model) to assist with the code implementation, and we used Fable 5.2 to assist with editing and restructuring the text and to check our mathematical derivations for correctness. All research ideas, experimental designs, and results are our own. We have verified every proof, reviewed all text produced with LLM assistance, and take full responsibility for the content of this paper.

{
    \small
    \setlength{\bibsep}{0pt}
    \bibliographystyle{ieeenat_fullname}
    \bibliography{references_arxiv}
}

\onecolumn
\appendix

\section*{Broader Impact}
This work makes pretrained generative models easier to reuse, since an existing sample can be updated for a new condition at a fraction of the cost of full regeneration, without additional training. This can reduce the compute and energy spent on iterative creative work, make interactive image, video, and text tools more responsive, and allow robots to adapt their plans to new instructions without discarding useful motion. However, the same capability carries risks. Since renoise-denoise preserves the structure of a source sample while changing chosen attributes, it can be used to alter real photographs or videos of people, to fabricate convincing variations of existing media, or to rewrite text so that it keeps its appearance while changing its meaning. These risks are shared with existing image and video editing tools, and our method does not lower the barrier substantially, since it uses only publicly available models and their standard samplers. Preventions developed for generative models, such as content provenance standards, watermarking of generated outputs, and the safety filters of the underlying models, apply directly. Renoise-denoise also inherits the biases and failure modes of the pretrained model it uses, and the accuracy-faithfulness tradeoff means that a strength chosen for one input may change unintended attributes of another. In robotics, an updated plan can be unsafe even when it satisfies the new instruction, so we encourage any deployments that use the renoise-denoise framework to be paired with verifiers such as collision checks and with conservative choices of the renoising strength.

\section*{Outline of the Appendix}
\begin{itemize}
    \item Section \ref{app:image} provides our image experiments,
    \item Section \ref{app: language} provides our language experiments,
    \item Section \ref{app: video} provides our video experiments,
    \item Section \ref{app: robotics} provides our robotics experiments,
    \item Section \ref{sec: analyzing renoise-denoise via faithfulness-accuracy tradeoff} provides our theoretical analyses of the accuracy-faithfulness tradeoff,
    \item Section \ref{app: renoising strength} derives a rule for choosing the renoising strength from the velocity disagreement between $c$ and $c'$, and
    \item Section \ref{app: ot} provides some further analyses of renoise-denoise from an optimal transport perspective.
\end{itemize}

\section{Image Experiments}
\label{app:image}

\paragraph{Setup.} Renoise-denoise costs $10$, $20$, $24$, $27$, and $28$ NFEs at $s=0.5$, $0.8$, $0.9$, $0.98$, and $1$. Figure~\ref{fig:image-pairs} shows, for each pair, a low swept strength at which the update succeeds, and Figure~\ref{fig:cat2tiger} shows $x_s$ through a linear latent-to-RGB map. All runs use one NVIDIA A100 GPU, and an update at $s=0.9$ takes approximately $4$\,s.

\begin{table}[h!]
\centering\footnotesize
\begin{minipage}[t]{0.36\linewidth}\centering
\setlength{\tabcolsep}{5pt}
\begin{tabular}{@{}lccc@{}}
\toprule
 & \multicolumn{2}{c}{accuracy} & faithfulness \\
\cmidrule(lr){2-3}\cmidrule(lr){4-4}
$s$ & CLIP$(c')\uparrow$ & success$\uparrow$ & LPIPS$\downarrow$ \\
\midrule
0.8 & 0.218 & 0.10 & 0.22 \\
0.9 & 0.238 & 0.40 & 0.35 \\
0.94 & 0.260 & 0.68 & 0.45 \\
0.98 & 0.277 & 0.95 & 0.60 \\
\midrule
1 (regen.) & 0.279 & 1.00 & 0.66 \\
\bottomrule
\end{tabular}
\caption{\textbf{Tradeoff over all pairs.} \emph{Success} is the fraction of outputs closer to $c'$ than to $c$ under CLIP. Sources average CLIP$(c')=0.207$.}
\label{tab:image-sweep}
\end{minipage}\hfill
\begin{minipage}[t]{0.6\linewidth}\centering
\setlength{\tabcolsep}{4pt}
\begin{tabular}{@{}lcccccc@{}}
\toprule
 & & \multicolumn{2}{c}{success at $s$} & \multicolumn{2}{c}{Alg.~\ref{algorithm: backtracking choice of the renoising strength}} & \\
\cmidrule(lr){3-4}\cmidrule(lr){5-6}
tier (pairs) & $s_\times$ & 0.9 & 0.94 & $s^*$ & success & swap$-$RD \\
\midrule
attribute (8) & 0.92 & 0.25 & 0.42 & 0.91 & 0.54 & $+0.010$ \\
style (9) & 0.92 & 0.37 & 0.63 & 0.96 & 0.81 & $+0.011$ \\
subject (13) & 0.88 & 0.59 & 0.87 & 0.95 & 0.90 & $+0.016$ \\
scene (9) & 0.93 & 0.30 & 0.70 & 0.96 & 0.78 & $+0.014$ \\
\midrule
all (39) & 0.91 & 0.40 & 0.68 & 0.95 & 0.78 & $+0.014$ \\
\bottomrule
\end{tabular}
\caption{\textbf{Results by tier.} $s_\times$ is the smallest $s$ at which an update succeeds. Swap$-$RD is the CLIP$(c')$ of the swap at $s=0.9$ minus that of RD at the same LPIPS.}
\label{tab:image-tiers}
\end{minipage}
\end{table}

\begin{table}[h!]
\centering\footnotesize
\setlength{\tabcolsep}{5pt}
\begin{tabular}{@{}lccccc@{}}
\toprule
 & & \multicolumn{2}{c}{CLIP$(c')-$CLIP$(c)$} & & \\
\cmidrule(lr){3-4}
pair & $s$ & source & output & LPIPS & Alg.~\ref{algorithm: backtracking choice of the renoising strength} $s^*$ \\
\midrule
neutral $\to$ smile & 0.85 & $-0.041$ & $+0.016$ & 0.16 & 0.94 \\
photo $\to$ anime & 0.9 & $-0.067$ & $+0.044$ & 0.30 & 0.96 \\
cat $\to$ fox & 0.8 & $-0.064$ & $+0.083$ & 0.29 & 0.99 \\
sailboat $\to$ submarine & 0.88 & $-0.040$ & $+0.088$ & 0.35 & 0.94 \\
grass $\to$ beach & 0.94 & $-0.039$ & $+0.061$ & 0.42 & 0.98 \\
\bottomrule
\end{tabular}
\caption{\textbf{The pairs of Figure \ref{fig:image-pairs}} at the shown $s$. A positive CLIP margin means the image is closer to $c'$ than to $c$.}
\label{tab:image-examples}
\end{table}

\begin{figure*}[p]
\centering
\includegraphics[width=0.85\textwidth]{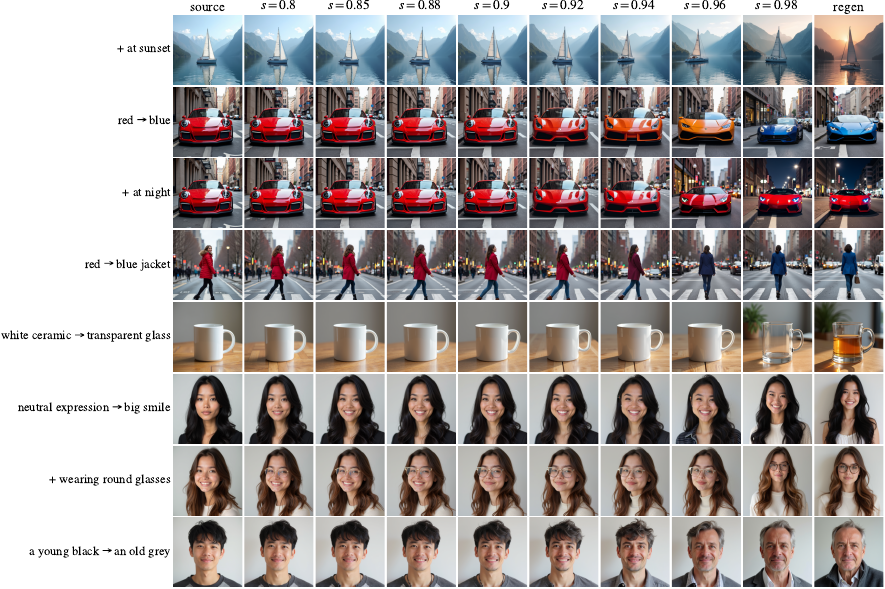}
\caption{\textbf{Attribute updates.} Columns are the source, RD at strength $s$, and regeneration (regen, $s=1$), with one $\epsilon$ shared across columns.}
\label{fig:image-all-a}
\end{figure*}

\begin{figure*}[p]
\centering
\includegraphics[width=0.85\textwidth]{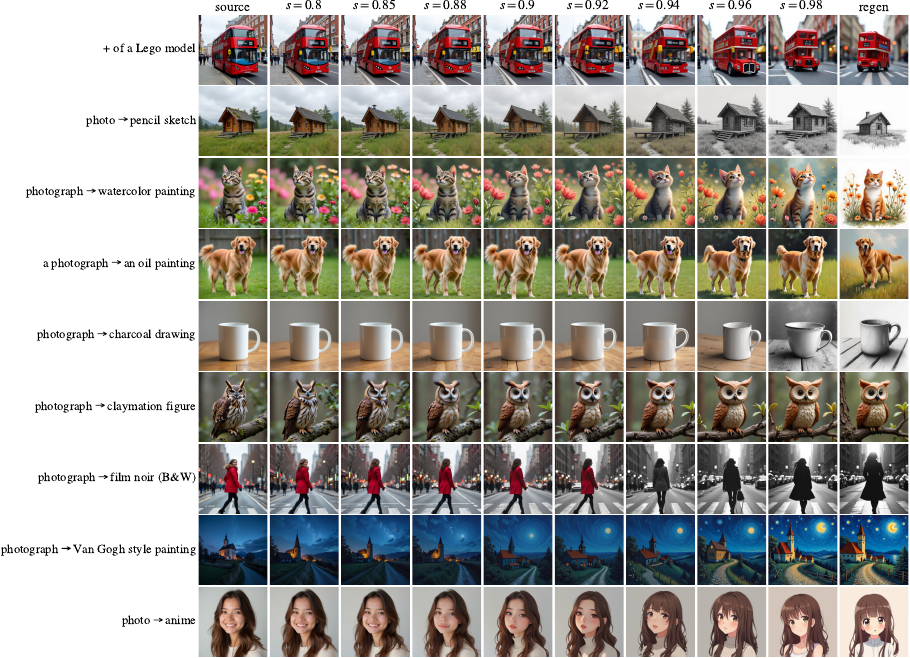}
\caption{\textbf{Style updates.} Same layout as \cref{fig:image-all-a}.}
\label{fig:image-all-b}
\end{figure*}

\begin{figure*}[p]
\centering
\includegraphics[width=\textwidth]{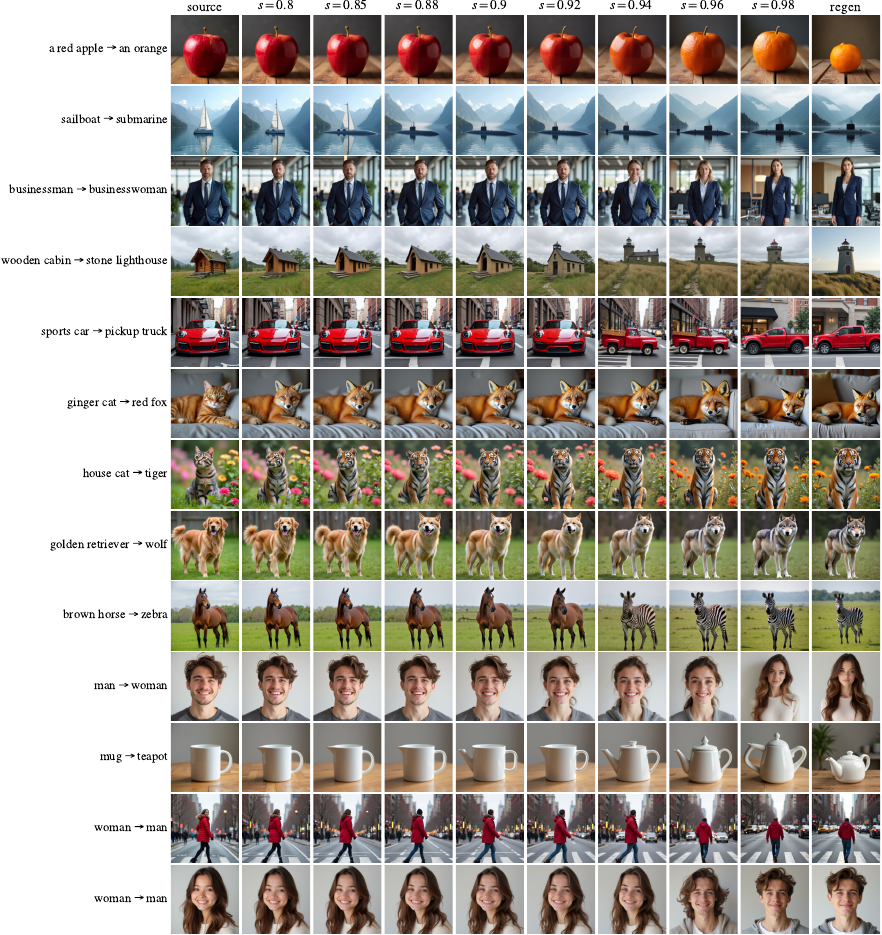}
\caption{\textbf{Subject updates.} Same layout as \cref{fig:image-all-a}.}
\label{fig:image-all-c}
\end{figure*}
\clearpage

\begin{figure*}[t]
\centering
\includegraphics[width=\textwidth]{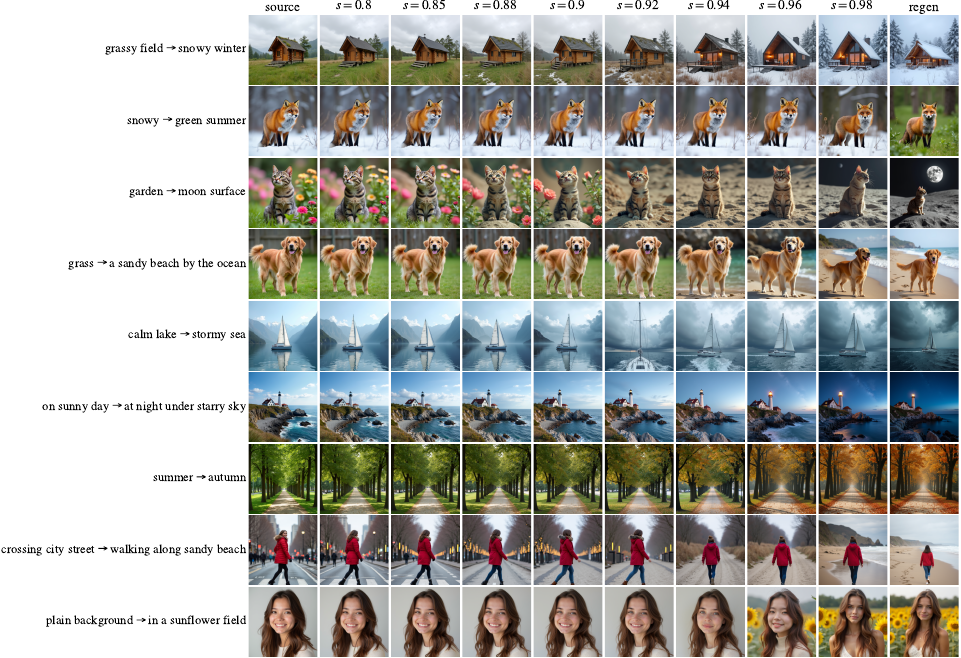}
\caption{\textbf{Scene updates.} Same layout as \cref{fig:image-all-a}.}
\label{fig:image-all-d}
\end{figure*}

\paragraph{Accuracy saturates before regeneration.}
Table~\ref{tab:image-sweep} shows that accuracy improves rapidly with renoising strength before approaching that of full regeneration, while faithfulness to the source decreases. This agrees with Theorem~\ref{thm:main-tradeoff}: increasing $s$ reduces the mismatch between the noised source and target distributions, driving the accuracy error bound toward zero as $s\to1$, while the faithfulness bound $s^2K^2$ increases. Thus, once the mismatch is small, additional noise provides diminishing accuracy gains while further changing the source. At $s=0.98$, CLIP similarity nearly matches regeneration ($0.277$ vs.\ $0.279$), with lower LPIPS ($0.60$ vs.\ $0.66$). The largest accuracy gain per unit increase in LPIPS occurs between $s=0.9$ and $s=0.94$, making this a useful starting range before tuning $s$ for individual pairs. We observe a similar trend for video (Appendix~\ref{app:video-metrics}).

\paragraph{Color sets the required strength.} Gaussian renoising scales the source by $1-s$, so the coarse colors and layout of $x$ survive in $x_s$ longer than fine detail (Figure~\ref{fig:cat2tiger}, $s=0.5$), and the denoiser under $c'$ inherits them. Updates that keep the colors of the source succeed at lower strengths, e.g., ginger cat$\to$red fox at $s=0.8$ and a smile at $s=0.85$. Updates that change color, lighting, or material require higher strengths: the red jacket turns blue at $s=0.96$, while ``at sunset'' appears only under regeneration (Figures~\ref{fig:image-all-a} and~\ref{fig:image-all-c}). Thus, the required strength depends on the change in color and layout, and even the attribute tier, the smallest updates in our ordering, contains changes that require substantial renoising. Algorithm~\ref{algorithm: backtracking choice of the renoising strength} weighs all updates with one $\lambda$, so it can under-renoise color and lighting changes. It selects its smallest average strengths for attribute updates ($s^\ast=0.91$), of which only $54\%$ succeed, compared to $90\%$ of subject updates (Table~\ref{tab:image-tiers}). These updates call for a smaller $\lambda$, which selects larger strengths (Lemma~\ref{lemma: structure rules}).

\clearpage

\section{Language Experiments}
\label{app: language}
\subsection{The Erasure Channel}
Under $K_s^{\text{erase}}$, the noised marginal of a distribution $p$ on $\mathcal V^L$ is a mixture over mask patterns
\[(pK_s^{\text{erase}})(x_s) = \sum_{M\subseteq [L]}s^{|M|}(1-s)^{L-|M|}p_{[L]\setminus M}(x_{[L]\setminus M}) \mathbbm{1}\{x_{s,i} = \textsc{[mask]} \text{ for all $i\in M$}\},\]
where $M$ is the set of masked positions and $p_{[L]\setminus M}$ is the marginal of $p$ on the surviving positions. This is the discrete counterpart of the Gaussian mixture representation of Lemma \ref{lemma: gaussian mixture representation}. The KL contraction of Lemma \ref{lemma: kl contraction} requires only that both marginals pass through the same nested channel, so it holds for $K_s^{\text{erase}}$, and more generally for any family of Markov kernels that contracts toward a fixed reference law, without modification. The Gaussian channel covers the image, video, and policy experiments, while the erasure channel covers language.

\noindent In our experiments, sequential updates preserve a coherent sample. Across streams $c_0 \to \dots \to c_T$, renoise-denoise updates at a fixed $s$ stay faithful at each update and drift by a bounded amount, while regeneration produces nearly independent samples. The cumulative edit distance traversed by regeneration is about $T$ times the full pairwise distance, and substantially lower for renoise-denoise.

\begin{table}[hbt!]
\centering
\caption{\textbf{Sequential renoise-denoise updates on text.} Each stream starts from a sample generated under $c_0$ and applies successive renoise-denoise updates, each one renoising the previous output. \emph{Rows} is the number of streams that reach the update, \emph{NFE} is the mean number of function evaluations per update, \emph{distance} is the distance between the output and the text before the update, and the running total sums these distances along the stream. Each update costs about $40\%$ of the $96$ NFEs needed to generate the initial sample.}
\label{tab:l3}
\small
\begin{tabular}{@{}lcccc@{}}
\toprule
Update & Rows & NFE (mean) & Distance to previous text & Running total \\
\midrule
$c_0$ (generate) & 32 & 96   & ---  & ---  \\
\midrule
1 & 32 & 39.0 & 0.13 & 0.13 \\
2 & 32 & 40.3 & 0.17 & 0.30 \\
3 & 32 & 40.1 & 0.16 & 0.46 \\
4 & 32 & 38.7 & 0.17 & 0.63 \\
\bottomrule
\end{tabular}
\end{table}

\paragraph{Cost.} \Cref{tab:lang-cost} reports the cost of an update. The number of NFEs grows roughly linearly with $s$, and an update at $s=0.5$ takes $1.99$\,s (median), compared with $5.59$\,s for regeneration with the source in the prompt.

\begin{table}[hbt!]
\centering
\caption{\textbf{Cost of a renoise-denoise update on text.} Mean number of function evaluations (NFEs) and wall-clock time per update for LLaDA-8B-Instruct, as the renoising strength $s$ varies. The NFE count grows roughly linearly in $s$, since only the masked positions are denoised. At $s=0.5$ (shaded) an update needs about half the NFEs of regeneration and about a third of its wall-clock time. Regeneration with the source in the prompt uses the same number of NFEs as $s=1$ but is slower, because its prompt is longer.}
\label{tab:lang-cost}
\small
\begin{tabular}{@{}lcc@{}}
\toprule
 & NFE & Wall-clock, median (mean) \\
\midrule
$s=0.1$ & \phantom{0}8.2 & 0.53\,s (0.56) \\
$s=0.2$ & 14.9 & 0.89\,s (1.03) \\
$s=0.3$ & 22.6 & 1.35\,s (1.55) \\
$s=0.4$ & 30.8 & 1.65\,s (2.04) \\
\rowcolor{rowhl} $s=0.5$ & 37.3 & 1.99\,s (2.48) \\
$s=0.6$ & 45.1 & 2.29\,s (2.83) \\
$s=0.7$ & 52.8 & 2.73\,s (3.35) \\
$s=0.8$ & 60.4 & 3.16\,s (3.81) \\
$s=0.9$ & 67.1 & 3.90\,s (4.62) \\
$s=1$ (RD, no source in prompt) & 76.6 & 4.07\,s (4.92) \\
\midrule
Regeneration (source in prompt) & 76.7 & 5.59\,s (6.07) \\
\bottomrule
\end{tabular}
\end{table}

 \subsection{Experimental Results}

We use LLaDA-8B-Instruct~\citep{nie2025largelanguagediffusionmodels}, a masked discrete diffusion language model, in bfloat16. A source text is tokenized and placed on the output canvas, so the output has the same length as the source. Renoising at strength $s$ independently replaces each source token with \textsc{[mask]} with probability $s$. This is the erasure channel, where $s{=}0$ keeps the source and $s{=}1$ masks it entirely. The masked canvas is then denoised under the chat-templated rewrite instruction, with the source itself not given in the prompt, using LLaDA's sampler with greedy decoding (temperature $0$), no classifier-free guidance, low-confidence remasking, and a single block. 
Since the number of denoising steps is equal to the number of masked tokens, only one token is committed per step and the cost in network function evaluations (NFE) scales linearly with $s$. 

As a baseline, we regenerate from a fully masked canvas of the same length, with the source text appended to the instruction so that the content remains available. Our sources are $31$ hand-written short texts in $11$ domain/style categories (reviews, emails, technical and casual explanations, stories, documentation, tweets, recipes) together with $249$ Yelp reviews ($119$ positive, $130$ negative, Yelp Polarity, and $30$-$110$ words). We pair each source with $20$ rewrite instructions grouped into four tiers by update size, from light rewording (tier 1) through sentiment and register flips (tier 2) to format and genre changes (tiers 3-4), yielding $669$ (source, instruction) pairs. We sweep $s \in \{0, 0.1, \dots, 1\}$ with 3 seeds each, for $\approx 22{,}000$ generations in total.

Across our experiments, faithfulness is measured as token-level $F_1$ overlap with the source (we also report normalized Levenshtein similarity). For sentiment updates, accuracy is the probability of the target sentiment under a DistilBERT classifier fine-tuned on SST-2. All of our runs were on an NVIDIA A100 80\,GB GPU, and generation over the full sweep took about 52 GPU-hours (sum of per-sample wall-clock time, excluding model loading), and we give the full  sweep of our results in the repository.
 
\begin{figure}[hbt!]
    \centering
    \includegraphics[width=0.8\linewidth]{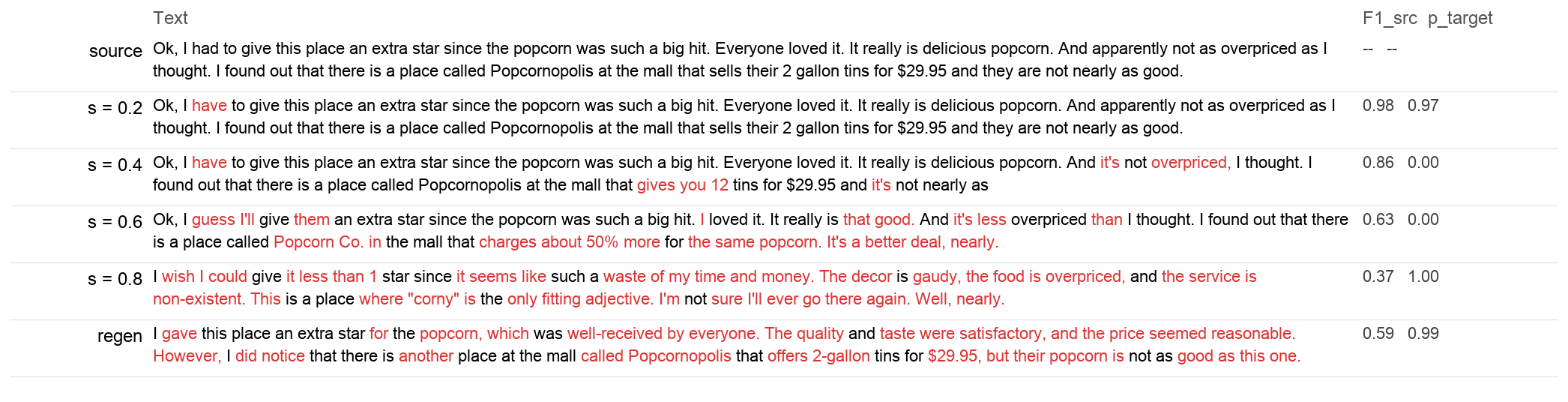}
\caption{\textbf{Tier 1, a lighter tone.} Instruction: ``Rewrite the following review so that it is slightly less enthusiastic and more measured, preserving its content.'' At $s=0.2$ and $0.4$ the output is close to a copy. At $s=0.6$ it reaches the requested hedged tone (``I guess I'll give them an extra star'', ``a better deal, nearly'') with $F_1=0.63$. At $s=0.8$ it overshoots into a strongly negative review. Regeneration gives a measured review at a similar $F_1$ ($0.59$).}
    \label{fig:lang_start}
\end{figure}

\begin{figure}[hbt!]
    \centering
    \includegraphics[width=0.8\linewidth]{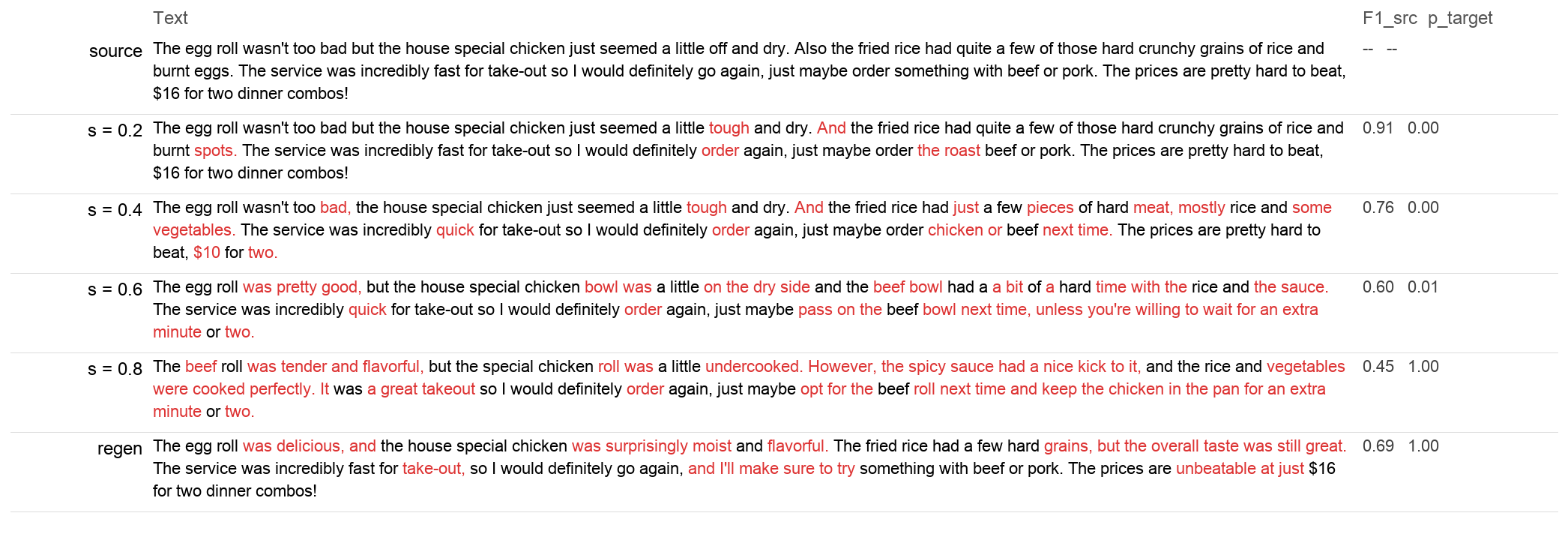}
\caption{\textbf{Tier 2, negative to positive.} Instruction: ``Rewrite the following review so that it expresses a positive opinion of the product, preserving as much of the original content as possible.'' Up to $s=0.6$ the model changes individual words but keeps the complaints, and the classifier still reads the text as negative ($p_{\rm target}\le 0.01$). At $s=0.8$ the sentiment flips ($p_{\rm target}=1.00$) while the sentence plan of the source stays in place: the rolls, the chicken, the rice, the fast take-out, and the intention to order again ($F_1=0.45$). Regeneration with the source in its prompt reaches the same accuracy at higher faithfulness ($F_1=0.69$).}
    \label{fig:language negative opinion}
\end{figure}

\begin{figure}
    \centering
    \includegraphics[width=1\linewidth]{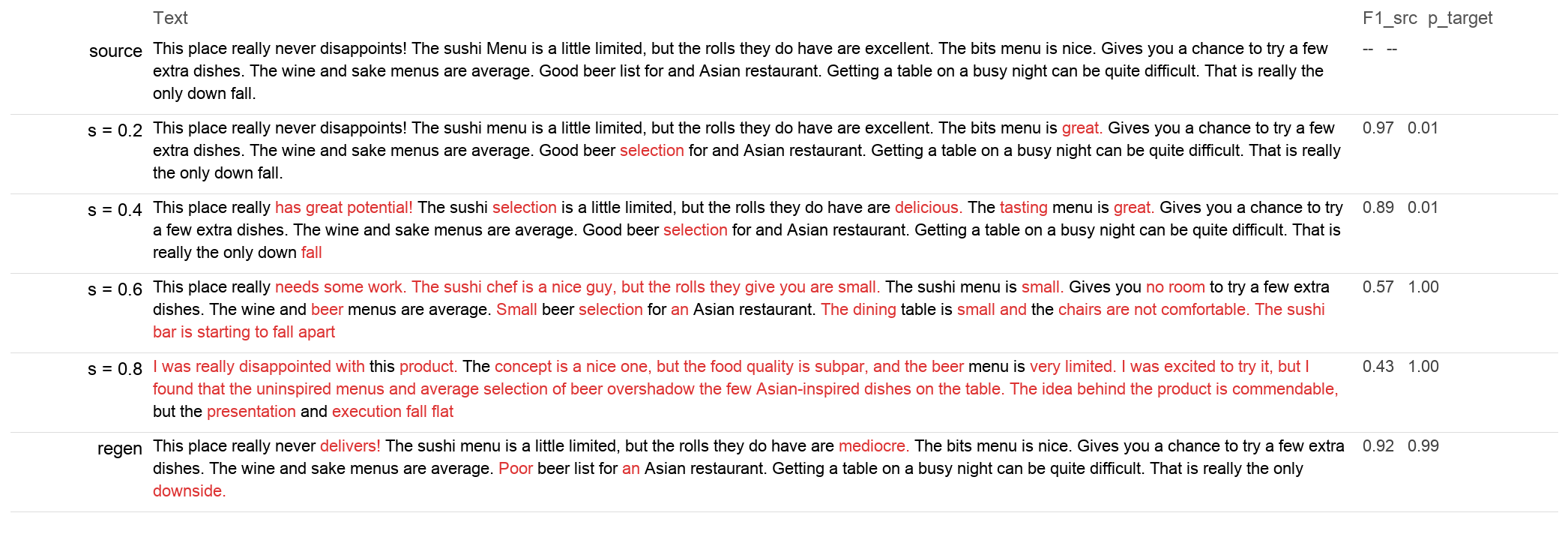}

\caption{\textbf{Tier 2, positive to negative.} Instruction: ``Rewrite the following review so that it expresses a negative opinion of the product, preserving as much of the original content as possible.'' At low strength the masked words are filled to agree with the surrounding text rather than the instruction, so at $s=0.4$ the review becomes, if anything, more positive (``has great potential'', ``delicious''). The sentiment flips at $s=0.6$ ($p_{\rm target}=1.00$, $F_1=0.57$) while the review keeps its order of topics (sushi menu, drinks, seating). Regeneration flips the same review by changing a few key words (``never delivers'', ``mediocre'', ``Poor''), which gives both high accuracy and high faithfulness ($p_{\rm target}=0.99$, $F_1=0.92$).}
    \label{fig:language positive opinion}
\end{figure}

\begin{figure}
    \centering
    \includegraphics[width=1\linewidth]{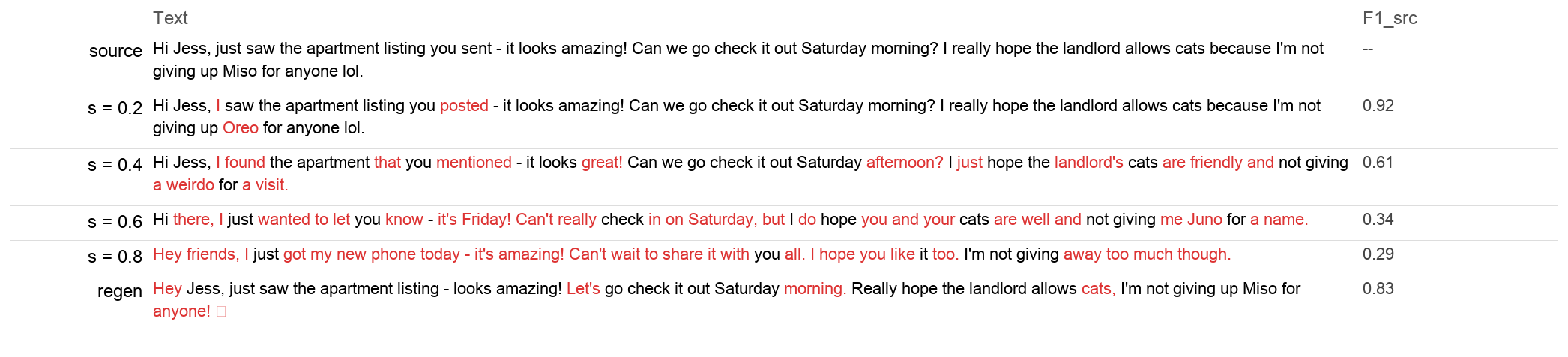}
\caption{\textbf{Tier 3, a private message to a public post.} Instruction: ``Rewrite the following message as a short public social-media post, keeping only the essential update.'' Neither method fully succeeds. Renoise-denoise keeps the message nearly intact at $s=0.2$ and drifts to unrelated content at $s\ge 0.6$ (a new phone at $s=0.8$). The output canvas has the length of the source, so renoise-denoise cannot produce a shorter text, which this instruction requires. Regeneration largely copies the message ($F_1=0.83$) and still addresses it to Jess.}
    \label{fig:language: neutral review}
\end{figure}

\begin{figure}
    \centering
    \includegraphics[width=1\linewidth]{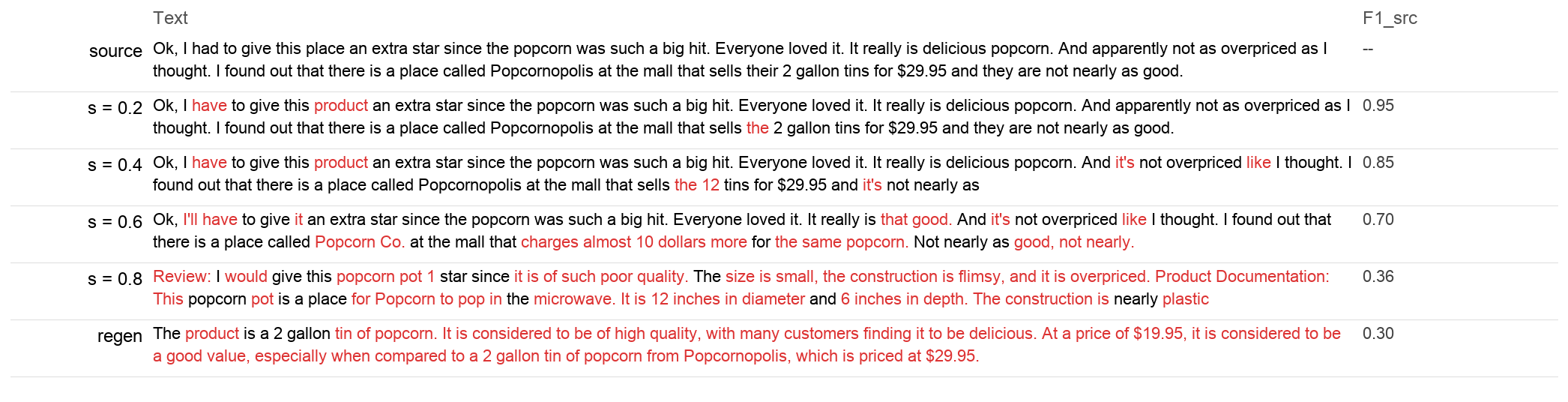}
\caption{\textbf{Tier 4, a change of genre to product documentation.} Instruction: ``Rewrite the following review as a neutral product documentation paragraph describing the same item.'' Up to $s=0.6$ the output stays a review with small changes. At $s=0.8$ it starts to switch genre, mixing a short review with a ``Product Documentation'' paragraph, and it invents product details such as dimensions ($F_1=0.36$). Regeneration produces the requested genre at low faithfulness ($F_1=0.30$). Large changes of format therefore need strengths close to $1$.}
    \label{fig:lang-end}
\end{figure}

\begin{figure}
    \centering
    \includegraphics[width=1\linewidth]{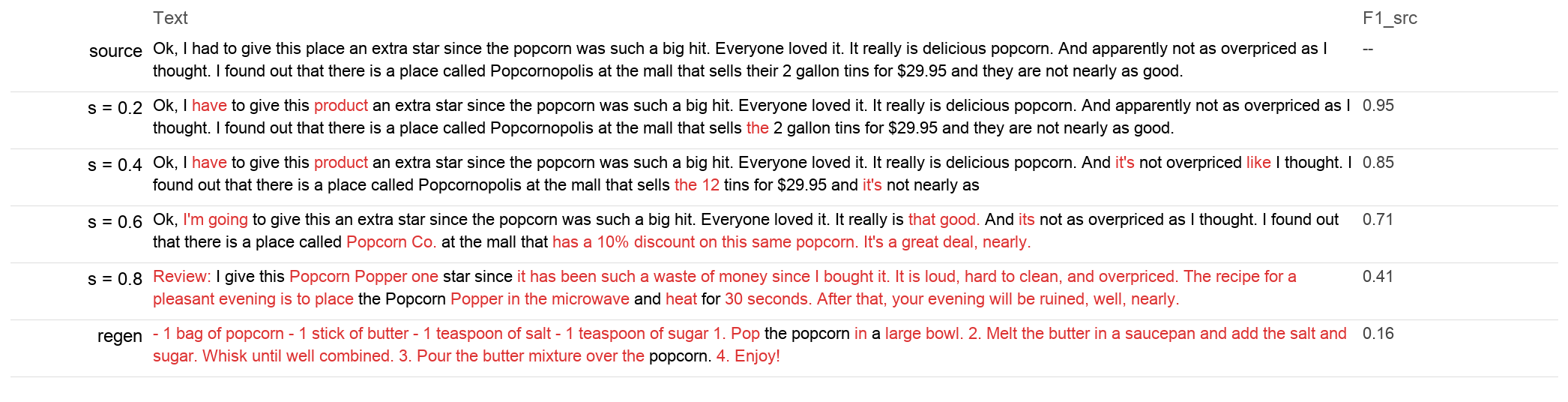}
\caption{\textbf{Tier 4, a change of genre to a recipe.} Instruction: ``Transform the following product review into a recipe-style set of instructions for a pleasant evening using the product.'' Faithfulness falls steadily with $s$ ($F_1$ from $0.95$ to $0.41$), but only regeneration produces a recipe ($F_1=0.16$). At $s=0.8$ the output combines the review with one recipe-like sentence (``place the Popcorn Popper in the microwave and heat for 30 seconds''). As in earlier examples, a change of genre needs most of the source to be released.}
    \label{fig:rewrite: social media}
\end{figure}

For succinctness of the manuscript, we provide Figures \ref{fig:lang_start}-\ref{fig:rewrite: social media} which show the source text, the output of renoise-denoise at several strengths, and regeneration for six updates, with token-level $F_1$ to the source and the target classifier probability.

\begin{figure}[hbt!]
    \centering
    \includegraphics[width=0.6\linewidth]{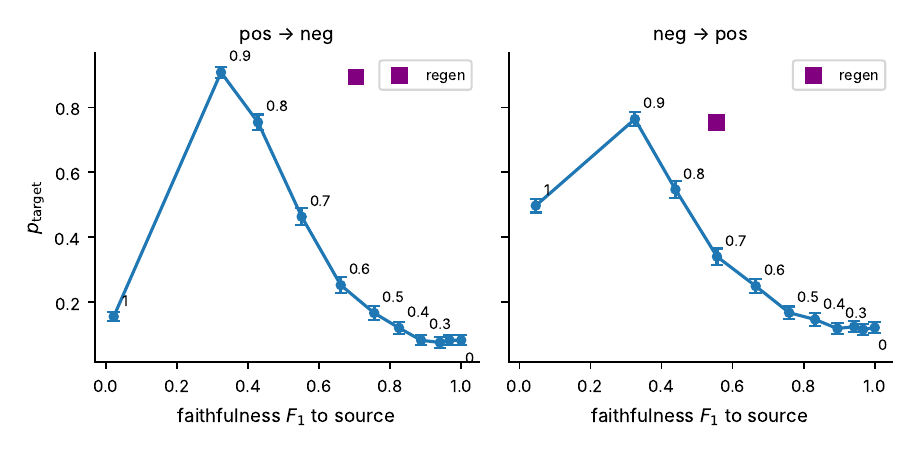}
\caption{\textbf{Accuracy against faithfulness for sentiment flips.} Each point is the mean over sources and seeds at one renoising strength, with standard errors, from $s=0$ (the source, right) to $s=1$ (a fully masked canvas, left). As $s$ grows, faithfulness falls steadily and accuracy rises, peaking at $s=0.9$ ($p_{\rm target}\approx 0.9$ for positive to negative and $0.77$ for negative to positive). At $s=1$ accuracy drops sharply, likely because the fully masked canvas carries no content and the source is not in the prompt, so the model has nothing to rewrite. The square is regeneration with the source in the prompt, which lies above the curve in both directions.}
    \label{fig: l1_faithfulness_accuracy}
\end{figure}

\begin{figure}[hbt!]
    \centering
    \includegraphics[width=0.6\linewidth]{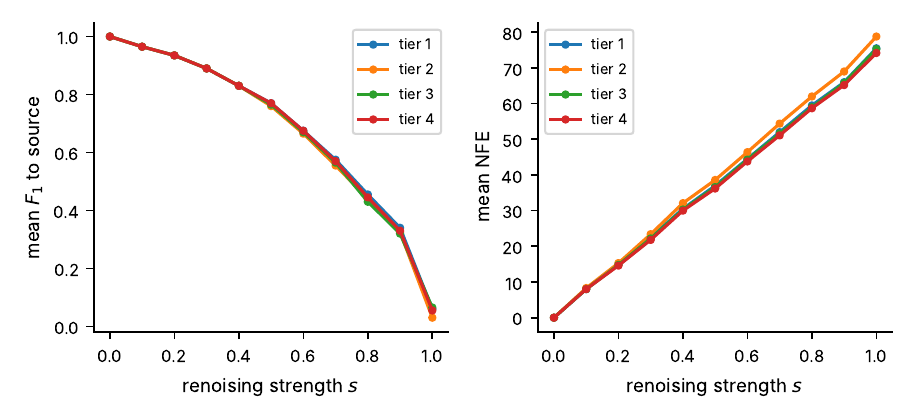}
\caption{\textbf{Faithfulness and cost by tier.} Left: mean token $F_1$ to the source. Right: mean NFEs per update. Both are plotted against the renoising strength $s$, with one curve per tier. Faithfulness depends almost only on $s$ and hardly at all on the tier, so the size of the requested change does not affect how much of the source is kept at a given strength. Cost grows linearly in $s$, from $0$ NFEs at $s=0$ to about $76$ at $s=1$, because only masked positions are denoised (Table~\ref{tab:lang-cost}).}
    \label{fig:l1 edit size tier}
\end{figure}

\subsection{Confidence-Ranked Erasure and Fluency}
\label{app:lang-erasure}

\paragraph{Confidence-ranked erasure.} The erasure kernel $K_s^{\mathrm{erase}}$ masks each token independently and ignores which tokens carry the old condition. Confidence-ranked erasure instead masks the $sL$ positions with the lowest model confidence. \Cref{tab:lang-erasure} compares the two on the $669$ (source, instruction) pairs that both runs share. The two tradeoff curves are nearly identical. At $s=0.5$ to $0.7$ confidence-ranked erasure moves the sentiment somewhat further (at $s=0.6$, $p_{\text{target}}=0.31$ against $0.24$ at the same token $F_1$), while at $s=0.8$ uniform erasure is slightly ahead. Neither kernel is better across strengths, and the cost is the same, so we use uniform erasure in the main text.

\paragraph{Fluency.} We measure fluency by the perplexity of the output under Qwen2.5-0.5B. Perplexity falls steadily as the strength grows, from $44.5$ for the unchanged sources to $29.5$ at $s=0.5$ and $11.9$ at $s=0.9$, while regeneration from a fully masked canvas gives $26.8$, and $25.0$ with the source in the prompt. Renoise-denoise therefore never makes the text less fluent than the source. Lower perplexity here implies that the text is closer to what the generator would write, not that it is of higher quality.

\paragraph{Regeneration with the source in the prompt.} This baseline gives the denoiser full information about the source and reaches token $F_1=0.56$ with $p_{\text{target}}=0.57$. That point lies on or slightly above the renoise-denoise curve between $s=0.7$ and $0.8$, at $77$ NFEs against $55$ to $64$. Regeneration without the source ($s=1$) keeps almost nothing of it ($F_1=0.05$) and moves the sentiment less than $s=0.8$ or $0.9$ do.

\begin{table*}[hbt!]\centering\small
\caption{\textbf{Uniform against confidence-ranked erasure on language.} Renoise-denoise with LLaDA-8B-Instruct, where $s$ is the masking probability and $s=1$ masks every token of the source. Mean $\pm$ s.e.\ over $669$ (source, instruction) pairs at seed $0$. NFE is the mean number of network calls per update. $p_{\text{target}}$ is the DistilBERT SST-2 probability of the target sentiment, over sentiment instructions only. PPL is the Qwen2.5-0.5B perplexity of the output, for uniform erasure. The row $s=0$ is the unchanged source. The last row regenerates from a fully masked canvas with the source appended to the instruction.}
\label{tab:lang-erasure}
\begin{tabular}{@{}lcccccc@{}}
\toprule
 & NFE & \multicolumn{2}{c}{Token $F_1$ to source $\uparrow$} & \multicolumn{2}{c}{$p_{\text{target}}$ $\uparrow$} & PPL \\
\cmidrule(lr){3-4}\cmidrule(lr){5-6}
$s$ & unif.\ / conf. & uniform & confidence & uniform & confidence & uniform \\
\midrule
0 (source) & 0 & 1.000 & 1.000 & --- & --- & 44.5\,{\scriptsize$\pm$1.1} \\
\midrule
0.1 & \phantom{0}9.1 / \phantom{0}8.6 & 0.961\,{\scriptsize$\pm$0.001} & 0.965\,{\scriptsize$\pm$0.001} & 0.098\,{\scriptsize$\pm$0.014} & 0.110\,{\scriptsize$\pm$0.015} & 41.7\,{\scriptsize$\pm$1.1} \\
0.2 & 16.3 / 16.4 & 0.931\,{\scriptsize$\pm$0.001} & 0.906\,{\scriptsize$\pm$0.001} & 0.097\,{\scriptsize$\pm$0.014} & 0.091\,{\scriptsize$\pm$0.014} & 39.5\,{\scriptsize$\pm$1.0} \\
0.3 & 27.0 / 24.1 & 0.860\,{\scriptsize$\pm$0.002} & 0.844\,{\scriptsize$\pm$0.002} & 0.110\,{\scriptsize$\pm$0.015} & 0.109\,{\scriptsize$\pm$0.015} & 35.3\,{\scriptsize$\pm$0.8} \\
0.4 & 34.2 / 31.8 & 0.802\,{\scriptsize$\pm$0.002} & 0.778\,{\scriptsize$\pm$0.002} & 0.128\,{\scriptsize$\pm$0.016} & 0.131\,{\scriptsize$\pm$0.016} & 32.7\,{\scriptsize$\pm$0.8} \\
0.5 & 42.0 / 39.4 & 0.730\,{\scriptsize$\pm$0.003} & 0.702\,{\scriptsize$\pm$0.002} & 0.160\,{\scriptsize$\pm$0.018} & 0.217\,{\scriptsize$\pm$0.020} & 29.5\,{\scriptsize$\pm$0.8} \\
0.6 & 50.0 / 47.1 & 0.617\,{\scriptsize$\pm$0.003} & 0.618\,{\scriptsize$\pm$0.003} & 0.241\,{\scriptsize$\pm$0.021} & 0.311\,{\scriptsize$\pm$0.023} & 24.7\,{\scriptsize$\pm$0.5} \\
0.7 & 55.4 / 54.7 & 0.540\,{\scriptsize$\pm$0.004} & 0.512\,{\scriptsize$\pm$0.003} & 0.366\,{\scriptsize$\pm$0.024} & 0.402\,{\scriptsize$\pm$0.025} & 22.5\,{\scriptsize$\pm$0.5} \\
0.8 & 64.1 / 62.4 & 0.376\,{\scriptsize$\pm$0.003} & 0.390\,{\scriptsize$\pm$0.003} & 0.594\,{\scriptsize$\pm$0.025} & 0.561\,{\scriptsize$\pm$0.025} & 15.0\,{\scriptsize$\pm$0.3} \\
0.9 & 68.7 / 70.1 & 0.296\,{\scriptsize$\pm$0.003} & 0.267\,{\scriptsize$\pm$0.003} & 0.621\,{\scriptsize$\pm$0.025} & 0.667\,{\scriptsize$\pm$0.024} & 11.9\,{\scriptsize$\pm$0.2} \\
1 (regen.) & 76.6 / 76.8 & 0.047\,{\scriptsize$\pm$0.001} & 0.047\,{\scriptsize$\pm$0.001} & 0.274\,{\scriptsize$\pm$0.018} & 0.293\,{\scriptsize$\pm$0.019} & 26.8\,{\scriptsize$\pm$0.6} \\
\midrule
Regen., source in prompt & 76.8 / 76.8 & 0.560\,{\scriptsize$\pm$0.008} & 0.557\,{\scriptsize$\pm$0.008} & 0.569\,{\scriptsize$\pm$0.025} & 0.567\,{\scriptsize$\pm$0.025} & 25.0\,{\scriptsize$\pm$0.8} \\
\bottomrule
\end{tabular}
\end{table*}

\section{Video Experiments}
\label{app: video}

\paragraph{Video setup.}
We use LTX-Video~\citep{hacohen2024ltxvideorealtimevideolatent} (2B parameters, v0.9.8, timestep-distilled) in bfloat16 with its multi-scale pipeline, with a first denoising pass at $2/3$ resolution, a learned $2\times$ latent spatial upsampler, and a short refinement pass, producing $97$ frames at $768{\times}512$ and 24\,fps (about $4$\,s). Text is encoded with the T5 encoder provided with the model. Following the distilled checkpoint's defaults, we use no classifier-free or spatio-temporal guidance and deterministic Euler sampling. The first pass uses the model's fixed 7-step schedule $\sigma \in \{1, 0.9937, 0.9875, 0.9812, 0.975, 0.9094, 0.725\}$ and the refinement pass uses $\{0.9094, 0.725, 0.4219\}$. Our source clips are generated by the same model from 7 prompts (e.g., a cat walking through a flower garden, a woman crossing a city street), so every source lies on the model's own data manifold. Each source is paired with one or more target prompts covering attribute, lighting, style, weather, subject and scene changes (15 pairs over four update-size tiers). For renoise-denoise at strength $s$, we encode the source with the VAE, form $y = (1-s)\,x + s\,\epsilon$ in the first-pass latent space, and run the remaining schedule steps $\sigma \le s$ under the new prompt, followed by the usual refinement pass. Since the distilled model accepts only its own schedule timesteps, $s$ is restricted to schedule values $s \in \{0.725, 0.9094, 0.975, 0.9812, 0.9875, 0.9937\}$, with $s{=}0$ (the source) and $s{=}1$ (full regeneration under the new prompt) as endpoints, and 3 seeds per pair. We report CLIP-T (ViT-L/14, averaged over 16 frames) to the new and original prompts, and LPIPS (AlexNet) and pixel MSE to the source. Note that outputs pass through the VAE decoder (decode timestep $0.05$) and refinement pass, so even updates that preserve the source are not pixel-identical to it. All generations ran on a single NVIDIA A100 80\,GB GPU, and the metrics were computed on CPU.

\begin{figure}[hbt!]
    \centering
    \includegraphics[width=1\linewidth]{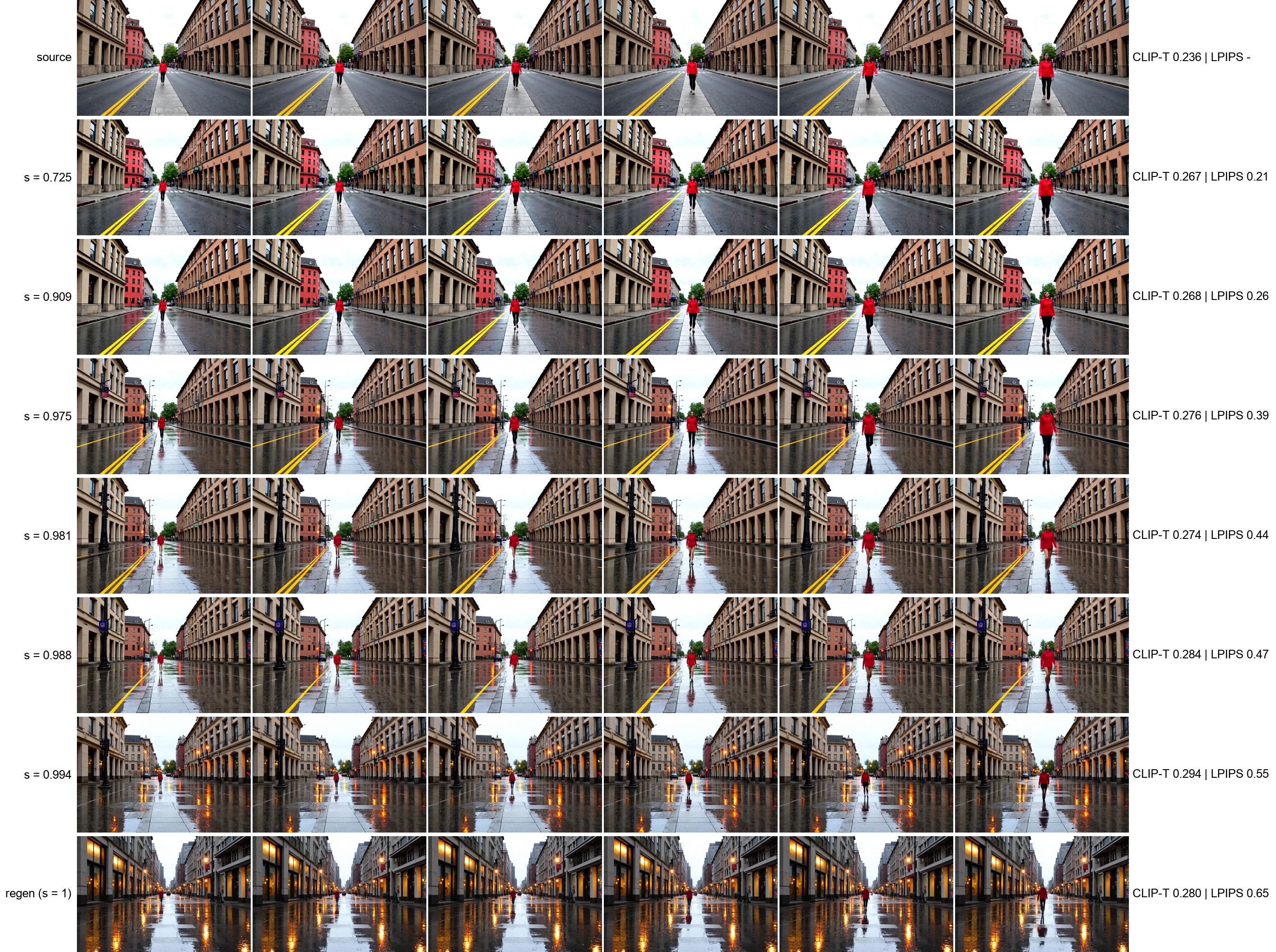}
    \caption{\textbf{City walk $\to$ rainy street.} Prompt: ``rainy street, wet pavement reflecting streetlights.'' At $s=0.725$ and $0.909$ the road turns slightly darker and glossier, and everything else stays as in the source: the street layout, the yellow center lines, the red building on the left, and the walker in red. At $s=0.975$ the asphalt becomes wet and reflects the facades and the walker, while the scene keeps its layout. At $s=0.981$ and $0.988$ the reflections strengthen and street lamps appear. At $s=0.994$ the lamps are lit and the yellow lines fade, and CLIP-T is highest ($0.294$). Regeneration shows a different street with lit shop windows reflected in the road, at a lower CLIP-T ($0.280$) and a higher LPIPS ($0.65$ against $0.55$).}
    \label{fig:video streelights wet}
\end{figure}

\begin{figure}
    \centering
    \includegraphics[width=0.6\linewidth]{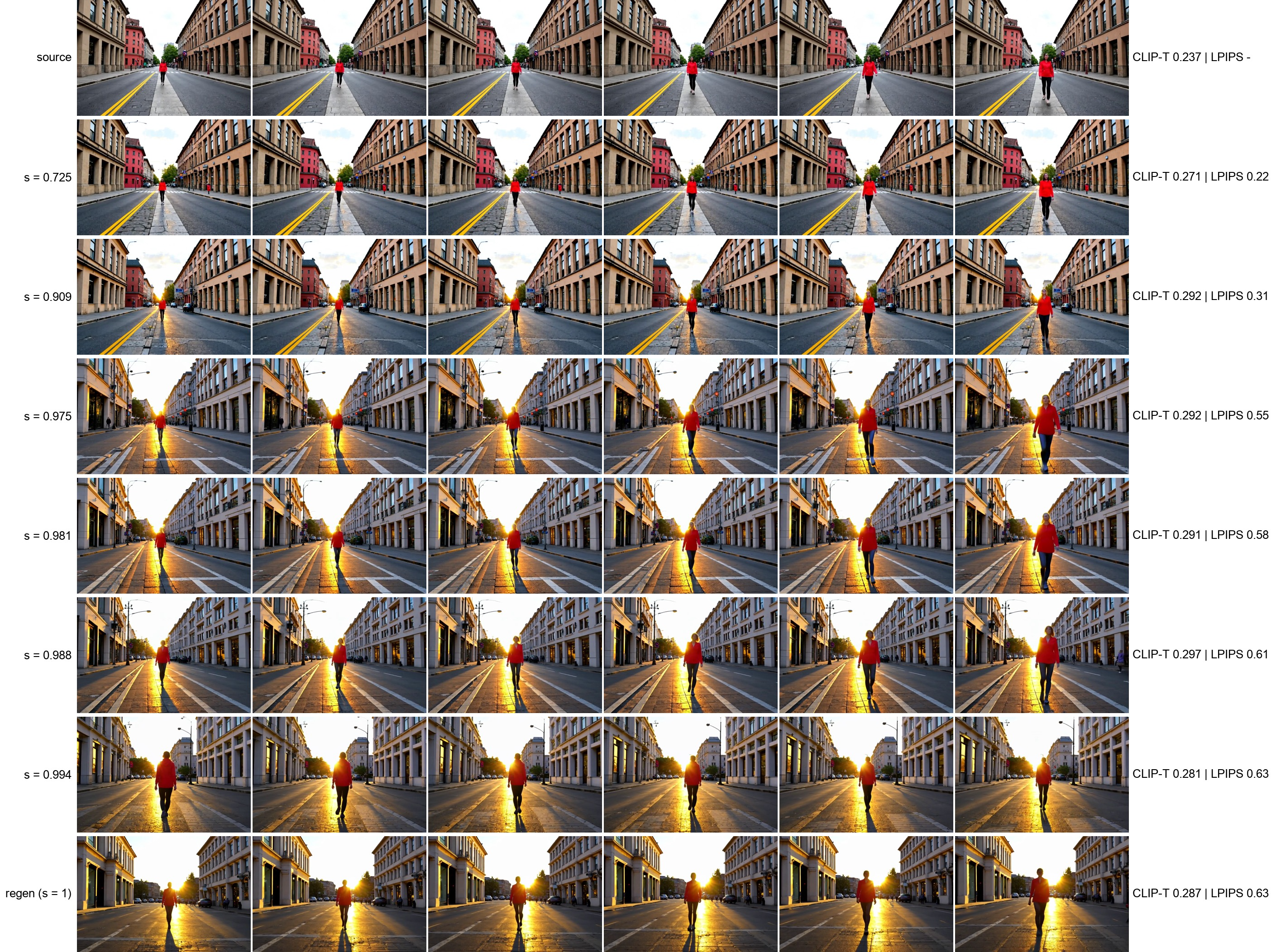}
\caption{\textbf{City walk $\to$ sunset.} At $s=0.725$ the clip is almost unchanged (LPIPS $0.22$), apart from a few clouds in the sky. At $s=0.909$ a low sun appears at the end of the street and the walker casts a long shadow toward the camera, while the buildings, the red facade on the left, the yellow center lines, and the walker's path stay as in the source. This row already reaches the CLIP-T of $s=0.975$ ($0.292$) at a much lower LPIPS ($0.31$ against $0.55$). From $s=0.975$ the scene itself changes. The facades turn into pale stone with street lamps, the yellow lines become white markings, and the road glows in the low light, but the walker in red still comes toward the camera along the same line. At $s=0.994$ the walker turns away from the camera, and regeneration shows a different street with the walker in silhouette against the sun, at the same LPIPS ($0.63$) and a lower CLIP-T than $s=0.988$.}
    \label{fig:video person sunlight}
\end{figure}

\begin{figure}[hbt!]
    \centering
    \includegraphics[width=0.6\linewidth]{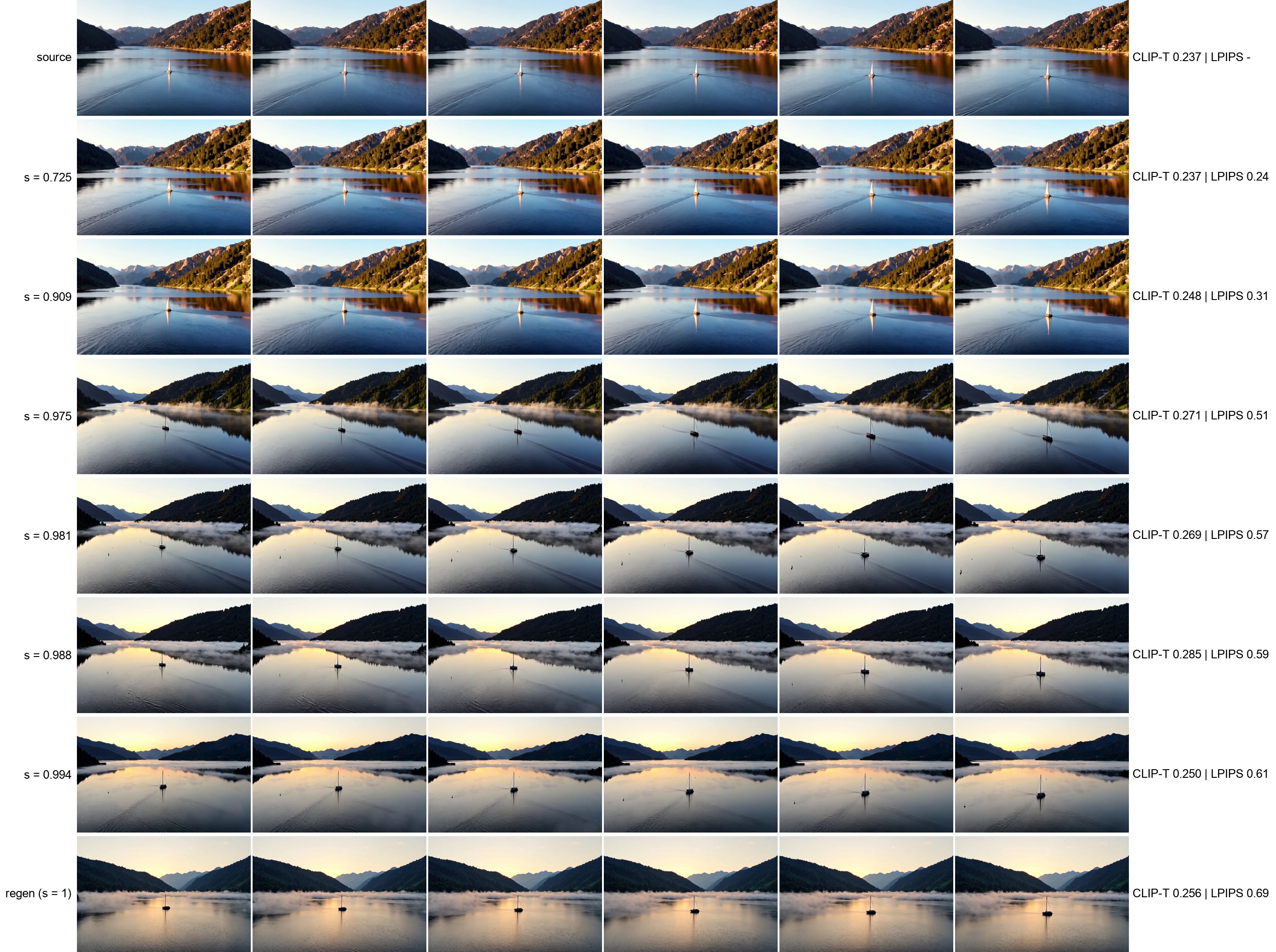}

\caption{\textbf{Sailboat on a lake $\to$ fog.} At $s=0.725$ and $0.909$ the clip stays close to the source, with the same sailboat, wake, shoreline, and sunlit hillside, and CLIP-T barely moves ($0.237$ and $0.248$). At $s=0.975$ a low bank of fog forms along the far shore and the light turns cooler, while the hillside on the right, the mountain line, and the boat with its wake keep their place. At $s=0.981$ and $0.988$ the fog spreads across the water and the sky brightens to dawn at the horizon. $s=0.988$ gives the highest CLIP-T in the sweep ($0.285$). At $s=0.994$ the mountains are redrawn and the fog thins, and CLIP-T drops to $0.250$. Regeneration frames a different valley with the boat in the center. Its CLIP-T ($0.256$) is below that of $s=0.975$ to $0.988$, at a higher LPIPS ($0.69$ against $0.51$ to $0.59$).}
 
    \label{fig:video sailboats marina}
\end{figure}

\begin{figure}[hbt!]
    \centering
    \includegraphics[width=\linewidth]{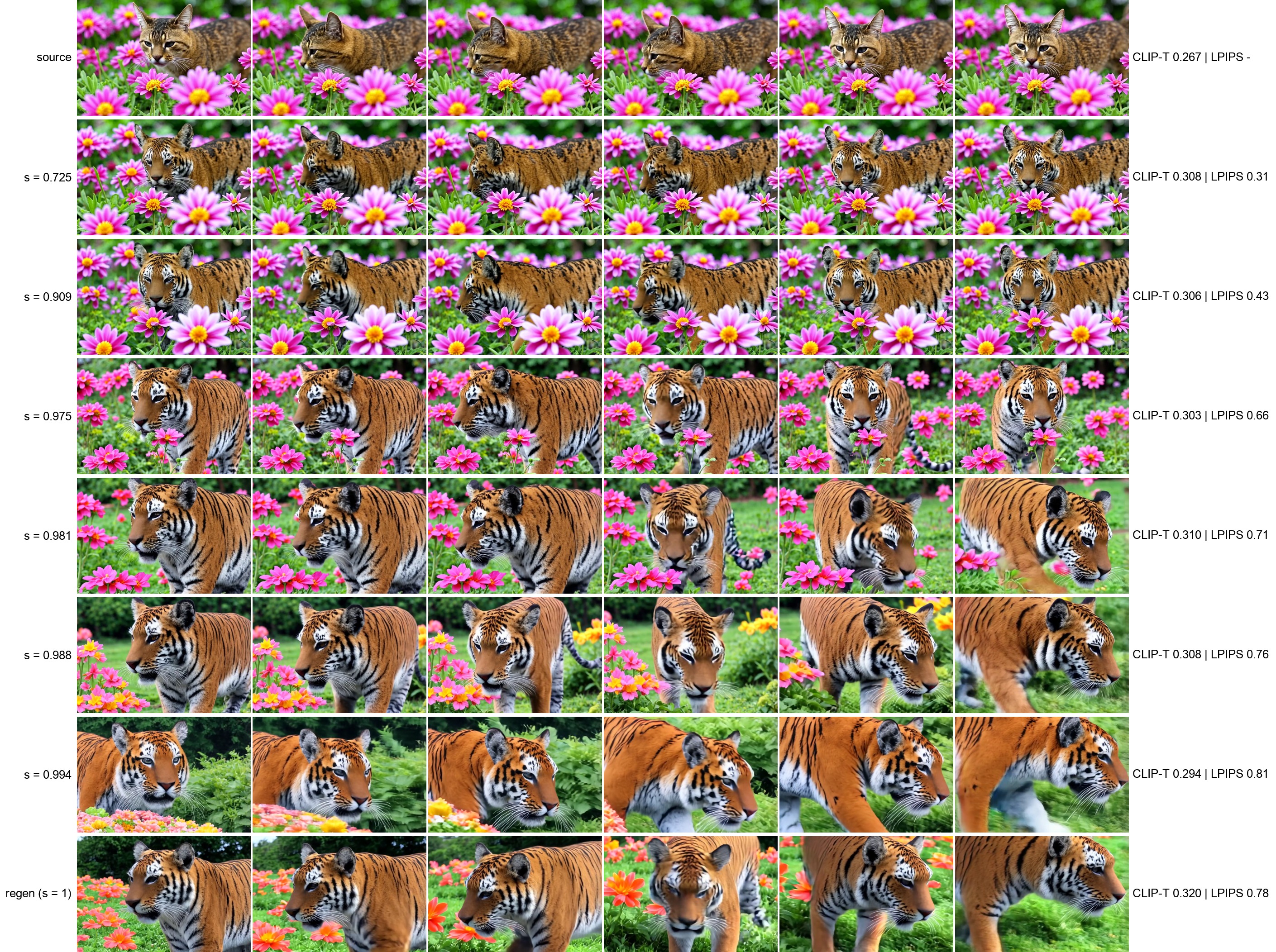}
    
\caption{\textbf{House cat $\to$ tiger.} Prompt: ``tiger.'' At $s=0.725$ tiger stripes and orange fur appear on the cat, and the cat's crouching pose and every flower stay where they were (LPIPS $0.31$). At $s=0.909$ the face becomes a tiger's while the body still follows the cat's motion. At $s=0.975$ a full tiger walks through the same field of pink flowers, now larger and in a new pose (LPIPS $0.66$). From $s=0.988$ the flowers give way to green foliage, and at $s=0.994$ the clip is close to regeneration. CLIP-T to ``tiger'' is already $0.308$ at $s=0.725$ and stays near $0.30$ to $0.31$ up to regeneration ($0.320$), so most of the accuracy is gained at the lowest strength, while faithfulness keeps falling.}
    \label{fig:video cat to tiger}
\end{figure}

\begin{figure}[hbt!]
    \centering
\includegraphics[width=0.64\linewidth]{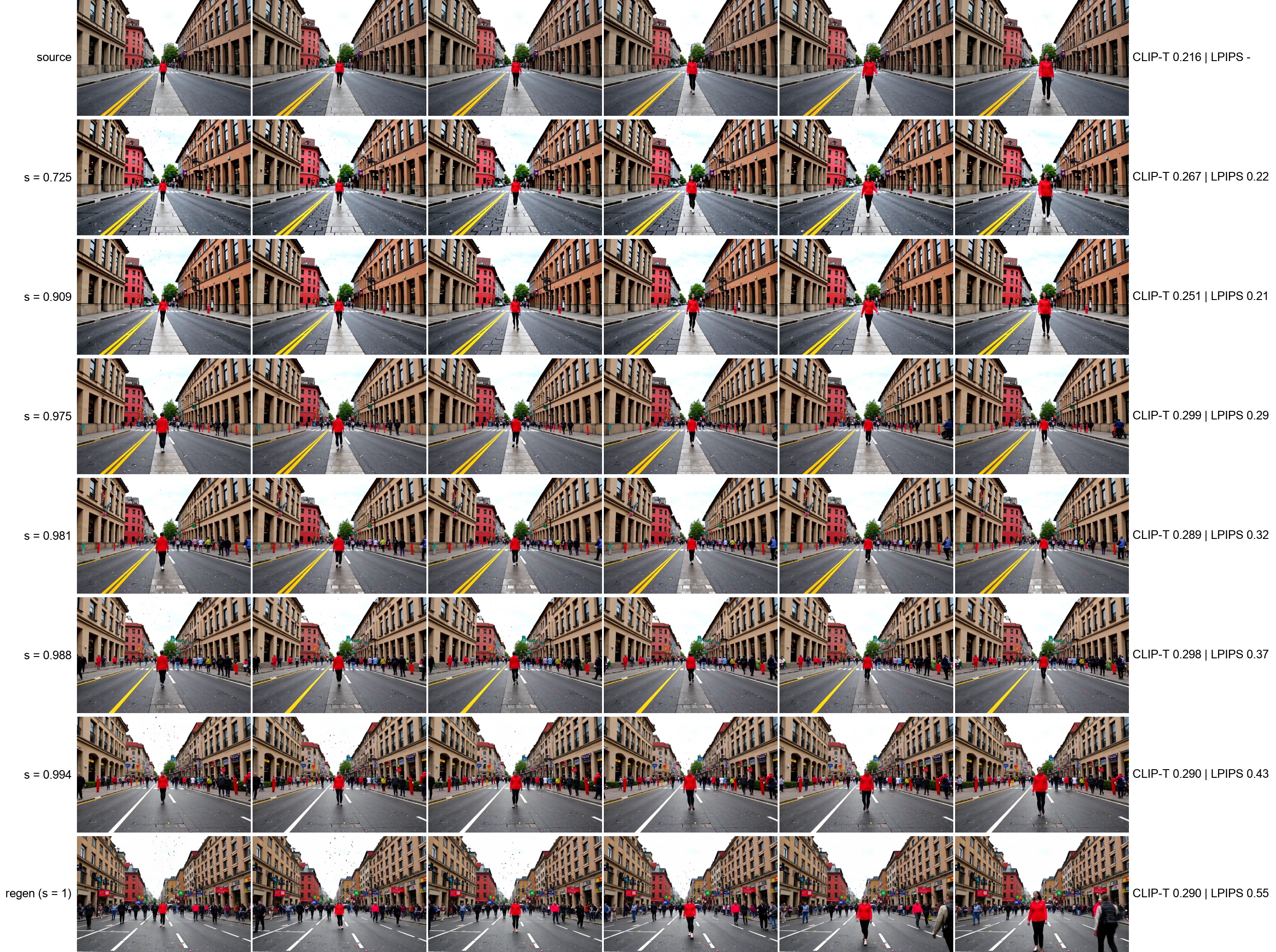}
\caption{\textbf{City walk $\to$ festival parade.} Prompt: ``street through a crowded festival parade with confetti.'' At $s=0.725$ and $0.909$ the clip is nearly unchanged apart from color. At $s=0.975$ a line of spectators appears along both sidewalks, while the buildings, the yellow center lines, and the walker in red stay in place (LPIPS $0.29$). The crowd thickens at $s=0.981$ and $0.988$. At $s=0.994$ the yellow lines become white lane markings and confetti appears in the sky at the top left. RD at $s=0.975$ already exceeds regeneration in CLIP-T ($0.299$ against $0.290$) at about half its LPIPS ($0.29$ against $0.55$).}
    \label{fig:video person to festival}
\end{figure}

\begin{figure}
    \centering
\includegraphics[width=0.63\linewidth]{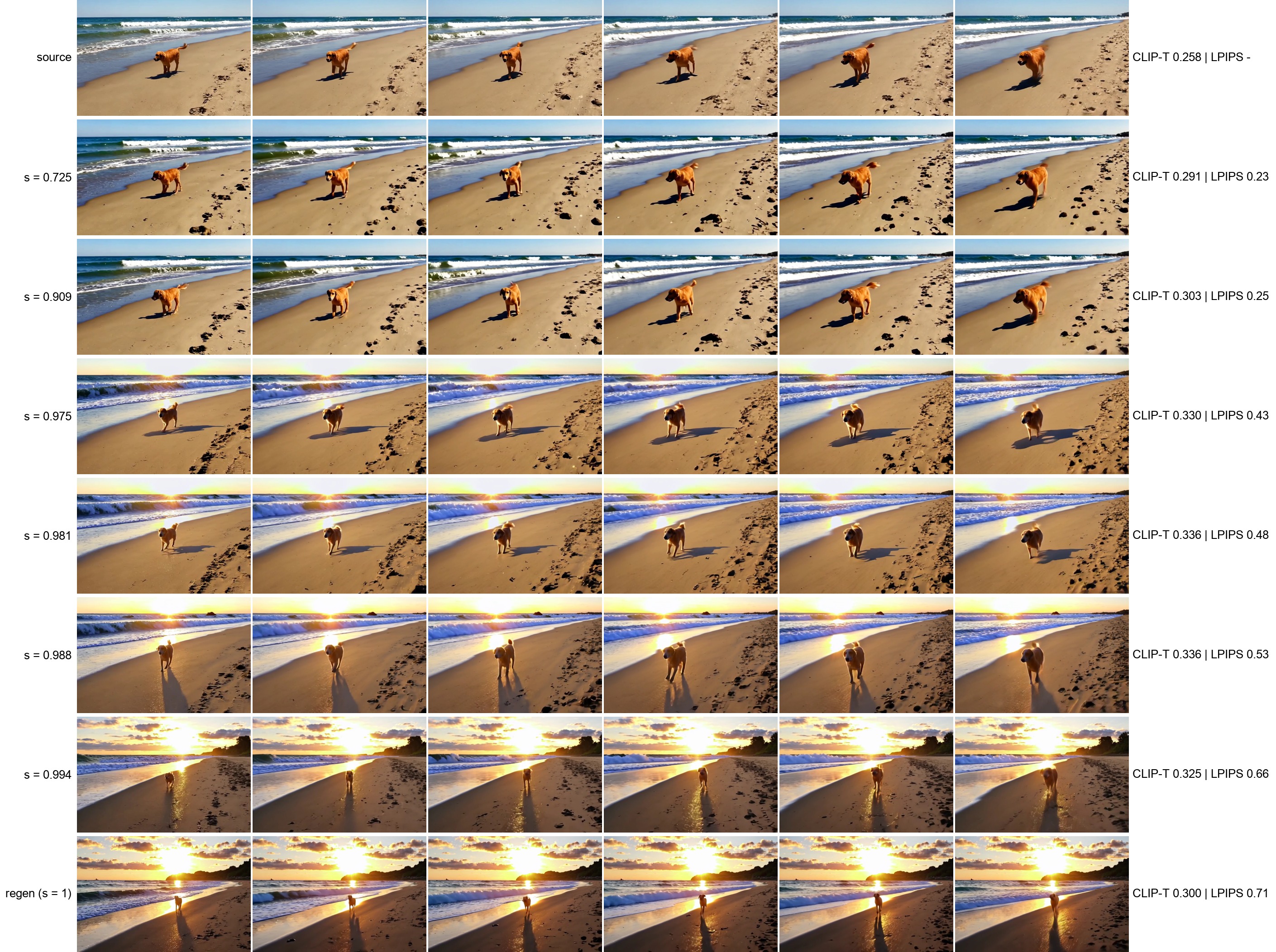}

\caption{\textbf{Dog on a beach $\to$ golden sun.} Prompt: ``add golden sun.'' At $s=0.725$ and $0.909$ the clip is close to the source. At $s=0.975$ warm light enters from the upper left, the waves catch the light, and the dog casts a long shadow, while the beach, the footprints, and the dog's path stay as in the source. At $s=0.988$ the sun itself appears near the horizon with golden reflections on the water, and by $s=0.994$ the scene is a sunset with the dog in silhouette. CLIP-T peaks at $s=0.981$ and $0.988$ ($0.336$), above regeneration ($0.300$), at a lower LPIPS ($0.48$ to $0.53$ against $0.71$).}
    \label{fig:video add golden sun}
\end{figure}

\begin{figure}
    \centering
\includegraphics[width=\linewidth]{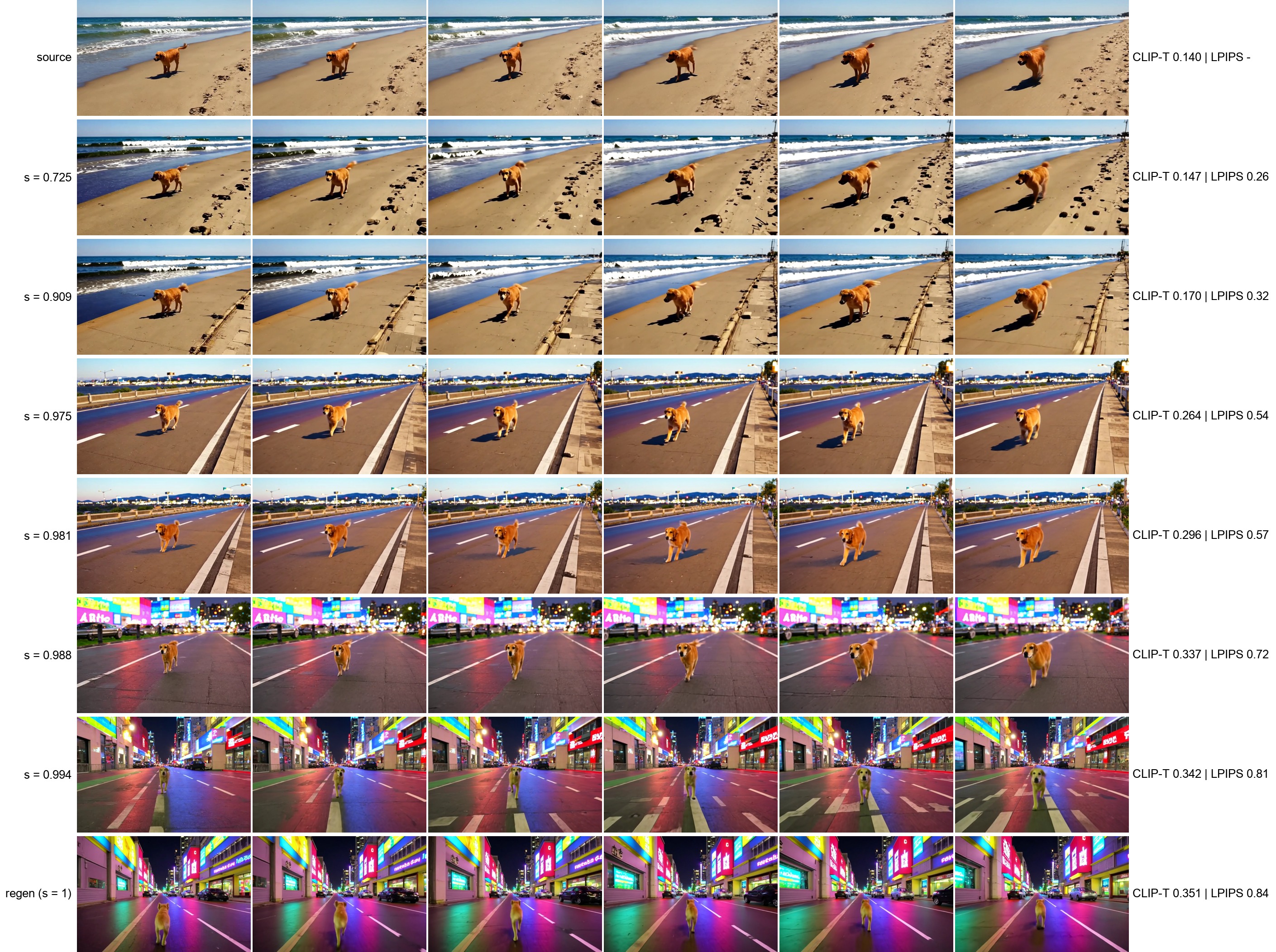}
\caption{\textbf{Dog on a beach $\to$ city street.} Up to $s=0.725$ the beach is intact, with darker sand and stronger waves. At $s=0.909$ (row 3) the ground already stops looking like sand. It becomes smooth and flat, and a straight edge appears along the waterline. At $s=0.975$ (row 4) the sand becomes asphalt with white lane markings, and the waves turn into a row of buildings along the horizon that keeps the shape of the wave crests. The dog keeps its position, its gait, and its shadow throughout these rows. At $s=0.988$ neon signs and night lighting appear, and at $s=0.994$ the clip is a neon-lit street like regeneration, with the dog reduced to a small figure. CLIP-T rises from $0.147$ to $0.342$ over these strengths, and the largest jump is between $s=0.909$ and $0.975$.}
    \label{fig:video city to beach}
\end{figure}

\begin{figure}[hbt!]
    \centering    \includegraphics[width=0.4\linewidth]{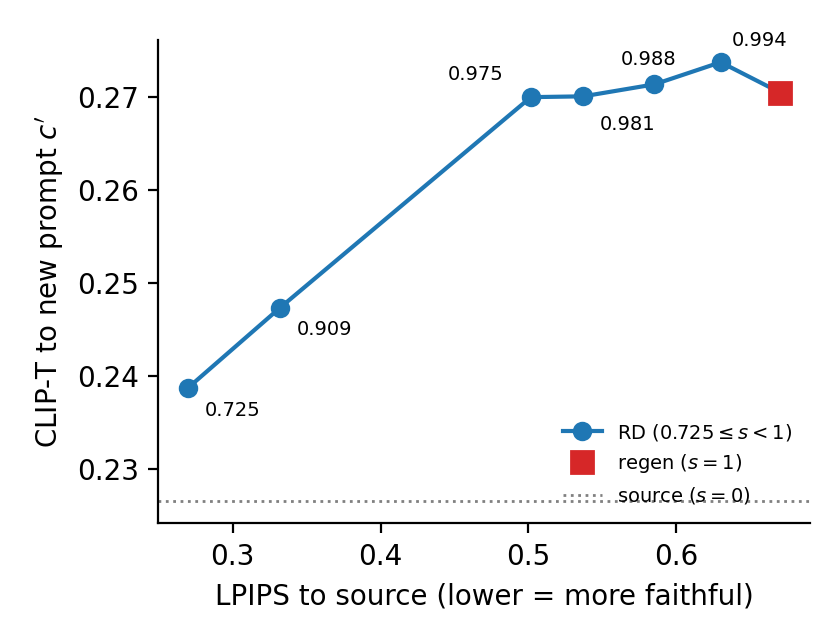}
    \caption{\textbf{Accuracy against faithfulness on video.} CLIP-T to the target prompt $c'$ against LPIPS to the source clip, averaged over the 45 clips of Table~\ref{tab:video_metrics}, with each point labeled by its renoising strength $s$. The square is regeneration ($s=1$), and the dotted line is the CLIP-T of the source clip ($s=0$). Accuracy rises steeply up to $s=0.975$ and then levels off, while LPIPS keeps growing. At $s=0.975$, renoise-denoise reaches the CLIP-T of regeneration ($0.270$ against $0.271$) at an LPIPS of $0.50$ instead of $0.67$, using 6 instead of 10 denoiser calls. The extra noise beyond this point costs faithfulness without improving accuracy.}
    \label{fig:clips vs lpips}
\end{figure}

\subsection{Quantitative Results}
\label{app:video-metrics}
\Cref{tab:video_metrics} reports accuracy and faithfulness across renoising strengths for LTX-Video. Accuracy is the CLIP-T similarity (ViT-L/14, averaged over 16 frames) to the target prompt $c'$, and we also report it to the source prompt $c$. Faithfulness is the LPIPS (AlexNet) distance and pixel MSE to the source clip.

The numbers follow the tradeoff of Theorem \ref{thm:main-tradeoff}. As $s$ grows, similarity to $c'$ increases and similarity to $c$ decreases, while both distances to the source grow monotonically. Similarity to the target overtakes similarity to the source between $s=0.909$ and $s=0.975$, so most of the update happens over a narrow range of strengths close to $1$, as for images (\cref{fig:cat2tiger}). Beyond this range accuracy saturates. For instance, we see that from $s=0.975$ on, CLIP-T to $c'$ stays between $0.270$ and $0.274$, within one standard error of regeneration ($0.271$). Faithfulness, in contrast, keeps degrading. At $s=0.975$ the LPIPS distance to the source is $25\%$ lower than for regeneration ($0.502$ against $0.670$) and the pixel MSE is $46\%$ lower ($0.0591$ against $0.1090$). Renoise-denoise therefore reaches the accuracy of regeneration while staying markedly closer to the source clip, and the extra noise between $s=0.975$ and $s=1$ only costs faithfulness.
\begin{table}[t]\centering\small
\caption{\textbf{Accuracy, faithfulness, and cost of renoise-denoise on video.} Mean $\pm$ standard error over 45 clips (15 prompt pairs, 3 seeds) with LTX-Video (2B, timestep-distilled). NFE counts denoiser calls as first pass $+$ refinement pass. The first pass runs at $2/3$ resolution and uses only the steps of the distilled schedule below $s$. The refinement pass always takes 3 steps. CLIP-T is the CLIP ViT-L/14 text-frame similarity averaged over 16 frames, to the target prompt $c'$ (higher is better) and to the source prompt $c$ (lower is better). LPIPS (AlexNet) and pixel MSE are measured against the source clip (lower is more faithful). The row $s=0$ is the source clip itself and $s=1$ is regeneration. At $s=0.975$ (shaded), renoise-denoise matches the CLIP-T of regeneration ($0.270$ against $0.271$) with $25\%$ lower LPIPS, $46\%$ lower pixel MSE, and 6 instead of 10 denoiser calls.  Scoring the source clip against itself gives LPIPS $0.09$, from resizing and decoding, so this is the lowest LPIPS any output can reach.}
\setlength{\tabcolsep}{3.5pt}
\begin{tabular}{@{}lccccc@{}}
\toprule
$s$ & NFE & CLIP-T to $c'$ $\uparrow$ & CLIP-T to $c$ $\downarrow$ & LPIPS $\downarrow$ & Pixel MSE $\downarrow$ \\
\midrule
0 (source) & --- & 0.227\,{\scriptsize$\pm$0.006} & 0.283\,{\scriptsize$\pm$0.004} & --- & --- \\
\midrule
0.725 & 1+3 & 0.239\,{\scriptsize$\pm$0.007} & 0.275\,{\scriptsize$\pm$0.005} & 0.270\,{\scriptsize$\pm$0.007} & 0.0172\,{\scriptsize$\pm$0.0012} \\
0.909 & 2+3 & 0.247\,{\scriptsize$\pm$0.007} & 0.267\,{\scriptsize$\pm$0.005} & 0.332\,{\scriptsize$\pm$0.011} & 0.0278\,{\scriptsize$\pm$0.0022} \\
\rowcolor{rowhl} 0.975 & 3+3 & 0.270\,{\scriptsize$\pm$0.006} & 0.247\,{\scriptsize$\pm$0.007} & 0.502\,{\scriptsize$\pm$0.020} & 0.0591\,{\scriptsize$\pm$0.0052} \\
0.981 & 4+3 & 0.270\,{\scriptsize$\pm$0.006} & 0.244\,{\scriptsize$\pm$0.007} & 0.537\,{\scriptsize$\pm$0.021} & 0.0687\,{\scriptsize$\pm$0.0057} \\
0.988 & 5+3 & 0.271\,{\scriptsize$\pm$0.006} & 0.236\,{\scriptsize$\pm$0.008} & 0.585\,{\scriptsize$\pm$0.022} & 0.0826\,{\scriptsize$\pm$0.0065} \\
0.994 & 6+3 & 0.274\,{\scriptsize$\pm$0.007} & 0.232\,{\scriptsize$\pm$0.009} & 0.630\,{\scriptsize$\pm$0.022} & 0.0966\,{\scriptsize$\pm$0.0065} \\
\midrule
1 (regen.) & 7+3 & 0.271\,{\scriptsize$\pm$0.007} & 0.224\,{\scriptsize$\pm$0.008} & 0.670\,{\scriptsize$\pm$0.019} & 0.1090\,{\scriptsize$\pm$0.0065} \\
\bottomrule
\end{tabular}
\label{tab:video_metrics}
\end{table}

\begin{table*}[t]\centering\small
\caption{\textbf{Video metrics by update-size tier.} Tier 1: attribute/lighting; 2: style/weather/material; 3: subject/motion; 4: scene. CLIP-T to the new prompt and LPIPS to the source, mean over pairs $\times$ 3 seeds. Bold: highest CLIP-T per tier, always below $s=1$.}
\label{tab:video_metrics_tier}
\begin{tabular}{@{}lcccccccc@{}}
\toprule
 & \multicolumn{2}{c}{Tier 1 (3 pairs)} & \multicolumn{2}{c}{Tier 2 (4 pairs)} & \multicolumn{2}{c}{Tier 3 (4 pairs)} & \multicolumn{2}{c}{Tier 4 (4 pairs)} \\
\cmidrule(lr){2-3} \cmidrule(lr){4-5} \cmidrule(lr){6-7} \cmidrule(lr){8-9}
$s$ & CLIP-T$\uparrow$ & LPIPS$\downarrow$ & CLIP-T$\uparrow$ & LPIPS$\downarrow$ & CLIP-T$\uparrow$ & LPIPS$\downarrow$ & CLIP-T$\uparrow$ & LPIPS$\downarrow$ \\
\midrule
0 (source) & 0.254 & --- & 0.225 & --- & 0.259 & --- & 0.175 & --- \\
0.725 & 0.264 & 0.25 & 0.223 & 0.26 & 0.273 & 0.28 & 0.202 & 0.28 \\
0.909 & 0.271 & 0.30 & 0.229 & 0.31 & 0.280 & 0.34 & 0.215 & 0.36 \\
0.975 & \textbf{0.281} & 0.47 & 0.243 & 0.45 & \textbf{0.284} & 0.47 & 0.274 & 0.61 \\
0.981 & 0.279 & 0.51 & 0.247 & 0.49 & 0.282 & 0.49 & 0.275 & 0.65 \\
0.988 & 0.276 & 0.54 & 0.249 & 0.56 & 0.277 & 0.53 & \textbf{0.284} & 0.70 \\
0.994 & 0.278 & 0.57 & \textbf{0.252} & 0.62 & \textbf{0.284} & 0.57 & 0.282 & 0.74 \\
1 (regen.) & 0.273 & 0.59 & 0.247 & 0.67 & 0.280 & 0.63 & 0.283 & 0.77 \\
\bottomrule
\end{tabular}
\end{table*}

\subsection{Choosing the Strength with Algorithm~\ref{algorithm: backtracking choice of the renoising strength}}
\label{app:video-strength}

We run Algorithm~\ref{algorithm: backtracking choice of the renoising strength} on the same 45 clips as Table~\ref{tab:video_metrics}. For each clip we draw one $\epsilon$ and probe the six schedule strengths $s_k\in\{0.725, 0.909, 0.975, 0.981, 0.988, 0.994\}$, with $s=0$ (keeping the source) as an extra option through $\hat J_0=0$. At each $s_k$ we form $y_k=(1-s_k)x+s_k\epsilon$ and make one call under $c'$ and one under $c$. From the two predictions $\hat x_1$ we compute the accuracy rate $g_k$ of Lemma~\ref{lemma: accuracy error = velocity disagreement} and the faithfulness estimate $\hat F_k=\|\hat x_1(y_k,1-s_k,c')-x\|^2$, both in the first-pass latent space. The probe and the update start from the same latent $y_{k^\ast}$, so the selected update is exactly the renoise-denoise output at $s_{k^\ast}$. The probes cost 2 NFEs per strength, or 12 for the full grid. Because nothing in the probes depends on $\lambda$, we replay the selection rule offline for 60 log-spaced values $\lambda\in[1.8\times10^{-6}, 1.17]$.

\paragraph{The weight $\lambda$ is a usable dial.} Table~\ref{tab:video-lambda} reports the per-clip choice. As $\lambda$ grows from about $10^{-4}$ to $0.1$, the mean selected strength moves smoothly from $s^\ast\approx 0.99$ to keeping the source, and the useful range is roughly $\lambda\in[10^{-3}, 0.1]$. Choosing $s^\ast$ per clip is at or slightly above the fixed-strength frontier. Its CLIP-T to $c'$ exceeds that of an achievable fixed-strength baseline at the same mean LPIPS by $+0.001$ to $+0.006$, with the largest gain at $\lambda\approx 2.5\times10^{-3}$. These gains are small, and since the 45 clips come from only 15 prompt pairs, we do not claim they are significant. A single global strength, chosen by averaging $g_k$ and $\hat F_k$ over clips, steps through the fixed strengths as $\lambda$ grows and therefore lies on the fixed-strength curve by construction.

\begin{table}[t]\centering\small
\caption{\textbf{Per-clip choice of the strength on video.} Algorithm~\ref{algorithm: backtracking choice of the renoising strength} without early stopping, averaged over 45 clips. ``vs.\ fixed $s$'' is the CLIP-T to $c'$ minus that of the fixed-strength baseline at the same mean LPIPS, obtained by mixing the two neighboring fixed strengths across clips. Small $\lambda$ selects strengths close to regeneration, and large $\lambda$ keeps the source. Bold: largest gain.}
\label{tab:video-lambda}
\begin{tabular}{@{}lcccc@{}}
\toprule
$\lambda$ & mean $s^\ast$ & CLIP-T to $c'$ $\uparrow$ & vs.\ fixed $s$ & LPIPS $\downarrow$ \\
\midrule
$\le 1.1\times10^{-5}$ & 0.994 & 0.2738 & $+0.000$ & 0.630 \\
$6.7\times10^{-5}$ & 0.993 & 0.2725 & $-0.001$ & 0.628 \\
$1.7\times10^{-4}$ & 0.991 & 0.2724 & $\phantom{+}0.000$ & 0.605 \\
$4.1\times10^{-4}$ & 0.985 & 0.2718 & $+0.001$ & 0.562 \\
$1.0\times10^{-3}$ & 0.970 & 0.2699 & $+0.000$ & 0.500 \\
$2.5\times10^{-3}$ & 0.918 & 0.2596 & $\mathbf{+0.006}$ & 0.379 \\
$6.3\times10^{-3}$ & 0.873 & 0.2474 & $+0.001$ & 0.322 \\
$1.6\times10^{-2}$ & 0.657 & 0.2415 & $+0.004$ & 0.253 \\
$3.9\times10^{-2}$ & 0.387 & 0.2365 & $+0.003$ & 0.148 \\
$9.6\times10^{-2}$ & 0.129 & 0.2284 & $\phantom{+}0.000$ & 0.050 \\
$\ge 0.24$ & 0 & 0.2265 & $\phantom{+}0.000$ & 0 \\
\bottomrule
\end{tabular}
\end{table}

\textbf{Early stopping.} Stopping after $m=1$ or $m=2$ consecutive increases of $\hat J$ gives nearly the same choices as scanning the whole grid. The three rules differ only for $\lambda$ between about $1.7\times10^{-4}$ and $10^{-3}$, and there by at most $0.001$ in CLIP-T.

\paragraph{Cost of the selection.} \Cref{tab:video-selector-cost} reports the cost of running Algorithm~\ref{algorithm: backtracking choice of the renoising strength} per clip. Probes are made in order of increasing $s$, each costs two single-step calls ($\hat x_1$ under $c'$ and under $c$), and early stopping halts after $m$ consecutive increases of $\hat J$. The update then runs the schedule steps at or below $s^\ast$ and the $3$ refinement steps. Probe calls run in the first pass at $2/3$ resolution and take $0.039$\,s each on an H200, about a third of a refinement call. For $\lambda$ up to about $10^{-2}$, where the rule selects $s^\ast\ge 0.88$ on average, per-clip selection is nonetheless slower than regeneration. At $\lambda=10^{-3}$ with $m=1$, it needs $15.2$ NFEs and $1.43$\,s against $10$ NFEs and $1.09$\,s, and it is cheaper only when it selects light updates or keeps the source. The rule can instead be run once on a few examples to calibrate a fixed strength for a family of updates, which then costs nothing at test time. A fixed $s=0.975$ costs $6$ NFEs and $1.07$\,s.

\begin{table}[t]\centering\small
\caption{\textbf{Cost of choosing the strength per clip on video.} $45$ clips ($15$ pairs, $3$ seeds). Total NFE counts the probes and the update, replayed exactly from the logged probes. Each probe costs two first-pass calls at $2/3$ resolution. Seconds are median times on one H200 for $97$ frames at $768\times512$, including VAE encoding and decoding, for a selector that encodes the prompt and the source once.}
\label{tab:video-selector-cost}
\setlength{\tabcolsep}{4pt}
\begin{tabular}{@{}lccccc@{}}
\toprule
 & & \multicolumn{3}{c}{Total NFE} & Seconds \\
\cmidrule(lr){3-5}\cmidrule(lr){6-6}
$\lambda$ & mean $s^\ast$ & full grid & $m=2$ & $m=1$ & $m=1$ \\
\midrule
$1.8\times10^{-6}$ & 0.994 & 21.0 & 21.0 & 21.0 & 1.67 \\
$1.0\times10^{-3}$ & 0.970 & 18.7 & 17.4 & 15.2 & 1.43 \\
$2.5\times10^{-3}$ & 0.918 & 17.3 & 14.2 & 12.0 & 1.30 \\
$5.0\times10^{-3}$ & 0.881 & 16.8 & 13.1 & 10.5 & 1.24 \\
$1.6\times10^{-2}$ & 0.657 & 15.6 & 9.7 & 7.7 & 1.02 \\
$0.12$ & 0 (source) & 12.0 & 4.0 & 2.0 & 0.08 \\
\midrule
Regeneration ($s=1$) & & \multicolumn{3}{c}{10} & 1.09 \\
Fixed $s=0.975$ & & \multicolumn{3}{c}{6} & 1.07 \\
\bottomrule
\end{tabular}
\end{table}

\textbf{The faithfulness estimate.} Table~\ref{tab:video-fhat} compares $\hat F_k$ with the actual squared distance between the first-pass output latent and $x$. The estimate is exact at the lightest strength and underestimates the distance by $15\%$ at heavy noise, in the expected direction. $\hat x_1$ is the posterior mean of the output, so $\|\hat x_1-x\|^2$ leaves out the spread of the output around that mean, which grows with $s$. So, the selection rule slightly under-counts the faithfulness cost of high noise, and $s^\ast$ is biased slightly upward.

\begin{table}[hbt!]\centering\small
\caption{\textbf{The faithfulness estimate $\hat F$ against the actual distance on video.} Mean over 45 clips of $\hat F_k=\|\hat x_1(y_k,1-s_k,c')-x\|^2$ and of the actual squared distance $F$ between the first-pass output latent and $x$, both in units of $10^5$.}
\label{tab:video-fhat}
\begin{tabular}{@{}lcccccc@{}}
\toprule
$s$ & 0.725 & 0.909 & 0.975 & 0.981 & 0.988 & 0.994 \\
\midrule
$\hat F$ & 0.81 & 1.85 & 3.39 & 3.69 & 4.04 & 4.35 \\
$F$ & 0.81 & 2.01 & 3.89 & 4.33 & 4.83 & 5.29 \\
$\hat F/F$ & 1.000 & 0.923 & 0.880 & 0.862 & 0.851 & 0.848 \\
\bottomrule
\end{tabular}
\end{table}

\begin{figure}[hbt!]
    \centering\includegraphics[width=0.9\linewidth]{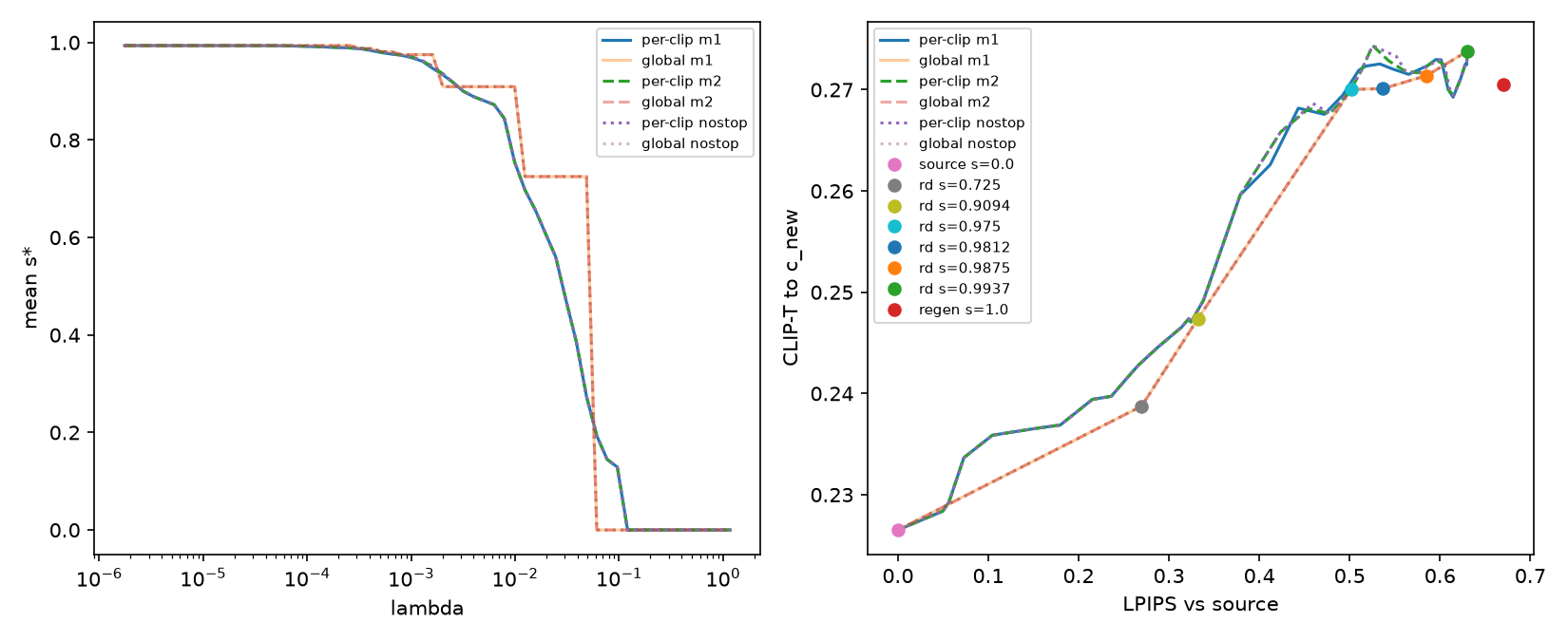}
    
\caption{\textbf{Choosing the strength with Algorithm~\ref{algorithm: backtracking choice of the renoising strength} on video.} Left: mean selected strength $s^\ast$ against the faithfulness weight $\lambda$. Right: CLIP-T to $c'$ against LPIPS to the source for the per-clip choice and for one global strength, with the fixed strengths of Table~\ref{tab:video_metrics} as dots. Solid and dashed lines are the per-clip and global choices, for early stopping after $m=1$ or $m=2$ increases of $\hat J$ and for no early stopping, which overlap almost exactly. As $\lambda$ grows, the per-clip choice moves smoothly from $s^\ast\approx 0.99$ to keeping the source, while the global choice steps through the schedule strengths and lies on the fixed-strength curve. The per-clip curve sits at or slightly above the fixed-strength curve, by at most $0.006$ in CLIP-T (Table~\ref{tab:video-lambda}).}

    \label{fig:tradeoff lambda vs s}
\end{figure}

\subsection{Further Metrics and Comparison with a Conditioning Swap}
\label{app:video-swap}

\paragraph{Further metrics.} \Cref{tab:video-extended} extends Table~\ref{tab:video_metrics} to the $9$ near-field pairs and adds four metrics. The DINOv2 distance to the source rises steadily with the strength, from $0.22$ at $s=0.725$ to $0.57$ at regeneration on the main pairs, and orders the strengths as LPIPS does. The CLIP-T of the worst frame stays $0.01$ to $0.02$ below the mean CLIP-T, so the gain in accuracy is not carried by a few frames. On the near-field pairs, CLIP-T peaks at $s=0.975$ ($0.278$) and is lower at regeneration ($0.270$). On the main pairs, the frame-to-frame variation of DINOv2 features and the optical-flow warp error stay within noise of the source at every strength. On the near-field pairs, whose sources are steadier, both measures grow with the strength, and the outputs of light updates stay close to the source, while the DINO variation of regeneration is more than twice that of the source.

\begin{table*}[t]\centering\small
\caption{\textbf{Extended video metrics.} Mean $\pm$ s.e.\ over clips, $3$ seeds per pair. CLIP-T (ViT-L/14) to the new prompt is averaged over $16$ frames, and the worst-frame CLIP-T is the minimum over those frames. LPIPS (AlexNet) and DINOv2 distance ($1-\cos$ of the CLS embeddings, per frame) are to the source clip. Temporal consistency: DINO variation is the mean $1-\cos$ between the DINOv2 embeddings of consecutive frames, and the warp error is the mean $L_1$ error (pixels in $[0,1]$) after warping each frame onto the next with RAFT flow, excluding occluded pixels. The source row scores the stored source clip against its re-decoded copy, so its LPIPS is the floor of the measurement. NFE counts first-pass and refinement steps.}
\label{tab:video-extended}
\setlength{\tabcolsep}{4pt}
\begin{tabular}{@{}lccccccc@{}}
\toprule
$s$ & NFE & CLIP-T $\uparrow$ & Worst-frame CLIP-T $\uparrow$ & LPIPS $\downarrow$ & DINOv2 dist.\ $\downarrow$ & DINO variation & Warp error \\
\midrule
\multicolumn{8}{@{}l}{\emph{$15$ main pairs}} \\
0 (source) & 0 & 0.220\,{\scriptsize$\pm$0.007} & 0.207\,{\scriptsize$\pm$0.007} & 0.089\,{\scriptsize$\pm$0.003} & 0.014\,{\scriptsize$\pm$0.001} & 0.0140\,{\scriptsize$\pm$0.0031} & 0.0066\,{\scriptsize$\pm$0.0005} \\
0.725 & 1+3 & 0.239\,{\scriptsize$\pm$0.007} & 0.224\,{\scriptsize$\pm$0.007} & 0.260\,{\scriptsize$\pm$0.007} & 0.216\,{\scriptsize$\pm$0.024} & 0.0122\,{\scriptsize$\pm$0.0025} & 0.0064\,{\scriptsize$\pm$0.0005} \\
0.909 & 2+3 & 0.247\,{\scriptsize$\pm$0.007} & 0.232\,{\scriptsize$\pm$0.007} & 0.332\,{\scriptsize$\pm$0.011} & 0.306\,{\scriptsize$\pm$0.030} & 0.0135\,{\scriptsize$\pm$0.0031} & 0.0066\,{\scriptsize$\pm$0.0005} \\
0.975 & 3+3 & 0.270\,{\scriptsize$\pm$0.006} & 0.253\,{\scriptsize$\pm$0.005} & 0.496\,{\scriptsize$\pm$0.020} & 0.458\,{\scriptsize$\pm$0.034} & 0.0164\,{\scriptsize$\pm$0.0037} & 0.0071\,{\scriptsize$\pm$0.0005} \\
0.981 & 4+3 & 0.269\,{\scriptsize$\pm$0.006} & 0.253\,{\scriptsize$\pm$0.006} & 0.532\,{\scriptsize$\pm$0.021} & 0.474\,{\scriptsize$\pm$0.034} & 0.0171\,{\scriptsize$\pm$0.0039} & 0.0070\,{\scriptsize$\pm$0.0006} \\
0.988 & 5+3 & 0.272\,{\scriptsize$\pm$0.006} & 0.254\,{\scriptsize$\pm$0.006} & 0.581\,{\scriptsize$\pm$0.022} & 0.499\,{\scriptsize$\pm$0.034} & 0.0168\,{\scriptsize$\pm$0.0034} & 0.0071\,{\scriptsize$\pm$0.0007} \\
0.994 & 6+3 & 0.274\,{\scriptsize$\pm$0.007} & 0.257\,{\scriptsize$\pm$0.007} & 0.627\,{\scriptsize$\pm$0.022} & 0.527\,{\scriptsize$\pm$0.035} & 0.0169\,{\scriptsize$\pm$0.0033} & 0.0076\,{\scriptsize$\pm$0.0008} \\
1 (regen.) & 7+3 & 0.272\,{\scriptsize$\pm$0.007} & 0.256\,{\scriptsize$\pm$0.006} & 0.669\,{\scriptsize$\pm$0.020} & 0.572\,{\scriptsize$\pm$0.034} & 0.0167\,{\scriptsize$\pm$0.0038} & 0.0072\,{\scriptsize$\pm$0.0007} \\
\midrule
\multicolumn{8}{@{}l}{\emph{$9$ near-field pairs}} \\
0 (source) & 0 & 0.245\,{\scriptsize$\pm$0.005} & 0.229\,{\scriptsize$\pm$0.005} & 0.096\,{\scriptsize$\pm$0.004} & 0.010\,{\scriptsize$\pm$0.000} & 0.0017\,{\scriptsize$\pm$0.0006} & 0.0037\,{\scriptsize$\pm$0.0003} \\
0.725 & 1+3 & 0.255\,{\scriptsize$\pm$0.005} & 0.240\,{\scriptsize$\pm$0.004} & 0.232\,{\scriptsize$\pm$0.005} & 0.109\,{\scriptsize$\pm$0.006} & 0.0019\,{\scriptsize$\pm$0.0006} & 0.0037\,{\scriptsize$\pm$0.0003} \\
0.909 & 2+3 & 0.266\,{\scriptsize$\pm$0.006} & 0.254\,{\scriptsize$\pm$0.006} & 0.302\,{\scriptsize$\pm$0.008} & 0.209\,{\scriptsize$\pm$0.020} & 0.0018\,{\scriptsize$\pm$0.0005} & 0.0039\,{\scriptsize$\pm$0.0003} \\
0.975 & 3+3 & 0.278\,{\scriptsize$\pm$0.007} & 0.258\,{\scriptsize$\pm$0.005} & 0.461\,{\scriptsize$\pm$0.019} & 0.346\,{\scriptsize$\pm$0.030} & 0.0024\,{\scriptsize$\pm$0.0005} & 0.0041\,{\scriptsize$\pm$0.0003} \\
0.981 & 4+3 & 0.277\,{\scriptsize$\pm$0.007} & 0.262\,{\scriptsize$\pm$0.006} & 0.492\,{\scriptsize$\pm$0.019} & 0.361\,{\scriptsize$\pm$0.026} & 0.0023\,{\scriptsize$\pm$0.0005} & 0.0042\,{\scriptsize$\pm$0.0003} \\
0.988 & 5+3 & 0.276\,{\scriptsize$\pm$0.007} & 0.263\,{\scriptsize$\pm$0.007} & 0.537\,{\scriptsize$\pm$0.020} & 0.386\,{\scriptsize$\pm$0.026} & 0.0033\,{\scriptsize$\pm$0.0007} & 0.0045\,{\scriptsize$\pm$0.0003} \\
0.994 & 6+3 & 0.273\,{\scriptsize$\pm$0.008} & 0.262\,{\scriptsize$\pm$0.007} & 0.582\,{\scriptsize$\pm$0.017} & 0.433\,{\scriptsize$\pm$0.023} & 0.0033\,{\scriptsize$\pm$0.0005} & 0.0052\,{\scriptsize$\pm$0.0004} \\
1 (regen.) & 7+3 & 0.270\,{\scriptsize$\pm$0.008} & 0.259\,{\scriptsize$\pm$0.009} & 0.629\,{\scriptsize$\pm$0.016} & 0.469\,{\scriptsize$\pm$0.025} & 0.0046\,{\scriptsize$\pm$0.0008} & 0.0060\,{\scriptsize$\pm$0.0006} \\
\bottomrule
\end{tabular}
\end{table*}

\begin{figure}[t]\centering
\includegraphics[width=\linewidth]{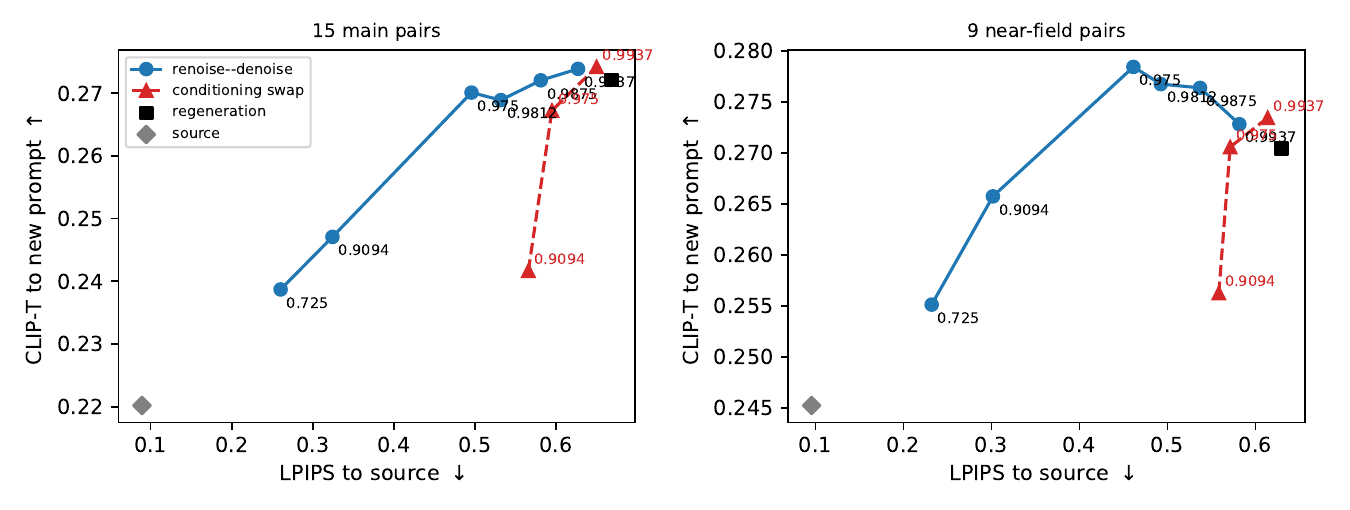}
\caption{\textbf{Renoise-denoise against a conditioning swap on video.} CLIP-T to the new prompt against LPIPS to the source, for the $15$ main pairs (left) and the $9$ near-field pairs (right), $3$ seeds each. Blue: renoise-denoise over the schedule strengths. Red: the swap at $s=0.909$, $0.975$, and $0.994$. The square is regeneration and the diamond the source, whose LPIPS ($0.09$) is the floor of the measurement. At each strength the swap lies to the right of renoise-denoise, farther from the source, at about the same or lower accuracy, and it costs the full $7+3$ NFEs. On the near-field pairs renoise-denoise is most accurate at $s=0.975$, above regeneration.}
\label{fig:video-swap}
\end{figure}

\paragraph{Conditioning swap.} A conditioning swap at strength $s$ samples from noise under the old prompt $c$ for the schedule steps above noise level $s$ and under the new prompt $c'$ for the remaining steps. It therefore always runs the full schedule ($7+3$ NFEs). Renoise-denoise at the same $s$ starts from the renoised source and runs only the remaining steps ($2+3$ at $s=0.909$, $3+3$ at $0.975$, and $6+3$ at $0.994$). \Cref{fig:video-swap} and \cref{tab:video-swap} compare the two. On both pair sets and at every strength, renoise-denoise is closer to the source in LPIPS and DINOv2 distance, and its CLIP-T is higher than the swap's or within one standard error of it. The gap in faithfulness is largest at the lightest strength (LPIPS $0.32$ against $0.57$ on the main pairs at $s=0.909$), presumably because the swap has already fixed the layout of a new sample by then. The swap is most favorable when it starts from the same noise as the source clip, which holds for seed $0$ because the sources were generated with seed $0$. Even then, renoise-denoise stays closer to the source (LPIPS $0.38$ against $0.52$ at $s=0.975$ on the main pairs).

\begin{table*}[t]\centering\small
\caption{\textbf{Renoise-denoise against a conditioning swap at the same strength.} Mean $\pm$ s.e.\ over clips. Renoise-denoise renoises the source latent to strength $s$ and denoises the remaining schedule under $c'$. The swap samples from noise under $c$ for the steps above $s$ and under $c'$ for the rest, so it always runs the full schedule. CLIP-T is to $c'$, and LPIPS and DINOv2 distance are to the source. Sources use seed $0$, so the seed-$0$ swap starts from the source's own noise, its most favorable case. Bold: the better of the two.}
\label{tab:video-swap}
\setlength{\tabcolsep}{4pt}
\begin{tabular}{@{}llcccccccc@{}}
\toprule
 & & \multicolumn{2}{c}{NFE} & \multicolumn{3}{c}{Renoise-denoise} & \multicolumn{3}{c}{Conditioning swap} \\
\cmidrule(lr){3-4}\cmidrule(lr){5-7}\cmidrule(lr){8-10}
 & $s$ & RD & swap & CLIP-T $\uparrow$ & LPIPS $\downarrow$ & DINO $\downarrow$ & CLIP-T $\uparrow$ & LPIPS $\downarrow$ & DINO $\downarrow$ \\
\midrule
Main, all seeds & 0.909 & 2+3 & 7+3 & \textbf{0.247}\,{\scriptsize$\pm$0.007} & \textbf{0.324}\,{\scriptsize$\pm$0.011} & \textbf{0.306}\,{\scriptsize$\pm$0.030} & 0.242\,{\scriptsize$\pm$0.008} & 0.566\,{\scriptsize$\pm$0.015} & 0.378\,{\scriptsize$\pm$0.026} \\
 & 0.975 & 3+3 & 7+3 & \textbf{0.270}\,{\scriptsize$\pm$0.006} & \textbf{0.496}\,{\scriptsize$\pm$0.020} & \textbf{0.458}\,{\scriptsize$\pm$0.034} & 0.267\,{\scriptsize$\pm$0.006} & 0.595\,{\scriptsize$\pm$0.015} & 0.476\,{\scriptsize$\pm$0.034} \\
 & 0.994 & 6+3 & 7+3 & 0.274\,{\scriptsize$\pm$0.007} & \textbf{0.627}\,{\scriptsize$\pm$0.022} & \textbf{0.527}\,{\scriptsize$\pm$0.035} & 0.274\,{\scriptsize$\pm$0.007} & 0.650\,{\scriptsize$\pm$0.017} & 0.554\,{\scriptsize$\pm$0.035} \\
\midrule
Main, seed 0 & 0.909 & 2+3 & 7+3 & 0.239\,{\scriptsize$\pm$0.012} & \textbf{0.255}\,{\scriptsize$\pm$0.014} & \textbf{0.284}\,{\scriptsize$\pm$0.051} & \textbf{0.248}\,{\scriptsize$\pm$0.013} & 0.460\,{\scriptsize$\pm$0.016} & 0.332\,{\scriptsize$\pm$0.053} \\
 & 0.975 & 3+3 & 7+3 & \textbf{0.268}\,{\scriptsize$\pm$0.011} & \textbf{0.382}\,{\scriptsize$\pm$0.034} & \textbf{0.385}\,{\scriptsize$\pm$0.067} & 0.265\,{\scriptsize$\pm$0.009} & 0.520\,{\scriptsize$\pm$0.029} & 0.427\,{\scriptsize$\pm$0.069} \\
 & 0.994 & 6+3 & 7+3 & \textbf{0.279}\,{\scriptsize$\pm$0.012} & \textbf{0.534}\,{\scriptsize$\pm$0.050} & \textbf{0.492}\,{\scriptsize$\pm$0.066} & 0.277\,{\scriptsize$\pm$0.012} & 0.586\,{\scriptsize$\pm$0.039} & 0.508\,{\scriptsize$\pm$0.065} \\
\midrule
Near-field, all seeds & 0.909 & 2+3 & 7+3 & \textbf{0.266}\,{\scriptsize$\pm$0.006} & \textbf{0.302}\,{\scriptsize$\pm$0.008} & \textbf{0.209}\,{\scriptsize$\pm$0.020} & 0.256\,{\scriptsize$\pm$0.007} & 0.558\,{\scriptsize$\pm$0.020} & 0.314\,{\scriptsize$\pm$0.021} \\
 & 0.975 & 3+3 & 7+3 & \textbf{0.278}\,{\scriptsize$\pm$0.007} & \textbf{0.461}\,{\scriptsize$\pm$0.019} & \textbf{0.346}\,{\scriptsize$\pm$0.030} & 0.271\,{\scriptsize$\pm$0.008} & 0.571\,{\scriptsize$\pm$0.020} & 0.370\,{\scriptsize$\pm$0.026} \\
 & 0.994 & 6+3 & 7+3 & 0.273\,{\scriptsize$\pm$0.008} & \textbf{0.582}\,{\scriptsize$\pm$0.017} & \textbf{0.433}\,{\scriptsize$\pm$0.023} & 0.273\,{\scriptsize$\pm$0.008} & 0.614\,{\scriptsize$\pm$0.018} & 0.434\,{\scriptsize$\pm$0.024} \\
\midrule
Near-field, seed 0 & 0.909 & 2+3 & 7+3 & \textbf{0.261}\,{\scriptsize$\pm$0.011} & \textbf{0.262}\,{\scriptsize$\pm$0.008} & \textbf{0.161}\,{\scriptsize$\pm$0.026} & 0.254\,{\scriptsize$\pm$0.010} & 0.440\,{\scriptsize$\pm$0.017} & 0.252\,{\scriptsize$\pm$0.033} \\
 & 0.975 & 3+3 & 7+3 & \textbf{0.276}\,{\scriptsize$\pm$0.013} & \textbf{0.352}\,{\scriptsize$\pm$0.018} & \textbf{0.276}\,{\scriptsize$\pm$0.044} & 0.271\,{\scriptsize$\pm$0.013} & 0.457\,{\scriptsize$\pm$0.020} & 0.311\,{\scriptsize$\pm$0.054} \\
 & 0.994 & 6+3 & 7+3 & \textbf{0.274}\,{\scriptsize$\pm$0.014} & \textbf{0.496}\,{\scriptsize$\pm$0.027} & \textbf{0.387}\,{\scriptsize$\pm$0.050} & 0.272\,{\scriptsize$\pm$0.015} & 0.532\,{\scriptsize$\pm$0.027} & 0.395\,{\scriptsize$\pm$0.052} \\
\bottomrule
\end{tabular}
\end{table*}

\subsection{Studying Streams of Conditions}
\label{app:video-streams}

The analysis in this paper covers a single update, but renoise-denoise can be applied repeatedly as the condition keeps changing. As a first indication, we run $6$ video streams of $4$ prompts each, at seed $0$. Each new prompt is added to the previous ones, and each update applies renoise-denoise at $s=0.975$ to the previous output under the accumulated prompt. The baseline regenerates each clip from noise under the same prompt. \Cref{tab:video-streams} shows that renoise-denoise changes the clip less than regeneration at every update, with CLIP-T within $0.02$ of regeneration, at $3+3$ instead of $7+3$ NFEs per update. The optical-flow warp error is about the same for both methods, apart from one spike for regeneration at the first update. With only $6$ streams at a single seed, we read this as comparable accuracy with more continuity at a lower cost, not as a significant gain, and we leave a study of streams to future work.

\begin{table}[t]\centering\small
\caption{\textbf{Streams of prompts on video.} Mean $\pm$ s.e.\ over $6$ streams at seed $0$. Each update adds a prompt and applies renoise-denoise (RD) at $s=0.975$ or regenerates from noise. CLIP-T is to the accumulated prompt, and LPIPS is to the clip before the update. RD costs $3+3$ NFEs per update and regeneration $7+3$. Bold: the better of the two.}
\label{tab:video-streams}
\setlength{\tabcolsep}{4pt}
\begin{tabular}{@{}lcccc@{}}
\toprule
 & \multicolumn{2}{c}{CLIP-T $\uparrow$} & \multicolumn{2}{c}{LPIPS to previous clip $\downarrow$} \\
\cmidrule(lr){2-3}\cmidrule(lr){4-5}
Update & RD & Regeneration & RD & Regeneration \\
\midrule
First prompt & 0.285\,{\scriptsize$\pm$0.021} & 0.285\,{\scriptsize$\pm$0.021} & --- & --- \\
1 & 0.256\,{\scriptsize$\pm$0.015} & \textbf{0.264}\,{\scriptsize$\pm$0.011} & \textbf{0.503}\,{\scriptsize$\pm$0.037} & 0.677\,{\scriptsize$\pm$0.027} \\
2 & 0.237\,{\scriptsize$\pm$0.011} & \textbf{0.257}\,{\scriptsize$\pm$0.008} & \textbf{0.519}\,{\scriptsize$\pm$0.031} & 0.628\,{\scriptsize$\pm$0.045} \\
3 & \textbf{0.252}\,{\scriptsize$\pm$0.005} & 0.246\,{\scriptsize$\pm$0.009} & \textbf{0.518}\,{\scriptsize$\pm$0.025} & 0.583\,{\scriptsize$\pm$0.035} \\
\bottomrule
\end{tabular}
\end{table}

\section{Robotics Experiments}

\label{app: robotics}
\textbf{Plan spaces.} The plan variable $Y_\tau$ can be instantiated in several spaces:
\begin{itemize}
    \item action space, $Y_\tau=A_\tau=(a_{\tau,1},\dots,a_{\tau,H})$,
    \item a latent skill space, where $Y_\tau$ is a latent plan decoded into actions by a low-level controller,
    \item subgoal space, where $Y_\tau$ contains waypoints such as pregrasp, grasp, lift, and place poses.
\end{itemize}
Other examples of such task changes are moving from ``place the mug on the left plate'' to ``place the mug on the right plate''.

\paragraph{Denoising, decoding, and rollouts.} Given a renoised plan $Y_{\tau,s}$ and the updated condition $c_{\tau+1}$, the denoising policy produces a candidate revised plan $\hat{Y}_{\tau+1}^{(s)} = D_\theta(Y_{\tau,s},o_\tau,c_{\tau+1})$. The candidate is decoded into actions $\hat{A}_{\tau+1}^{(s)}=\mathrm{Decode}(\hat{Y}_{\tau+1}^{(s)},o_\tau)$, where $\mathrm{Decode}$ is the identity for action-space plans. Executing or simulating the action sequence from the current robot state yields a candidate rollout $\hat{\tau}_{\tau+1}^{(s)}=\mathrm{Rollout}(x_\tau, \hat A_{\tau+1}^{(s)})$. 

When $s$ is close to $0$, the old plan stays mostly intact and denoising acts as a warm-started local revision, and when $s=1$ the old plan is erased and denoising is equivalent to full replanning.

For each candidate strength $s$ in a finite set $S\subset [0,1]$, a verifier, for instance a combination of collision checks and VLM feedback, evaluates the resulting plan. It checks whether the candidate plan accomplishes the updated task, is physically safe, and is sufficiently continuous with the previous plan.

\subsection{Experimental Results}

\paragraph{Robotics setup.}
We steer pretrained Diffusion Policy~\citep{chi2024diffusionpolicyvisuomotorpolicy} checkpoints (the released CNN/U-Net variants with low-dimensional state observations) on two tasks: Push-T, pushing a T-shaped block onto a target pose, and Robomimic Lift, grasping and lifting a cube with a 7-DoF Panda arm. Each policy conditions on the last 2 observations, predicts a 16-step action chunk, and samples it with 100 DDPM denoising steps. Mid-episode we change the task condition by teleporting the manipulated object: on Push-T the block is moved 100\,px in a random direction (kept inside the workspace and at least 80\,px from the agent) at a step drawn uniformly from $[60, 79]$. On Lift the cube is shifted 4\,cm horizontally in a random direction at a step in $[16, 27]$, while the arm is still approaching. The step is drawn per seed and shared by all arms, so arms are compared on identical episodes. 

After the change, a policy either replans from scratch (100 steps), keeps executing its previous plan, or applies renoise-denoise: the previous plan, shifted to the current time, is renoised to strength $s$ and denoised for the remaining $\lceil 100\,s \rceil$ scheduler steps (80/60/41/21 NFE for $s = 0.8/0.6/0.4/0.2$) conditioned on the new observations. With $s{=}0$ the custom sampler leaves the plan unchanged, and with $s{=}1$ it reproduces the policy's native sampler exactly (max abs.\ difference $0$). In the \emph{long-chunk} setting the remaining action chunk (15 actions) is executed open loop between plans, and the reaction plan is issued 2 steps after the change, so that both observations it conditions on postdate the change.

In the \emph{fixed-budget} setting each arm may spend at most $B \in \{7, 10, 20\}$ denoising steps per environment step: a plan costing $N$ steps is issued every $\lceil N/B \rceil$ steps, with a free full plan at $t{=}0$. Episodes are capped at 300 (Push-T) and 400 (Lift) steps. Success follows each environment's own criterion, and for Lift we additionally record the first step at which the cube rises 4\,cm. Each setting is evaluated on 50 seeds. Policies ran on single NVIDIA A100 GPUs and the simulators on CPU.

\subsection{Compute}
\label{app:robot-nfe}
The policy's sampler runs $100$ DDPM steps per plan. A renoise-denoise update at strength $s$ runs only the last $100s$ of these steps, rounded to the scheduler's grid, which gives $80$, $60$, $41$, and $21$ network calls for $s=0.8$, $0.6$, $0.4$, and $0.2$, and none for keeping the old plan ($s=0$).
 
 In the setting with long open-loop chunks, the plan made in reaction to the change differs between arms, and every other plan is a full $100$-step replan. The per-episode totals in \cref{tab:robot-nfe-chunk} therefore differ only slightly, by at most $100$ calls. Push-T episodes end when the task succeeds, so their totals also depend on episode length.

 In the setting with fixed budgets, each arm may spend at most $B$ network calls per environment step on average. An arm whose plan costs $N$ calls replans every $\lceil N/B\rceil$ steps, so a cheaper update can replan more often under the same budget. Because the replanning interval is a whole number of steps, the budget is a cap rather than an exact match, and cheap updates cannot use all of a large budget. For example, $s=0.2$ ($21$ calls) replans every $3$ steps at $B=10$ and every $2$ steps at $B=20$, spending $7.2$ to $10.9$ calls per step (\cref{tab:robot-nfe-budget}). At $B=20$ the $s=0.2$ and $s=0.4$ arms thus use roughly half to two thirds of the compute of full replanning. Values slightly above $B$ come from the initial $100$-call plan at $t=0$, which every arm receives and which is included in the totals.

\begin{table}[hbt!]
\centering
\caption{\textbf{Network calls with long open-loop chunks.} NFEs spent on the plan made in reaction to the change, and mean NFEs per episode over $50$ episodes. Only the reaction plan differs between arms.}
\label{tab:robot-nfe-chunk}
\small
\begin{tabular}{@{}lccc@{}}
\toprule
Arm & NFE at the reaction & NFE per episode, Push-T & NFE per episode, Lift \\
\midrule
Replan ($s=1$)         & 100 & 1836 & 2756 \\
$s=0.8$                & \phantom{0}80 & 1796 & 2736 \\
$s=0.6$                & \phantom{0}60 & 1794 & 2716 \\
$s=0.4$                & \phantom{0}41 & 1765 & 2697 \\
$s=0.2$                & \phantom{0}21 & 1735 & 2677 \\
Keep old plan ($s=0$)  & \phantom{00}0 & 1728 & 2656 \\
\midrule
No disturbance         & --- & 1588 & 2700 \\
\bottomrule
\end{tabular}
\end{table}

\begin{table}[hbt!]
\centering
\caption{\textbf{Network calls under a fixed budget.} Mean NFEs per environment step spent by each arm, against the cap $B$.}
\label{tab:robot-nfe-budget}
\small
\begin{tabular}{@{}lcccccc@{}}
\toprule
 & \multicolumn{3}{c}{Push-T} & \multicolumn{3}{c}{Lift} \\
\cmidrule(lr){2-4}\cmidrule(l){5-7}
Arm & $B=7$ & $B=10$ & $B=20$ & $B=7$ & $B=10$ & $B=20$ \\
\midrule
Replan ($s=1$) & 6.75 & 10.12 & 20.12 & 6.75 & 10.00 & 20.00 \\
$s=0.8$        & 6.85 & 10.20 & 20.20 & 6.85 & 10.05 & 20.05 \\
$s=0.6$        & 6.95 & 10.22 & 20.25 & 6.85 & 10.15 & 20.20 \\
$s=0.4$        & 7.13 & \phantom{0}8.52 & 14.00 & 7.01 & \phantom{0}8.35 & 13.88 \\
$s=0.2$        & 7.40 & \phantom{0}7.40 & 10.86 & 7.23 & \phantom{0}7.23 & 10.70 \\
\midrule
Vanilla (no budget) & \multicolumn{3}{c}{12.67} & \multicolumn{3}{c}{12.50} \\
\bottomrule
\end{tabular}
\end{table}

\begin{figure}[hbt!]
    \centering
    \includegraphics[width=0.65\linewidth]{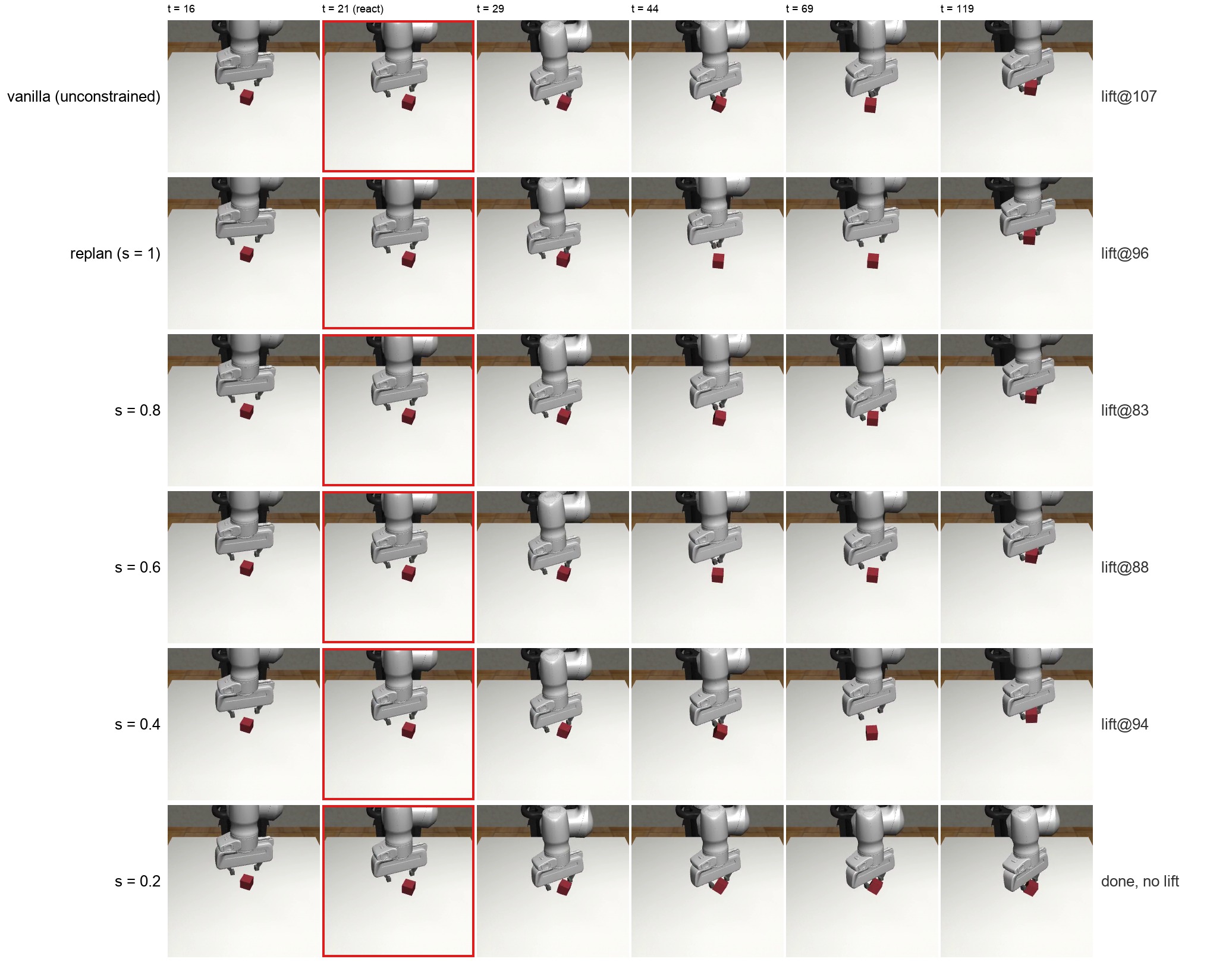}
\caption{\textbf{Lift, budget $B=7$.} The cube is moved about 4\,cm while the gripper is still approaching, and the first post-change plan is issued at $t=21$. At this tight budget a full replan is expensive and lifts at step 96. The updates at $s=0.8$, $0.6$, and $0.4$ reuse the approach already under way and lift earlier (steps 83, 88, and 94). The vanilla policy, which has no budget, lifts at step 107. At $s=0.2$ the plan adapts too little to the new cube position, and the episode ends without a lift.}
\label{fig:b7}
\end{figure}

\begin{figure}[hbt!]
    \centering
    \includegraphics[width=0.65\linewidth]{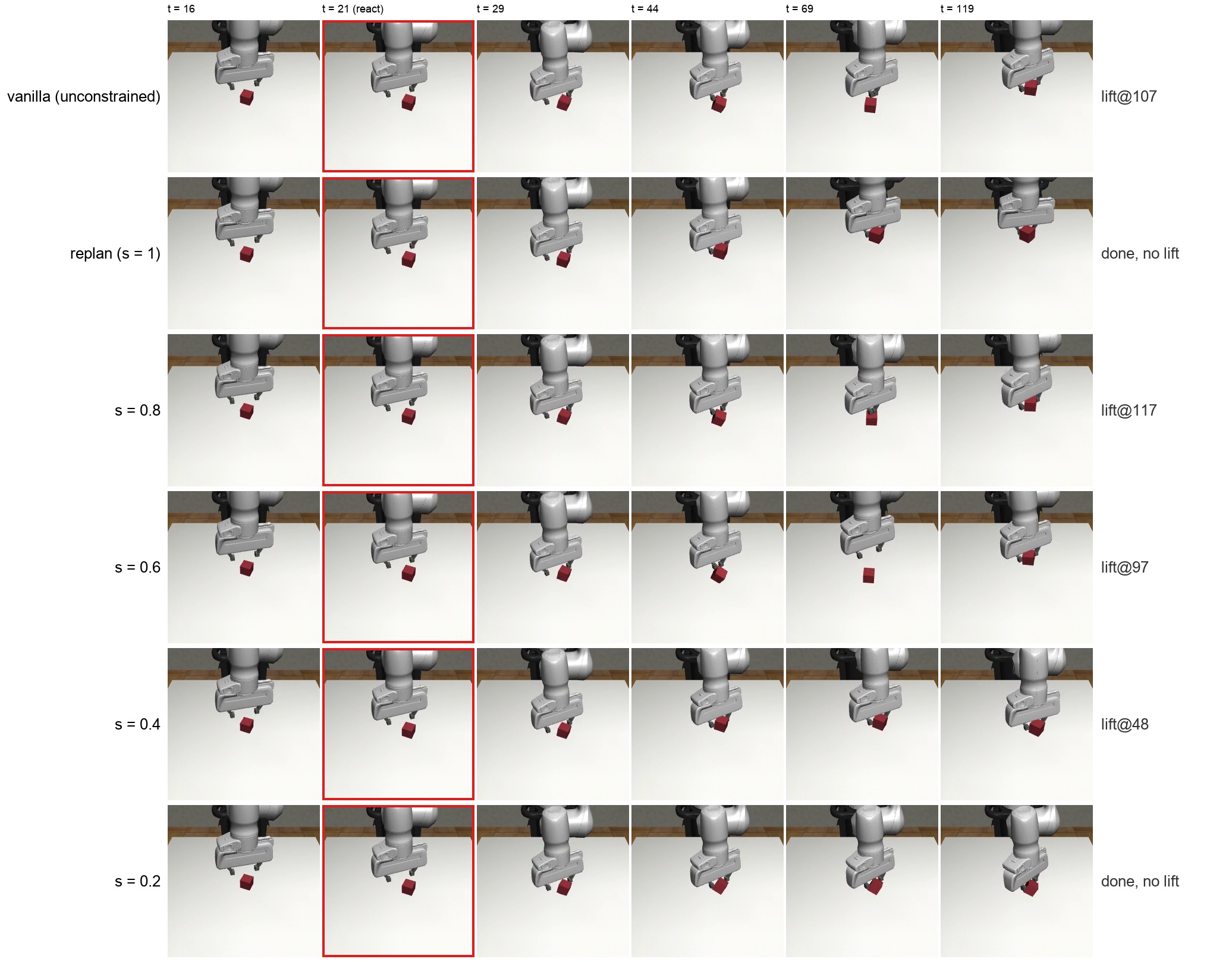}

\caption{\textbf{Lift, budget $B=10$.}  Here $s=0.4$ gives the best result and lifts at step 48, compared with 107 for the vanilla policy. Full replanning discards the approach under way and never lifts, and $s=0.2$ fails as at $B=7$. }
\label{fig:budget_lift_seed100000_b10}
\end{figure}

\begin{figure}[hbt!]
    \centering
    \includegraphics[width=0.65\linewidth]{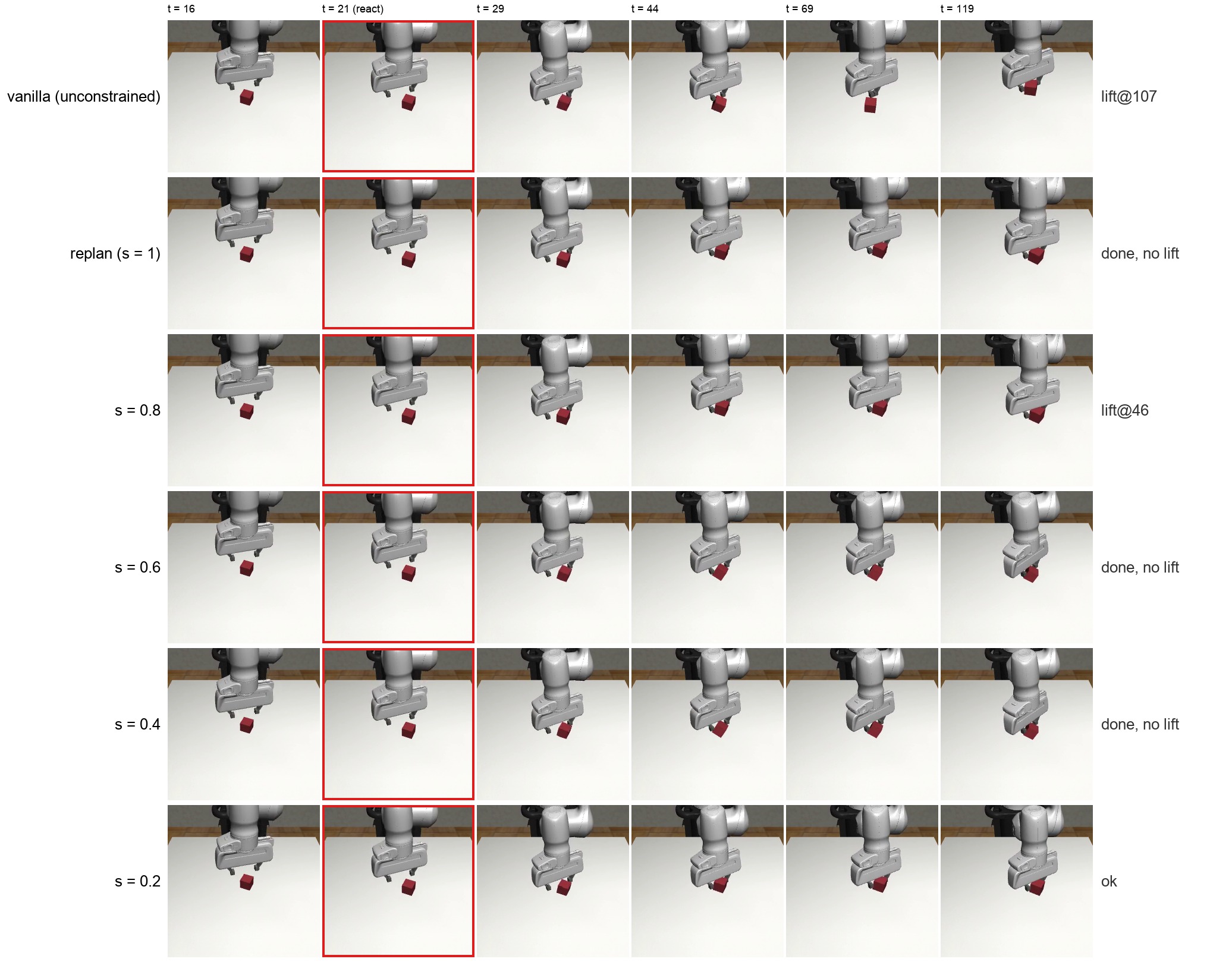}
\caption{\textbf{Lift, budget $B=20$.} Same episode with a larger budget. Now $s=0.8$ lifts first (step 46), while $s=0.6$, $s=0.4$, and the full replan end without a lift. Comparing to the previous figures, the best strength in a single episode changes with the budget, which is why we report success rates over 50 seeds (Table~\ref{tab:rob-success}).}
\label{fig:budget_lift_seed100000_b20}
\end{figure}

\begin{figure}[hbt!]
    \centering
    \includegraphics[width=0.65\linewidth]{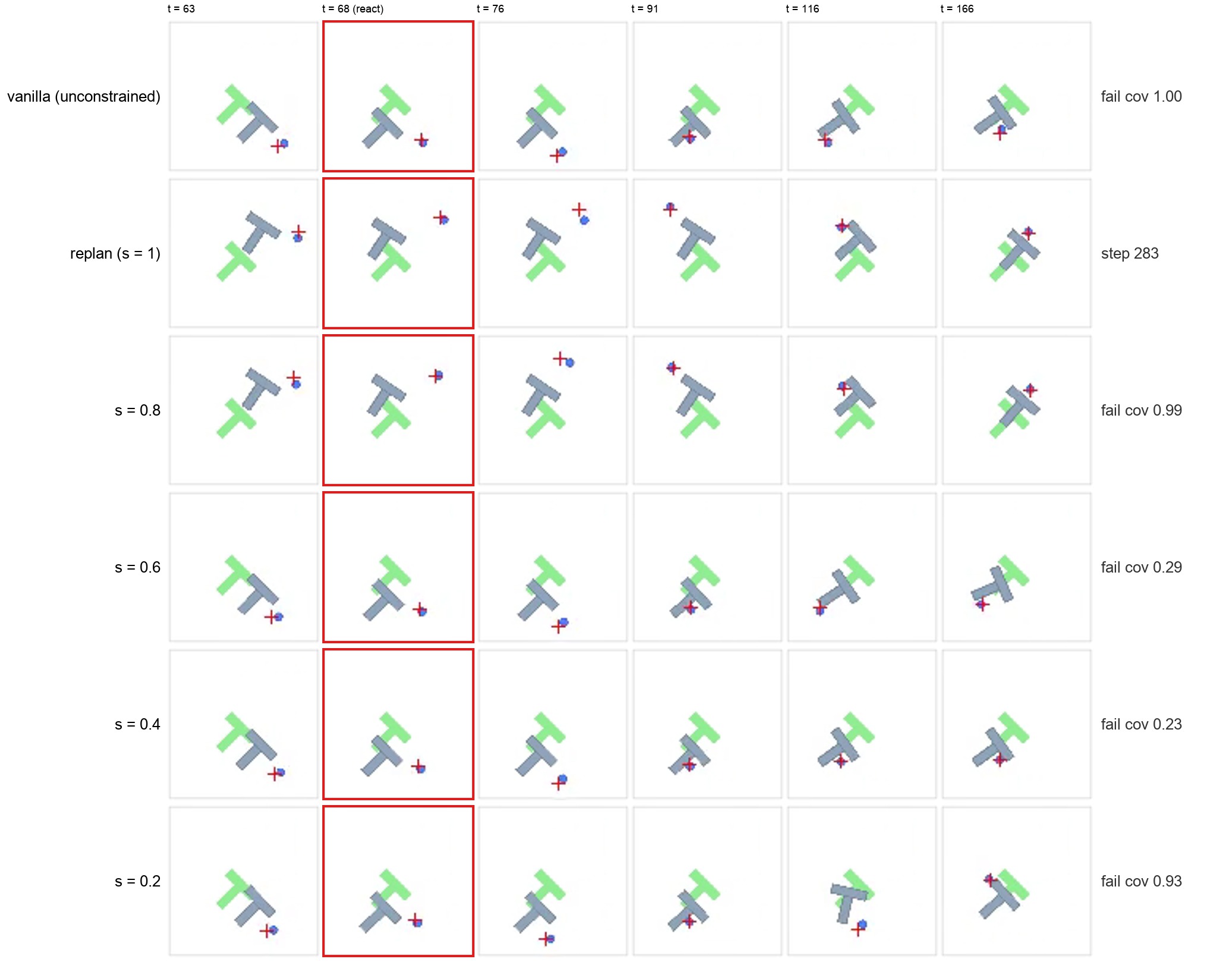}
    
\caption{\textbf{Push-T, budget $B=7$.} The T-block is moved 100\,px, and the first post-change plan is issued at $t=68$. Only the full replan pushes the block onto the target, at step 283. The light updates ($s=0.4$ and $0.6$) keep pushing in the direction of the old plan and stall far from the target (coverage $0.23$ and $0.29$). $s=0.8$ and $s=0.2$ come close (coverage $0.99$ and $0.93$) but do not finish before the cap.}
\label{fig:budget_pusht_seed100000_b7}
\end{figure}

\clearpage

\begin{figure}[hbt!]
    \centering
    \includegraphics[width=0.65\linewidth]{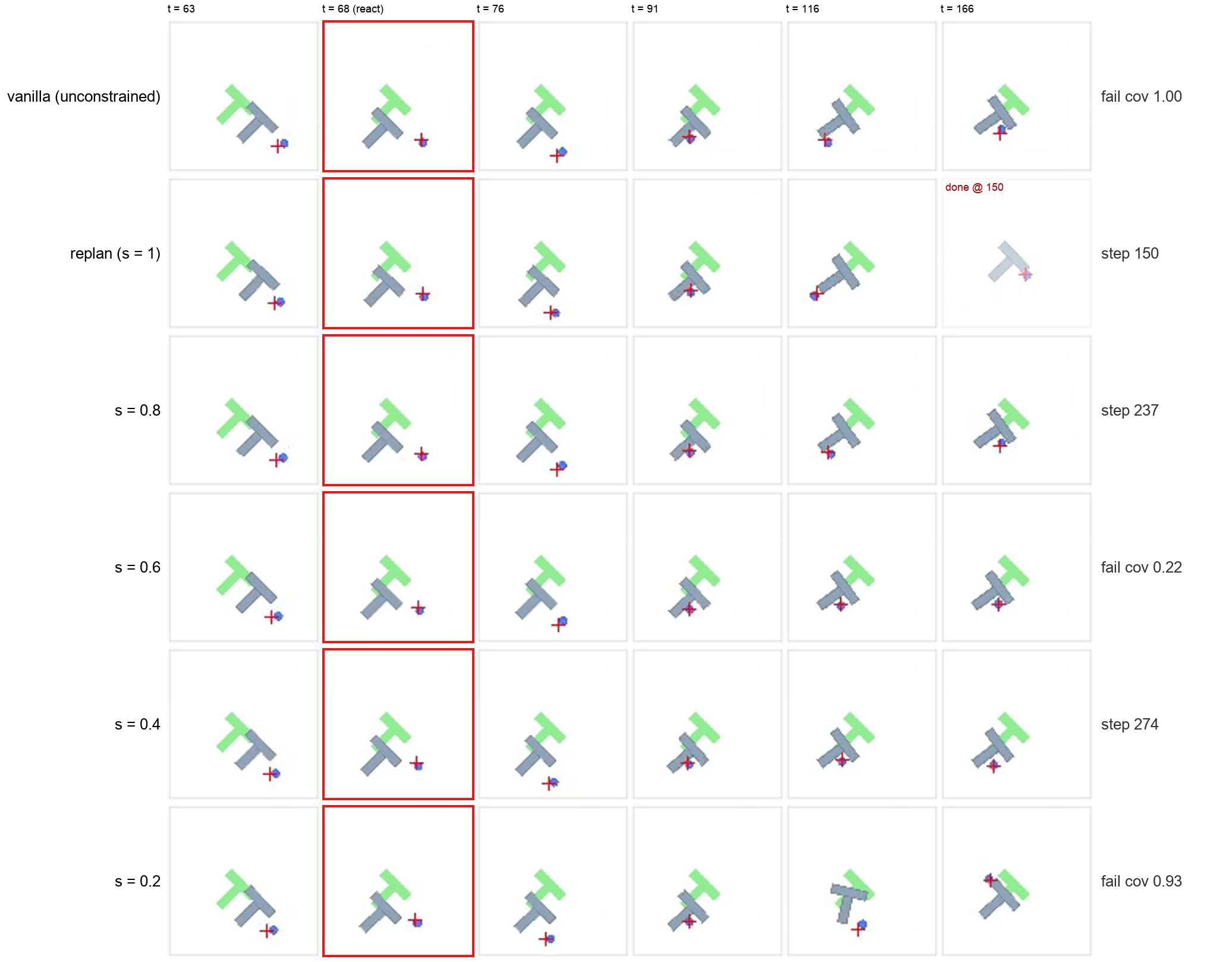}
\caption{\textbf{Push-T, budget $B=10$.} The full replan succeeds fastest here (step 150), followed by $s=0.8$ (step 237) and $s=0.4$ (step 274). $s=0.6$ and $s=0.2$ fail (coverage $0.22$ and $0.93$). After a 100\,px move the agent usually has to push from a different side, so less of the old plan stays useful than on Lift. Over all 50 seeds, however, $s=0.4$ succeeds most often at this budget (Table~\ref{tab:rob-success}).}
\label{fig:budget_pusht_seed100000_b10}
\end{figure}

\begin{figure}[hbt!]
    \centering
    \includegraphics[width=0.65\linewidth]{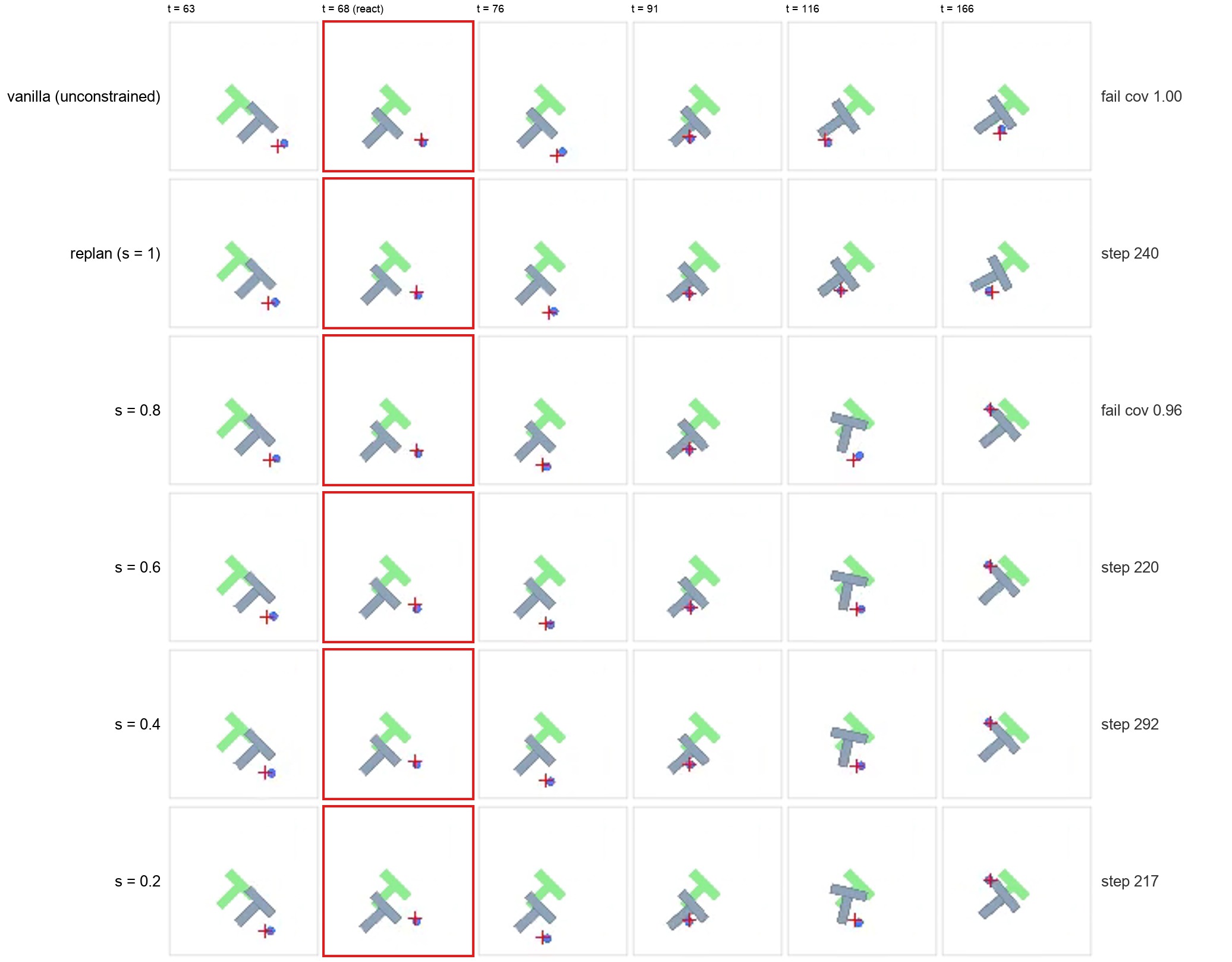}
\caption{\textbf{Push-T, budget $B=20$.} With more compute per step, four of the five arms succeed. $s=0.2$ (step 217) and $s=0.6$ (step 220) finish before the full replan (step 240), and $s=0.4$ finishes at step 292. Only $s=0.8$ stalls near the target (coverage $0.96$). Cheap updates replan more often under the same budget (Table~\ref{tab:robot-nfe-budget}). This episode is favorable to the light strengths, but over all 50 seeds full replanning succeeds most often at $B=20$ (Table~\ref{tab:rob-success}).}
\label{fig:budget_pusht_seed100000_b20}
\end{figure}

\begin{figure}[hbt!]
    \centering
    \includegraphics[width=0.75\linewidth]{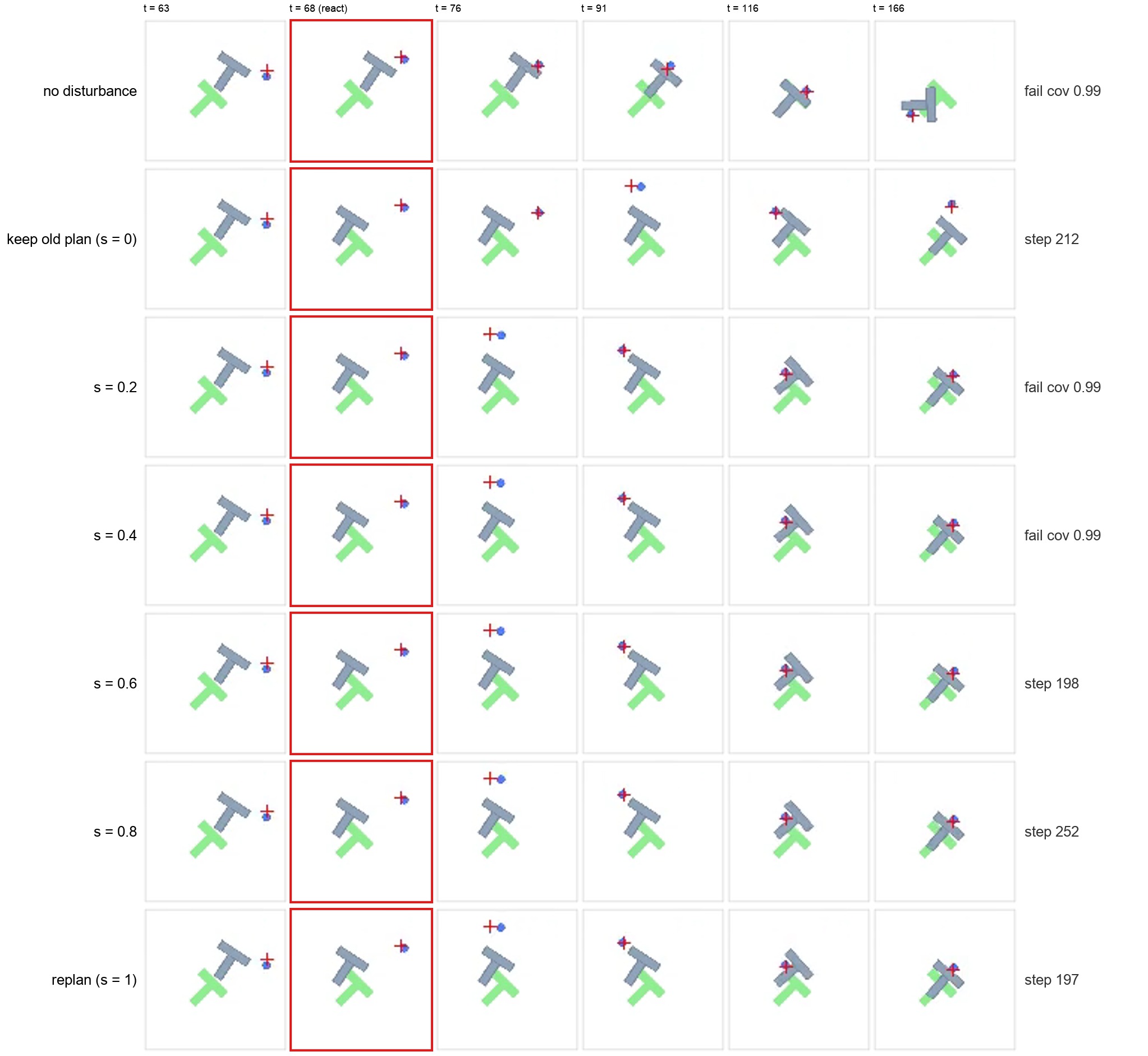}
\caption{\textbf{Push-T, long open-loop chunks.} Here only the plan issued at $t=68$ differs between arms, and all later plans are full replans. Keeping the old plan ($s=0$) and $s=0.6$, $s=0.8$, and the full replan all reach the target (steps 212, 198, 252, and 197). $s=0.2$ and $s=0.4$ come close but end at coverage $0.99$. The undisturbed episode (top row) is shown for reference.}
\label{fig:longchunk_lift_seed100000}
\end{figure}

\begin{figure}[hbt!]
    \centering
    \includegraphics[width=0.8\linewidth]{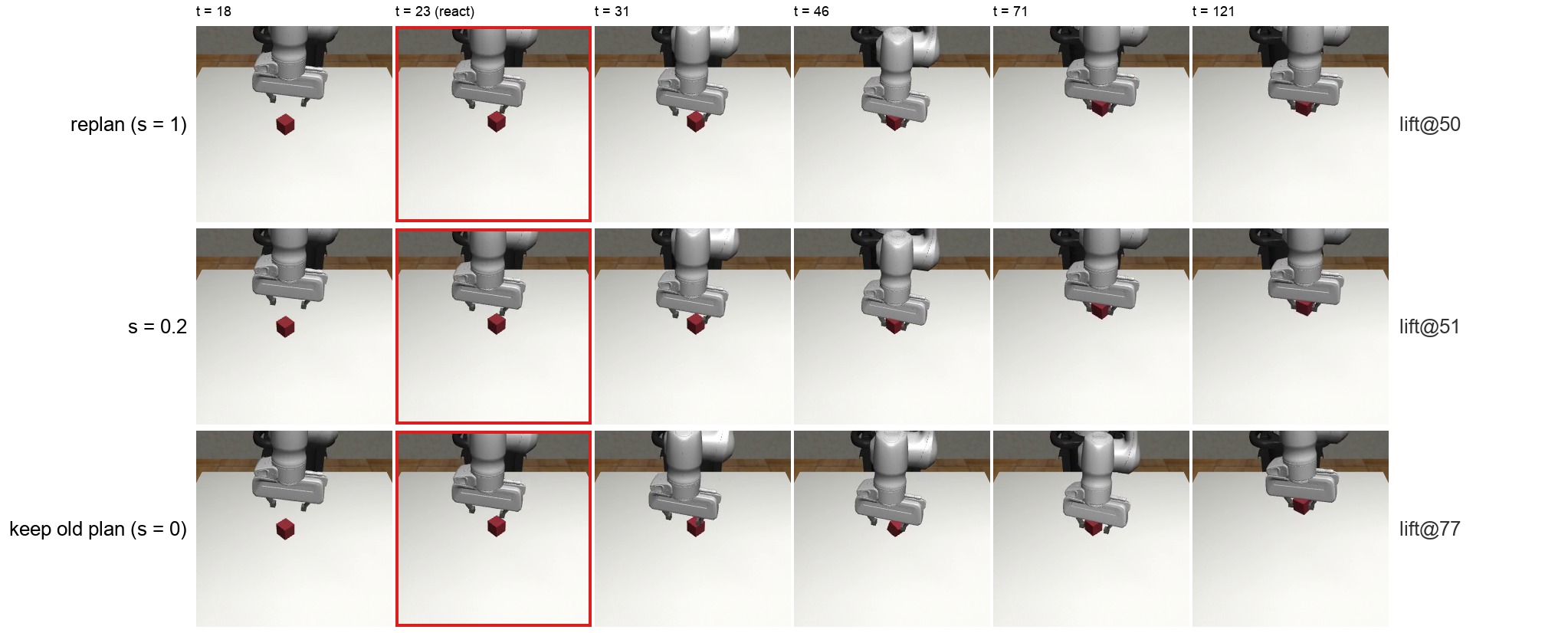}

\caption{\textbf{Lift, long open-loop chunks, second episode.} After the cube moves (first post-change plan at $t=23$), a light update at $s=0.2$ is as fast as a full replan (lift at step 51 against 50), while costing 21 instead of 100 network calls for the reaction plan. Keeping the old plan, which still targets the old cube position, delays the lift to step 77.}
\label{fig:longchunk_lift_seed100019}
\end{figure}

\begin{figure}[hbt!]
    \centering
    \includegraphics[width=0.8\linewidth]{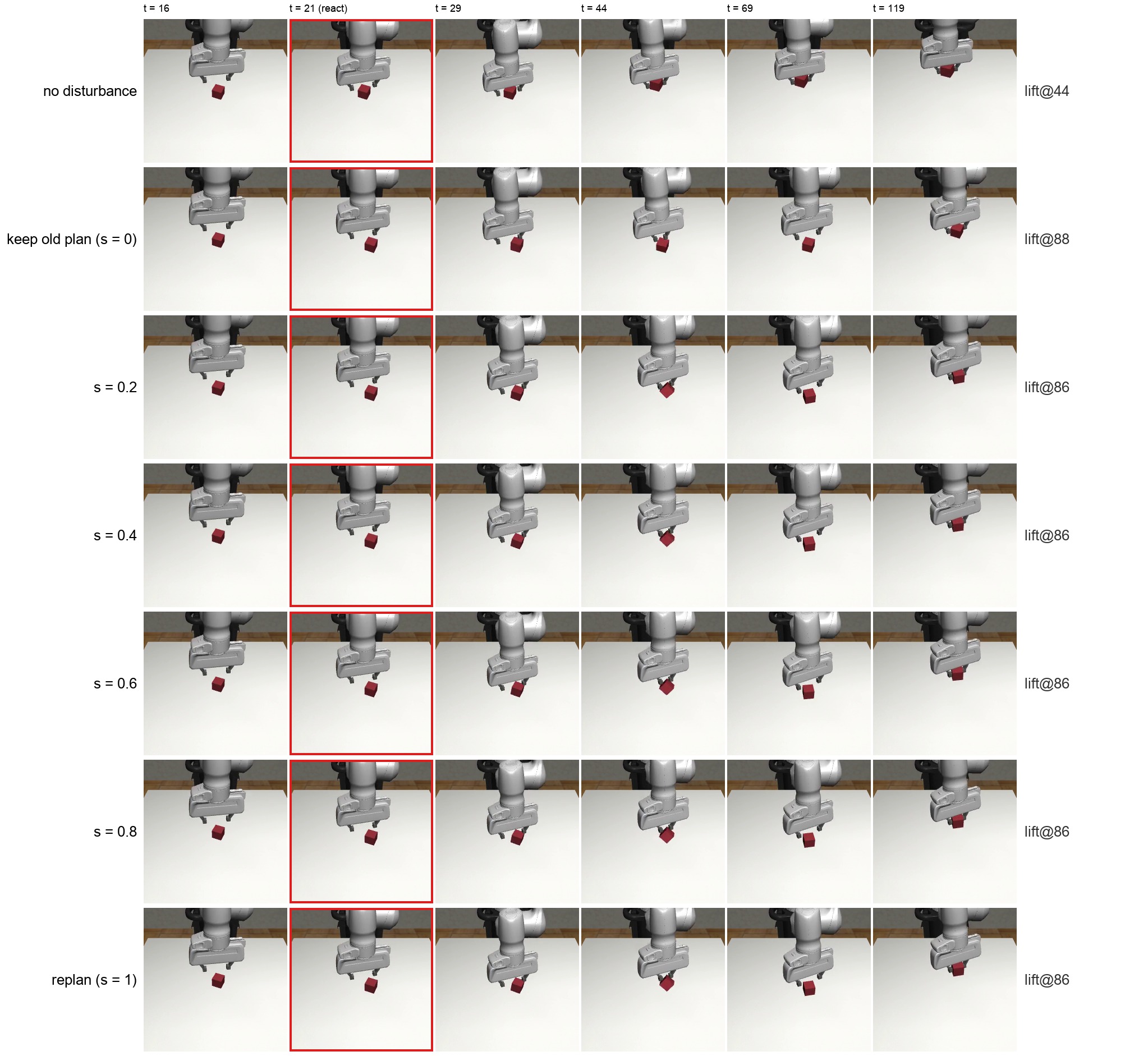}

\caption{\textbf{Lift, long open-loop chunks.} In this episode every update strength and the full replan lift at the same step (86), and keeping the old plan lifts at step 88. Without the disturbance the cube is lifted at step 44. When only one plan differs between arms and the open-loop chunk is long, the choice of strength has little effect on Lift, so the cheapest update ($s=0.2$, 21 network calls) is the natural choice.}
\label{fig:longchunk_pusht_seed100000}
\end{figure}

\subsection{Success Rates}
\label{app:rob-success}

\Cref{tab:rob-longchunk,tab:rob-success} report outcomes over the same $50$ seeds for every arm, so all arms see the same initial states and the same disturbance. With $50$ seeds the standard error of a success count is $2.5$ to $3.5$ episodes, so differences of a few episodes are within noise.

\paragraph{Long open-loop chunks.} On Push-T all arms succeed in $21$ to $25$ of $50$ episodes and reach the same mean coverage within about one standard error, so a single reaction plan has no measurable effect there. On Lift, keeping the old plan, which still targets the old cube position, loses $13$ episodes and delays the lift by $24.7$ steps on the seeds where both it and replanning lift. Every update strength recovers the success rate of replanning, and the delay shrinks to at most $2.7$ steps.

\paragraph{Fixed budget.} Here the arm's strength is used for every replan, so the strength also sets how often the arm replans (\cref{tab:robot-nfe-budget}). The arm at $s=0.2$ has the same results at $B=7$ and $B=10$ because it replans every $3$ steps in both cases. At $B=7$ and $B=10$, the update at $s=0.4$ succeeds at least as often as replanning on both tasks, and on Lift it lifts the cube in about the same time. As the budget grows, replanning catches up, and at $B=20$ it is the best arm on Push-T and the fastest on Lift, although $s=0.6$ and $s=0.8$ still lift more often. The light update at $s=0.2$ is slow on Lift at every budget (time to lift $112$ to $122$), so its plans change too little to follow the moved cube quickly.

\begin{table}[t]\centering\small
\caption{\textbf{Success rates with long open-loop chunks.} The object is moved mid-episode, and only the plan issued $2$ steps later differs between arms. All later plans are full replans. $50$ seeds per arm. NFE counts the network calls of the reaction plan. Push-T: mean maximum coverage of the target pose ($\pm$ s.e.). Lift: mean first step at which the cube is $4$\,cm above its start, over episodes that reach it, with the paired difference to replanning in parentheses, over seeds where both arms lift. $s=0$ keeps the old plan and $s=1$ is a full replan. Shaded: the cheapest update that matches replanning.}
\label{tab:rob-longchunk}
\setlength{\tabcolsep}{4pt}
\begin{tabular}{@{}lcccc@{}}
\toprule
 & & \multicolumn{2}{c}{Success} & \\
\cmidrule(lr){3-4}
Arm & NFE & Push-T & Lift & Push-T coverage / Lift time to lift \\
\midrule
No disturbance        & --- & 25/50 & 50/50 & 0.878\,{\scriptsize$\pm$0.041} \;/\; 45.9 \\
Keep old plan ($s=0$) & 0   & 25/50 & 37/50 & 0.923\,{\scriptsize$\pm$0.030} \;/\; 86.0 ($+24.7\pm3.6$) \\
\rowcolor{rowhl} $s=0.2$               & 21  & 23/50 & 42/50 & 0.927\,{\scriptsize$\pm$0.031} \;/\; 63.2 ($+2.7\pm1.5$) \\
$s=0.4$               & 41  & 25/50 & 42/50 & 0.927\,{\scriptsize$\pm$0.030} \;/\; 63.7 ($+0.7\pm0.5$) \\
$s=0.6$               & 60  & 23/50 & 42/50 & 0.917\,{\scriptsize$\pm$0.031} \;/\; 63.3 ($+2.7\pm1.9$) \\
$s=0.8$               & 80  & 21/50 & 43/50 & 0.911\,{\scriptsize$\pm$0.032} \;/\; 60.4 ($-0.2\pm0.1$) \\
Replan ($s=1$)        & 100 & 21/50 & 42/50 & 0.911\,{\scriptsize$\pm$0.032} \;/\; 60.5 \\
\bottomrule
\end{tabular}
\end{table}

\begin{table*}[t]\centering\small
\caption{\textbf{Success rates under a fixed compute budget.} Each arm spends at most $B$ network calls per environment step on average, so a plan that costs $N$ calls is issued every $\lceil N/B\rceil$ steps (\cref{tab:robot-nfe-budget}). $50$ seeds per cell. Second column per budget: for Push-T, the mean maximum coverage of the target pose, and for Lift, the mean first step at which the cube is $4$\,cm above its start, over episodes that reach it. The vanilla policy replans every $8$ steps without a budget, which costs about $12.5$ network calls per step. Bold: best per task and budget; with $50$ seeds, differences of a few episodes are within noise.}
\label{tab:rob-success}
\setlength{\tabcolsep}{5pt}
\begin{tabular}{@{}lcccccc@{}}
\toprule
 & \multicolumn{2}{c}{$B=7$} & \multicolumn{2}{c}{$B=10$} & \multicolumn{2}{c}{$B=20$} \\
\cmidrule(lr){2-3}\cmidrule(lr){4-5}\cmidrule(lr){6-7}
Arm & Success & Cov.\ / $t_{\text{lift}}$ & Success & Cov.\ / $t_{\text{lift}}$ & Success & Cov.\ / $t_{\text{lift}}$ \\
\midrule
\multicolumn{7}{@{}l}{\textit{Push-T}} \\
$s=0.2$             & 23/50 & 0.91 & 23/50 & 0.91 & 14/50 & 0.85 \\
$s=0.4$             & \textbf{30/50} & 0.94 & \textbf{37/50} & 0.97 & 20/50 & 0.89 \\
$s=0.6$             & 25/50 & 0.94 & 27/50 & 0.94 & 19/50 & 0.88 \\
$s=0.8$             & 27/50 & 0.93 & 31/50 & 0.89 & 25/50 & 0.92 \\
Replan ($s=1$)      & 24/50 & 0.91 & 32/50 & 0.91 & \textbf{36/50} & 0.98 \\
Vanilla (no budget) & 29/50 & 0.92 & & & & \\
\addlinespace
\multicolumn{7}{@{}l}{\textit{Lift}} \\
$s=0.2$             & \textbf{43/50} & 112 & 43/50 & 112 & 42/50 & 122 \\
$s=0.4$             & \textbf{43/50} & 67  & \textbf{45/50} & 72  & 43/50 & 105 \\
$s=0.6$             & 38/50 & 68  & 42/50 & 66  & \textbf{46/50} & 96 \\
$s=0.8$             & 40/50 & 69  & 40/50 & 68  & 44/50 & 79 \\
Replan ($s=1$)      & 35/50 & 70  & 40/50 & 64  & 40/50 & 65 \\
Vanilla (no budget) & 38/50 & 70  & & & & \\
\bottomrule
\end{tabular}
\end{table*}

\section{Analyzing Renoise-Denoise via the Accuracy-Faithfulness Tradeoff}
\label{sec: analyzing renoise-denoise via faithfulness-accuracy tradeoff}
In this section, we analyze the accuracy and faithfulness of a renoise-denoise update as functions of $s$. Appendix~\ref{app: renoising strength} uses these results to choose the strength $s^\ast$. We begin by analyzing the noised marginals.

\begin{lemma}
    [Gaussian mixture representation] For $s\in (0,1]$, $\mu K_s$ has density 
    \[(\mu K_s)(y) = \int \mathcal N(y | (1-s)x, s^2 I) \mu (\mathrm dx).\]\label{lemma: gaussian mixture representation}
\end{lemma}
\begin{proof}
    Let $X\sim \mu$ and $\epsilon\sim \mathcal N(0,I)$ be independent, and let $Y=(1-s)X + s\epsilon$. 
    For any bounded measurable function $f$, 
    \begin{align*}
        \E[f(Y)] &= \int \E [f((1-s)X + s\epsilon)]  \mu(\mathrm dx) \\
        &= \int \int f(y) \mathcal N(y | (1-s)X, s^2 I) \mathrm dy \, \mu (\mathrm dx) = \int f(y) \left(\int \mathcal N(y | (1-s)X, s^2 I)  \mu (\mathrm dx)\right) \mathrm dy,
    \end{align*}
    where the second line uses that $(1-s)X + s\epsilon \sim \mathcal N((1-s)X, s^2I)$ for a fixed $s$, which admits a density since $s>0$. The third line, in turn, exchanges the order of integration via Fubini-Tonelli (since the integrand is bounded and the Gaussian density is nonnegative). Since this holds for every $f$, setting $f(y) = (\mu K_s)(y)$ gives that the bracketed term is the density of $Y$, which completes the proof.\qedhere
\end{proof}

So, $p_c K_s$ and $p_{c'} K_s$ are Gaussian mixtures with the same width $s$ and different mixing distributions. As $s$ increases the components widen and the two mixtures become more indistinguishable. We formalize this notion below.

\begin{lemma}[Endpoint limits] As $s\to 0$, we have that $\mu K_s \to \mu$ weakly, and as $s\to 1$, $\mu K_s\to \mathcal N(0,I)$ weakly.\label{lemma: endpoint limits}
\end{lemma}
\begin{proof}
    Fix a realization of $(X,\epsilon)$. Then, we have that 
\begin{align*} \lim_{s\to 1} \|(1-s)X + s\epsilon - \epsilon\| &= \lim_{s\to 1} (1-s)\|X-\epsilon\| = 0,\\
\lim_{s\to 0} \| (1-s)X + s\epsilon - X\| &= \lim_{s\to 0} s\|\epsilon - X\| = 0.
\end{align*}
Hence, $Y_s = (1-s)X + s\epsilon$ converges almost surely to $X\sim\mu$ as $s\to 0$ and to $\epsilon\sim\mathcal N(0,I)$ as $s\to 1$. Since almost-sure convergence implies convergence in distribution, $\mu K_s\to\mu$ as $s\to 0$ and $\mu K_s\to\mathcal N(0,I)$ as $s\to 1$, weakly.
\end{proof}

\begin{definition}[Distribution mismatch cost]
    We define the distribution mismatch cost as $\mathcal{C}_{\mathrm{KL}}(s) = D_{KL}(p_c K_s \| p_{c'} K_s)$. 
\end{definition}

Then, we show that noising contracts the mismatch between the distributions.
\begin{lemma} [Noising contracts the mismatch]
    \label{lemma: kl contraction}
    $\mathcal C_{\rm KL}$ is nonincreasing on $[0,1]$, with $\mathcal C_{\rm KL}(0) = D_{\rm KL}(p_c \| p_{c'})$ and $\mathcal C_{\rm KL}(1) = 0$. In particular, for all $s$, we have that $\mathcal C_{\rm KL}(s) \leq D_{\rm KL}(p_c \| p_{c'})$.\label{lemma: noising contracts the mismatch}
\end{lemma}
\begin{proof}
    Fix $0\leq s\leq s' \leq 1$, and define $r:= \frac{1-s'}{1-s} \in (0,1]$ and $\eta^2 = {s'}^2 - r^2 s^2$. We first check $\eta^2 \geq 0$. For this, note that
    \begin{align*}
        \eta^2 \geq 0 &\iff s' \geq \frac{1-s'}{1-s} s \\
        &\iff s' - ss' \geq s - ss' \\
        &\iff s'\geq s.
    \end{align*}
    Now, let $Y = (1-s)x + s\epsilon_1$ and let $\epsilon_2 \sim \mathcal N(0,I)$ be independent of $\epsilon_1$. Then, we have that
    \begin{align*}
        rY + \eta \epsilon_2 &= r(1-s)x + rs\epsilon_1 + \eta\epsilon_2 \\
        &= (1-s')x + (rs\epsilon_1 + \eta\epsilon_2) \\
        &\stackrel{D}{=} (1-s')x + s'\epsilon,
    \end{align*} which follows since $rs\epsilon_1 + \eta\epsilon_2$ is a sum of independent centered Gaussians, which is also a Gaussian with covariance $(r^2 s^2 +\eta^2)I = {s'}^2 I$ by the definition of $\eta^2$. Writing $L$ for the Markov kernel $y\mapsto \mathcal N(ry, \eta^2 I)$, this shows $K_{s'} = K_s L$, and therefore $\mu K_{s'} = (\mu K_s) L$ for each distribution $\mu$.

    Therefore, now we have
    \begin{align*}
        \mathcal C_{\rm KL}(s') &= D_{\mathrm KL}(p_c K_{s'} \| p_{c'} K_{s'}) \\
        &= D_{\rm KL}((p_c K_s) L \| (p_{c'} K_s) L) \\
        &\leq D_{\rm KL} (p_c K_s \| p_{c'} K_s) \\
        &= \mathcal C_{\rm KL}(s),
    \end{align*}
    where the last line uses the data processing inequality. Now, at $s=1$, we have $p_c K_1 = p_{c'} K_1 = \mathcal N(0,I)$, so $\cC_{\rm KL}(1) = 0$. At $s=0$, $K_0$ is the identity, so $\cC_{\rm KL}(0) = D_{\rm KL}(p_c \| p_{c'})$. Then, monotonicity gives that $\cC_{\rm KL}(s) \leq \cC_{\rm KL}(0)$ for all $s$. Putting these together completes the proof.
\end{proof}

\begin{remark}
    [Universality] The proof of \cref{lemma: noising contracts the mismatch} uses only $K_{s'} = K_s L$ and the data processing inequality, so monotonicity of $\mathcal C_{\rm KL}$ holds for every nested channel, including erasure channels.
\end{remark}

\begin{lemma}
    [Mismatch is controlled by $W_2$] For $s\in (0,1]$, we have
    \[\cC_{\rm KL}(s) \leq \frac{(1-s)^2}{2s^2}\cdot W_2^2(p_c, p_{c'}).\]\label{lemma: mismatch is controlled by W2}
\end{lemma}
\begin{proof}
    Let $\pi$ be any coupling of $p_c$ and $p_{c'}$, and write $G_x:= \mathcal N((1-s)x, s^2 I)$. By \cref{lemma: gaussian mixture representation}, we have that $p_c K_s = \int G_x \pi(\mathrm dx, \mathrm dx')$ and $p_{c'} K_s = \int G_{x'} \pi(\mathrm dx, \mathrm dx')$. Both representations integrate against the same $\pi$ since the $x$-marginal of $\pi$ is $p_c$ and the $x'$-marginal is $p_{c'}$. Therefore, we have
    \begin{align*}
        \mathcal C_{\rm KL}(s) &= D_{\rm KL}\left(\int G_x \pi(\mathrm dx, \mathrm dx') \bigg\| \int G_{x'}\pi(\mathrm dx, \mathrm dx')\right) \\
        &\leq \int D_{\rm KL}(G_x \| G_{x'}) \pi(\mathrm dx, \mathrm dx') \\
        &= \int \frac{\|(1-s)x - (1-s)x'\|^2}{2s^2} \, \pi(\mathrm dx, \mathrm dx')\\
        &= \frac{(1-s)^2}{2s^2} \E_\pi \|x-x'\|^2,
    \end{align*}
    where the inequality uses the joint convexity of the KL-divergence, and the third line uses the closed form $D_{\rm KL}(\mathcal N(m_1, b^2 I) \| \mathcal N(m_2, b^2 I)) =  \|m_1 - m_2\|^2/ 2b^2$ with $b=s$. Since $\pi$ was arbitrary, taking the infimum over couplings gives $\mathcal C_{\rm KL}(s) \leq \frac{(1-s)^2}{2s^2} \, W_2^2 (p_c, p_{c'})$, by the definition of $W_2$, which proves the lemma.\qedhere
\end{proof}

Now, using \cref{lemma: shared noise coupling bound}, if the generator is $L_G$-Lipschitz in the condition embedding, then $\cC_{\rm KL}(s) \leq \frac{(1-s)^2 L_G^2}{2s^2} \|\delta e_{c\to c'}\|_2^2$, so small changes in the condition (as measured by the embedding difference) only need a small amount of renoising.

\subsection{Analyzing the Accuracy-Faithfulness Tradeoff}

For our ensuing analysis, we make the following assumptions.
\begin{assumption}
    [Exact model]\label{ass: exact model} For condition $c'$, $v_\theta$ is the marginal velocity of the linear interpolant with independent coupling, and its flow map $\Phi_{1-s\to 1}^{c'}$ is a measurable bijection for each $s\in(0,1]$.
\end{assumption}

\begin{assumption}
    [Bounded velocity]\label{ass: bounded velocity} We assume that $\|v_\theta(x,t,\cdot)\|\leq B$ for all $x\in\mathcal X$ and $t\in[0,1]$.
\end{assumption}

\noindent We remark that a consequence of Assumption \ref{ass: exact model} is that $\Phi_{1-s\to 1}^{c'}$ is a measurable bijection for each $s\in (0,1]$. Thus, we see that $\Phi_{1-s\to 1}^{c'}$ pushes $p_{c'}K_s$ to $p_{c'}$.

\noindent In \cref{lemma: accuracy bound} below, we show that the accuracy error equals the noised mismatch, and we remark that our lemma is the special case of Theorem 3.2 of \cite{nie2024blessingrandomnesssdebeats} in the probability flow setting, when applied to the noised and sourced marginals. We also remark that lemmas of a similar shared spirit can be found in \cite{lyu2012interpretation} and \cite{lu2022maximum} via a derivation from the Fokker-Planck equation.
\begin{lemma}
    [The accuracy error equals the noised mismatch] Under Assumption \ref{ass: exact model}, if $X\sim p_c$ and $X'$ is produced by one renoise-denoise step at strength $s\in (0,1]$, then $D_{\rm KL}(\mathrm{law}(X')\|p_{c'}) = \cC_{\rm KL}(s)$. That is, $\mathcal A(s) = \cC_{\rm KL}(s)$, so the accuracy error of the renoise-denoise step is nonincreasing in $s$, equal to $0$ at $s=1$, and approaches $D_{\rm KL}(p_c \| p_{c'})$ as $s\to 0$.\label{lemma: accuracy bound}
\end{lemma}
\begin{proof}
    Write $\Phi:=\Phi_{1-s\to 1}^{c'}$ and $Y:= (1-s)X+ s\epsilon$, so that $\mathrm{Law}(Y) = p_c K_s$ and $X' = \Phi(Y)$. Then, we have that
    \begin{align*}
        \mathcal A(s) &= D_{\rm KL}(\mathrm{Law}(X') \| p_{c'}) \\
        &= D_{\rm KL}(\Phi_\# (p_c K_s)  \| \Phi_\# (p_{c'} K_s)) \\
        &= D_{\rm KL}(p_c K_s \| p_{c'} K_s) = \mathcal C_{\rm KL}(s),
    \end{align*}
    where the second line uses $\mathrm{Law}(X') = \Phi_\# \mathrm{Law}(Y)$ and Assumption \ref{ass: exact model} since the exact flow carries the marginal at flow time $1-s$ which is $p_{c'}K_s$ to $p_{c'}$, and where the last line follows by the invariance of the KL-divergence under a measurable bijection $\Phi$. To see it, we apply the data processing inequality with $\Phi$ and $\Phi^{-1}$ to get the matching bounds $D_{\rm KL}(\Phi_{\#}\mu  \| \Phi_\# \nu)\leq D_{\rm KL}(\mu,\nu)$, and $D_{\rm KL}(\mu\|\nu) = D_{\rm KL}(\Phi_\#^{-1} \Phi_\# \mu\| \Phi_\#^{-1} \Phi_\# \nu) \leq D_{\rm KL}(\Phi_{\#}\mu \| \Phi_\# \nu)$. Together, these give equality, and monotonicity and endpoint values follow from \cref{lemma: endpoint limits}.
\end{proof}

\begin{lemma}
    [Faithfulness bound] Let $X\sim p_c$ with second moment $m_2 := \E \|X\|^2$, and let $X'$ be produced by one Gaussian renoise-denoise step at strength $s$. Under Assumption \ref{ass: bounded velocity}, we have $\mathcal F(s)= \E \|X' - X\|^2 \leq (s\sqrt{m_2+d} + sB)^2$.\label{lemma: faithfulness bound}
\end{lemma}
\begin{proof}
    Let $Y=(1-s)X+s\epsilon$ and $\Phi:= \Phi_{1-s\to 1}^{c'}$, so $X' = \Phi(Y)$. Then, decompose \[X' - X = \underbrace{(Y-X)}_{\text{renoise}} + \underbrace{(\Phi(Y) - Y)}_{\text{denoise}}.\]
We first analyze the renoising term. Here, we have $Y-X = s(\epsilon-X)$, and so 
\begin{align*}
    \E\|Y-X\|^2 &= s^2 \E\|\epsilon-X\|^2 \\
    &= s^2 (\E \| \epsilon\|^2 + \E \|X\|^2 - 2\E\langle \epsilon,X\rangle) \\
    &= s^2(d + m_2),
\end{align*}
where the last line uses $\E\|\epsilon\|^2 = d$ and $\E\langle \epsilon,X\rangle = \langle \E \epsilon, \E X\rangle = 0$ by independence of $\epsilon$ and $X$ and using $\E\epsilon=0$.

Now, for the denoising term, let $(x_t)_{t\in[1-s,1]}$, and solve $\dot x_t = v_\theta(x_t,t,c')$ with $x_{1-s} = Y$. Then, we have that
\begin{align*}
    \|\Phi(Y)-Y\| = \left\|\int_{1-s}^1 v_\theta(x_t,t,c') \mathrm dt\right\| \leq \int_{1-s}^1 \|v_\theta(x_t,t,c')\|\mathrm dt \leq sB,
\end{align*}
via the triangle inequality and Assumption \ref{ass: bounded velocity}. Therefore, we have that $\sqrt{\E\| \Phi(Y)-Y\|^2} \leq sB$.

Finally, by Minkowski's inequality, we have
\begin{align*}\sqrt{\mathcal F(s)} &= \sqrt{\E\|X'-X\|^2} \\
&\leq \sqrt{\E\|Y-X\|^2}+\sqrt{\E\|\Phi(Y)-Y\|^2} \\
&\leq s\sqrt{m_2+d} + sB,\end{align*}
    and squaring this completes the proof of the lemma.\qedhere
\end{proof}

Moreover, we can also characterize the faithfulness of the endpoints.
\begin{lemma}
    [Faithfulness at the endpoints] Let $X'$ be produced by one renoise-denoise step from $X\sim p_c$. At $s=0$, we have $X'=X$, so $\E\|X'-X\|^2=0$. At $s=1$, $X'$ is independent of $X$, so $\E\|X'-X\|^2=\mathrm{tr}\, \mathrm{Cov}(p_c) + \mathrm{tr}\, \mathrm{Cov}(p_{c'}) + \|m_c - m_{c'}\|^2$, where $m_c$ is the mean of $p_c$.
\end{lemma}
\begin{proof}
    First, when $s=0$, the renoised point is $Y=1\cdot X + 0\cdot\epsilon=X$, and the flow from $t=1$ to $t=1$ is the identity so $X'=X$ and $\mathcal F(0)=0$.

    Next, when $s=1$, the renoised point is $Y=\epsilon$, which is independent of $X$, so we have that $X' = \Phi_{0\to 1}^{c'}(\epsilon) = G_\theta(\epsilon,c') \sim p_{c'}$ is independent of $X$. Let $m_c,\Sigma_c$ and $m_{c'},\Sigma_{c'}$ denote the respective means and covariances. Then, we have that
    \begin{align*}
        \E\|X'-X\|^2 &= \E\|X'\|^2+\E\|X\|^2-2\E\langle X',X\rangle\\
        &= (\mathrm{tr}\, \Sigma_{c'} + \|m_{c'}\|^2) + (\mathrm{tr}\, \Sigma_{c} + \|m_{c}\|^2) - 2\langle m_{c'}, m_c\rangle \\
        &= \mathrm{tr}\,\Sigma_c + \mathrm{tr}\,\Sigma_{c'} + \|m_c - m_{c'}\|^2,
    \end{align*}
    where the second line uses $\E\|Z\|^2 = \mathrm{tr}\, \mathrm{Cov}(Z) + \| \E Z\|^2$ and that $\E\langle X',X\rangle = \langle \E X', \E X\rangle$ (which follows from independence). Then, the last line completes the square and we are done.\qedhere
\end{proof}
Now, we are ready to state the accuracy-faithfulness tradeoff. 

\accuracyfaithfulnesstradeoff*

\begin{remark}Hence, we have that \[\mathcal A(s) \cdot \mathcal F(s) \leq \frac12 (1-s)^2 K^2 W_2^2(p_c, p_{c'}).\]
\end{remark}

\begin{proof}
First, by \cref{lemma: accuracy bound}, we have that $\mathcal A(s)= \mathrm{C}_{\rm KL}(s)$, which is nonincreasing in $s$ by Lemma \ref{lemma: noising contracts the mismatch}. Then, we have that $\mathrm{C}_{\rm KL}(s) \leq \mathrm{C}_{\rm KL}(0) = D_{\rm KL}(p_c \| p_{c'})$, while $\mathrm C_{\rm KL}(s) \leq \frac{(1-s)^2}{2s^2} \, W_2^2(p_c, p_{c'})$, where the first follows from monotonicity (from Lemma \ref{lemma: noising contracts the mismatch}) and the second is Lemma \ref{lemma: mismatch is controlled by W2}.

Now, note that the faithfulness bound can be read off \cref{lemma: faithfulness bound}. Thus, we have that
\begin{align*}
    \mathcal A(s) \cdot \mathcal F(s) &\leq \frac{(1-s)^2}{2s^2}\, W_2^2(p_c, p_{c'}) \cdot s^2 K^2 \\
    &= \frac12 (1-s)^2 K^2 W_2^2(p_c, p_{c'}),
\end{align*}
where the inequality uses $s^2 K^2 \geq 0$ and the last line cancels $s^2$.\qedhere
\end{proof}

Therefore, more noise (via larger $s$) can only improve the accuracy and loosen the faithfulness guarantee, and the product bound above shows that the errors can be small together only when the conditionals are close in $W_2$. For nearby conditions (measured via small $W_2$-distance), a small $s$ already gives an accurate update, whereas distant conditions force $s$ toward $1$. Since this product bound above multiplies two upper bounds, it does not by itself show that the tradeoff is necessary. Our next result, however, does show this, and it shows that this tradeoff holds for any control method.

\begin{lemma}
    [The tradeoff is unavoidable] Suppose $p_{c'}$ satisfies Talagrand's transport inequality with constant $C$, so $W_2^2(q,p_{c'})\leq 2C \, D_{\rm KL}(q\|p_{c'})$ for all $q$. Let $X\sim p_c$, and let $X'$ be the output of any control procedure with $\mathcal A = D_{\rm KL}(\mathrm{law}(X')\|p_{c'})$ and $\mathcal F=\mathbb E\|X'-X\|^2$. Then, we have that 
    \[\sqrt{\mathcal F} + \sqrt{2C\mathcal A} \geq W_2(p_c,p_{c'}).\]\label{lemma: tradeoff is unavoidable}
\end{lemma}
\begin{proof}
    Let $q:=\mathrm{Law}(X')$. The pair $(X,X')$ has marginals $p_c$ and $q$, so it is a coupling of the two, and by the definition of $W_2$ as an infimum over couplings, we have $\mathcal F=\E\|X'-X\|^2\geq W_2^2(p_c,q)$. Then, 
    \begin{align*}
        W_2(p_c,p_{c'})&\leq W_2(p_c,q) + W_2(q,p_{c'}) \\
        &\leq \sqrt{\mathcal F} + W_2(q,p_{c'}) \\
        &\leq \sqrt{\mathcal F} + \sqrt{2C \, D_{\rm KL}(q\|p_{c'})} \\
        &= \sqrt{\mathcal F} + \sqrt{2C\mathcal A},
    \end{align*} where the first line is the triangle inequality, the second line uses the coupling bounds, and the third line uses the assumed transport inequality for $p_{c'}$, via $W_2^2(q,p_{c'})\leq 2C\, D_{\rm KL}(q\|p_{c'})$ after taking square roots.\qedhere
\end{proof}

We remark here that the conditions of Lemma \ref{lemma: tradeoff is unavoidable} are quite general: for instance, $C=\gamma^2$ for $\mathcal N(m,\gamma^2 I)$, and applies more generally for strongly log-concave $p_{c'}$'s. We also remark that our bound is tight at both ends for Gaussians that differ by a shift, since the optimal transport map attains $\mathcal A=0$ with $\mathcal F=W_2^2$, and the identity attains $\mathcal F=0$ with $2C\mathcal A=W_2^2$. Moreover, the accuracy error is also tight since $\mathcal A(s) = \mathcal C_{\rm KL}(s)$ holds with equality, and \cref{lemma: mismatch is controlled by W2} holds with equality when $p_c$ and $p_{c'}$ are point masses.

\section{Choosing the Renoising Strength}
\label{app: renoising strength}
By \cref{lemma: noising contracts the mismatch}, accuracy alone always favors the full regeneration ($s=1$), so an interior choice of $s$ must weigh the accuracy gained against the faithfulness cost. For this, we define a control objective.
\begin{definition}
    [Control objective] For a weight $\lambda\geq 0$ on faithfulness, the control objective and the optimal renoising strength are $J_\lambda(s) := \mathcal A(s) + \lambda\mathcal F(s)$, and $s^*(\lambda)\in \arg\min_{s\in[0,1]}J_\lambda(s)$.
\end{definition}

\noindent As $\lambda$ varies, $s^*(\lambda)$ traces the frontier of Thm \ref{thm:main-tradeoff}, since $\lambda\to 0$ gives regeneration and $\lambda\to\infty$ gives no update. This is an optimal stopping problem along the noising path. In particular, instead of renoising all the way to $\mathcal N(0,I)$, we stop at the least noise at which the new condition is reachable to the desired accuracy, keeping as much of the source as is allowed.

\begin{remark}[Closed loop] The stopping rule uses the accuracy and faithfulness errors of the theory, but the same objective can be posed with any task losses, \[s^\ast = \arg\min_{s\in\mathcal S}\, \E\big[\ell_{\mathrm{task}}(X',c') + \lambda\,\ell_{\mathrm{faith}}(X',X)\big],\]
such as an alignment score for images and text, or a verifier on the executed trajectory. 
Our tradeoff theorem bounds both terms when $\ell_{\mathrm{task}}$ is the KL to the target and $\ell_{\mathrm{faith}}$ is squared distance. When $s$ is chosen from feedback on the output, for example by scoring candidate updates with a verifier, the controller is closed loop. RD then provides the actuator, how far to release the current sample, and the verifier provides the feedback, as in generative control of policies \citep{zhang2026generative}.
\end{remark}

\begin{remark}
    [Model error] Assumption \ref{ass: exact model} enables $\mathcal A = \cC_{\rm KL}$.  For a learned model, the denoiser is also queried off its training marginal, on the renoised source $p_c K_s$ instead of $p_{c'} K_s$. The resulting error is then measured by the rectified-flow cost
    \[\cC_{rect}(s)=\E_{y\sim p_c K_s}\left[\left\|v_\theta(y,1-s,c') - v^*(y,1-s|c')\right\|^2\right],\] where $v^*(y,t|c)$ is the true marginal velocity toward $p_{c'}$, and the accuracy term in $J_\lambda$ becomes $\cC_{\rm KL} + \cC_{\rm rest}$. We remark that the resulting error term also shrinks with more noise since $p_c K_s$ approaches the training marginal.
\end{remark} 

Now, minimizing $J_\lambda$ seems to require $\mathcal C_{\rm KL}$, which involves the unknown densities of $p_c$ and $p_{c'}$; however, for the Gaussian noise channel, its derivative is available from the model tradeoff which enables the following lemma. 

We remark that a similar result can be found in Section 3 of \cite{franzese2024mindemutualinformationneural} which has an analogous bound for the score function whereas our bound is for the velocity function. In particular, \cref{lemma: accuracy error = velocity disagreement} can be thought of as a differential form of the KL identity of \cite{franzese2024mindemutualinformationneural} for the linear interpolant, with velocities in place of scores.

\begin{lemma}
    [The accuracy error is the velocity disagreement] \label{lemma: accuracy error = velocity disagreement} Assume the linear path with independent coupling, and that $v(\cdot,t,c)$ and $v(\cdot,t,c')$ are the exact marginal velocities for $c$ and $c'$ (Assumption \ref{ass: exact model}). Then, for $s\in (0,1)$, we have
    \begin{align*}
        -\frac{\mathrm d}{\mathrm ds} \cC_{\rm KL}(s) &= \frac{1-s}{s} \E_{y\sim p_c K_s} \| v(y,1-s,c') - v(y,1-s,c)\|^2 \\
        &= \frac{1-s}{s^3}\E_{y\sim p_c K_s} \|\hat{x}_1(y,1-s,c')-\hat{x}_1(y,1-s,c)\|^2,
    \end{align*}
    and then via \cref{lemma: accuracy bound}, we have
    \[\mathcal A(s)=\cC_{\rm KL}(s) = \int_s^{1} \frac{1-u}{u} \E_{y\sim p_c K_u} \|v(y,1-u,c') - v(y,1-u,c)\|^2 \mathrm du\]
\end{lemma}
\begin{proof}
Throughout, we assume that the densities are smooth and decay fast enough that the boundary terms vanish. 

We begin by showing that renoising is equivalent to a rescaled heat flow.
For $s\in(0,1)$, let $\beta:= \frac{s}{1-s}$ and $\tau:=\beta^2$. Then, $(1-s)X+s\epsilon=(1-s)(X+\beta\epsilon)$, so $p_c K_s$ is the law of $(1-s)U$ with $U\sim \mu_\tau:= p_c * \cN(0,\tau I)$, and $p_{c'}K_s$ is the law of $(1-s)V$ with $V\sim \nu_\tau := p_{c'} * \cN(0,\tau I)$. Since $u\mapsto (1-s)u$ is a bijection, the KL is unchanged and hence $\cC_{\rm KL}(s) = D_{\rm KL}(\mu_\tau \| \nu_\tau)$.

Next, we use De Bruijn's identity. The densities $\mu_\tau,\nu_\tau$ solve the heat equation $\partial_\tau \rho = \frac12 \Delta\rho$. Differentiating under the integral, we get
\begin{align*}
    \frac{\mathrm d}{\mathrm dt}D_{\rm KL}(\mu_\tau \| \nu_\tau) &= \int \partial_\tau \mu_\tau \log \frac{\mu_\tau}{\nu_\tau} + \int \mu_\tau \left(\frac{\partial_\tau \mu_\tau}{\mu_\tau} - \frac{\partial_\tau \nu_\tau}{\nu_\tau}\right) \\
    &= \frac12 \int \Delta\mu_\tau \log \frac{\mu_\tau}{\nu_\tau} - \frac12 \int \frac{\mu_\tau}{\nu_\tau}\Delta \nu_\tau \\
    &= -\frac12 \int \nabla\mu_\tau\cdot \nabla \log \frac{\mu_\tau}{\nu_\tau} + \frac12 \int \nabla \frac{\mu_\tau}{\nu_\tau} \cdot \nabla\nu_\tau \\
    &= -\frac12 \int \mu_\tau \nabla\log \mu_\tau \cdot \nabla \log \frac{\mu_\tau}{\nu_\tau} + \frac12 \int \mu_\tau \nabla \log\nu_\tau \cdot \nabla\log \frac{\mu_\tau}{\nu_\tau} \\
    &= -\frac12 \int \mu_\tau \left\|\nabla \log \frac{\mu_\tau}{\nu_\tau}\right\|^2 =: -\frac12 I(\mu_\tau \| \nu_\tau),
\end{align*}
where the first line is the product rule, the second uses $\int \partial_\tau \mu_\tau=0$ (since mass is conserved), and the heat equation. The third line integrates each term by parts, and the fourth uses $\nabla\rho=\rho\nabla\log\rho$ and $\nabla(\mu/\nu)=(\mu\nu)\nabla\log(\mu/\nu)$. Then, rescaling the Fisher information, if $Y=(1-s)U$ with $U$ having density $\mu_\tau$, then $Y$ has density $(1-s)^{-d}\mu_\tau(\frac{y}{1-s})$, whose score is $\frac{1}{1-s}(\nabla\log \mu_t)(\frac{y}{1-s})$. So, 
\[I_s:=I(p_c K_s \| p_{c'} K_s) = \E_{U\sim \mu_\tau} \left\| \frac{1}{1-s}(\nabla\log\mu_\tau - \nabla\log\nu_\tau)(U)\right\|^2 = \frac{1}{(1-s)^2} I(\mu_\tau \| \nu_\tau).\]
Then, since $\tau(s) = \frac{s^2}{(1-s)^2}$, we have
\[\frac{\mathrm d\tau}{\mathrm ds} = \frac{2s}{1-s}\cdot \frac{\mathrm d}{\mathrm ds}\left(\frac{s}{1-s}\right) = \frac{2s}{1-s}\cdot \frac{1}{(1-s)^2} = \frac{2s}{(1-s)^3}.\]
Combining these bounds, we have
\begin{align*}
    \frac{\mathrm d}{\mathrm ds} \cC_{\rm KL}(s) &= \frac{\mathrm d}{\mathrm d\tau} D_{\rm KL}(\mu_\tau \| \nu_\tau) \cdot \frac{\mathrm d\tau}{\mathrm ds} = \left(-\frac12 (1-s)^2 I_s\right) \cdot \frac{2s}{(1-s)^3} = -\frac{s}{1-s}I_s.
\end{align*}
So, renoising with strength $s$ lands at flow time $t=1-s$. Let $x=(1-s)X_1 + sX_0$ with $X_1\sim p_c$ and $X_0 \sim \mathcal N(0,I)$ independent, and write $p:= p_c K_s$ for its density. Conditional on $X_1$, $x$ is Gaussian with mean $(1-s)X_1$ and covariance $s^2 I$, so differentiating $p(x) = \mathbb E[\mathcal N(x|(1-s)X_1,s^2 I)]$ gives that the score function can be written as
\[\nabla\log\rho(x) = \E\left[-\frac{x-(1-s)X_1}{s^2}\mid x\right] = -\frac{\E[X_0|x]}{s},\]
where the last equality uses  $x-(1-s)X_1 = sX_0$. The marginal velocity at flow time $1-s$ is $v(x,1-s,c) = \E[X_1-X_0|x]$, and taking conditional expectations of $x=(1-s)X_1+sX_0$ gives $\E[X_1|x]=(x-s\E[X_0|x])/(1-s)$, and hence
\begin{align*}
    v(x,1-s,c) &= \frac{x-s\E[X_0|x]}{1-s} - \E[X_0|x] \\
    &= \frac{x-\E[X_0|x]}{1-s} \\
    &= \frac{x+s\nabla\log\rho(x)}{1-s},
\end{align*}
and the same holds true for $c'$ with $p_{c'}K_s$. Then, we have that
\begin{align*}
    \E_{y\sim p_c K_s} \| v(y,1-s,c') - v(y,1-s,c) \|^2 &= \E_{y\sim p_c K_s} \left[\left\|\frac{s}{1-s}\left(\nabla\log(\rho_{c'}K_s)(y) - \nabla\log(\rho_c K_s)(y)\right) \right\|^2\right] \\
    &= \left(\frac{s}{1-s}\right)^2 I_s.
\end{align*}
So, we have that
\begin{align*}
    -\frac{\mathrm d}{\mathrm ds} \mathcal C_{\rm KL}(s) &= \frac{s}{1-s} \cdot \left(\frac{1-s}{s}\right)^2 \E\| v(y,1-s,c') - v(y,1-s,c) \|^2 \\
    &= \frac{1-s}{s} \, \E\| v(y,1-s,c') - v(y,1-s,c)\|^2.
\end{align*}
So in the data-prediction form, at $t=1$, we have $\hat{x}_1(y,1-s,c') - \hat{x}_1(y,1-s,c) = s(v(y,1-s,c') - v(y,1-s,c))$, so the expectation picks up a factor of $\frac{1}{s^2}$. Finally, since $\cC_{\rm KL}(1)=0$, we have that
\begin{align*}
    \cC_{\rm KL}(s) &= \cC_{\rm KL}(1) - \int_s^1 \frac{\mathrm d}{\mathrm du}\cC_{\rm KL}(u) \mathrm du = \int_s^1 \frac{1-u}{u} \E_{y\sim p_c K_u} \| v(y,1-u,c') - v(y,1-u,c)\|^2 \mathrm du,
\end{align*}
by the fundamental theorem of calculus and via $\mathcal A=\mathcal C_{\rm KL}$. Together, this proves the lemma.\qedhere
\end{proof}

As a corollary of this lemma, the accuracy gained by adding a little more noise at strength $s$ is the expected disagreement between the source-conditioned and target-conditioned velocities at the renoised point, or equivalently, how much the model’s predicted clean sample changes when the prompt is switched. Once the two conditions agree at strength $s$, more noise buys no accuracy and only costs faithfulness. The expectation is over $y\sim p_c K_s$, which is exactly the distribution of renoised source samples, so renoising the source and evaluating both velocities gives a Monte Carlo estimate.

\paragraph{A backtracking rule for $s^*$.} For the objective $J_\lambda$, a stationary point satisfies $A'(s) = -\lambda \mathcal F'(s)$, so we stop adding noise when the marginal accuracy gain no longer pays for the marginal loss of faithfulness. For this, \cref{lemma: accuracy error = velocity disagreement} gives the left side. For the right side, we use the model's own prediction of the output $\hat{\mathcal F}(s)=\|\hat x_1(x_s,1-s,c')-x\|^2$, which costs nothing beyond the evaluation of $v(\cdot,1-s,c')$. Then, Algorithm \ref{algorithm: backtracking choice of the renoising strength} probes strengths from light to heavy noise along a single noise draw. Importantly, Algorithm \ref{algorithm: backtracking choice of the renoising strength} costs about two NFEs per probe and needs no access to $p_c$ or $p_{c'}$.

\begin{algorithm}\caption{Backtracking choice of the renoising strength}
    \begin{algorithmic}
        \REQUIRE Source $x$ with condition $c$, target $c'$, weight $\lambda$, grids $0<s_1 < \dots < s_K < 1$
        \STATE Draw $\epsilon\sim \mathcal N(0,I)$ once, and set $\hat J_0\gets 0$, $\hat F_0\gets 0$, and $s_0\gets 0$
        \FOR{$k=1,\dots,K$}
        \STATE $y_k\gets (1-s_k)x + s_k\epsilon$
        \STATE $v_k'\gets v_\theta(y_k,1-s_k,c')$ and $v_k\gets v_\theta(y_k,1-s_k,c)$
        \STATE $g_k \gets \frac{1-s_k}{s_k} \| v_k' - v_k\|^2$ 
        \STATE $\hat{F}_k \gets \|y_k + s_k v_k' - x\|^2$
        \STATE $\hat J_k \gets \hat J_{k-1} - g_k(s_k - s_{k-1}) + \lambda(\hat F_k - \hat F_{k-1})$
        \IF{$\hat J_k> \hat J_{k-1}$ for $m$ consecutive values of $k$}
        \STATE \textbf{break}
        \ENDIF
        \ENDFOR
    \STATE Let $s^* = s_{\arg\min \hat J_k}$, and then denoise from $y_{k^*}$ under $c'$, reusing $v'_{k^*}$ as the first step
    \end{algorithmic}\label{algorithm: backtracking choice of the renoising strength}
\end{algorithm}

While the weight $\lambda$ is a modelling choice, the whole family $\lambda\mapsto s^*(\lambda)$ has structure we can prove.

\begin{lemma}
    Let $0\leq \lambda_1 < \lambda_2$ with minimizers $s_1=s^*(\lambda_1)$ and $s_2=s^*(\lambda_2)$. Then, the following are true:\label{lemma: structure rules}
    \begin{enumerate}
        \item $\cF(s_2)\leq \cF(s_1)$ and $\cA(s_1)\leq \cA(s_2)$, so a larger weight on faithfulness never makes the chosen update less faithful or more accurate,
        \item Under Assumption \ref{ass: exact model}, if $\cC_{\rm KL}$ is strictly decreasing, then $s_2\leq s_1$, so  the optimal strength uses less noise as $\lambda$ grows, and
        \item if $\cF$ is differentiable and $s^*(\lambda)\in (0,1)$, it satisfies the balance equation 
        \[\frac{1-s}{s}\E_{y\sim p_c K_s} \| v(y,1-s,c') - v(y,1-s,c)\|^2=\lambda \mathcal F'(s),\] i.e. the accuracy gained per unit of noise is the faithfulness lost weighted by $\lambda$.
    \end{enumerate}
\end{lemma}
\begin{proof}
    Since $s_1$ minimizes $J_{\lambda_1}$ and $s_2$ minimizes $J_{\lambda_2}$, we have that $\cA(s_1)+\lambda_1\cF(s_1)\leq \cA(s_2)+\lambda_1\cF(s_2)$ and $\cA(s_2)+\lambda_2\cF(s_2)\leq \cA(s_1)+\lambda_2\cF(s_1)$, and each line is a minimizer evaluated at the other point. Adding the two lines and cancelling $\cA(s_1)+\cA(s_2)$ gives
    \begin{align*}
        & \lambda_1\cF(s_1)+\lambda_2\cF(s_2) \leq \lambda_1 \cF(s_2)+\lambda_2 \cF(s_1) \\
        &\iff (\lambda_2-\lambda_1) (\cF(s_2) - \cF(s_1)) \leq 0\\
        &\iff \cF(s_2)\leq \cF(s_1),
    \end{align*}
    where the second line rearranges terms, and the third divides $\lambda_2-\lambda_1>0$. Substituting into the first optimality inequality, we have $\cA(s_1)-\cA(s_2)\leq \lambda_1(\cF(s_2) - \cF(s_1))\leq 0$, where the last step uses $\lambda_1\geq 0$ and $\cF(s_2)\leq \cF(s_1)$. Hence, $\cA(s_1)\leq \cA(s_2)$.

    Now, under Assumption \ref{ass: exact model}, $\cA=\cC_{\rm KL}$, and so if $s_2>s_1$, strict monotonicity gives $\cA(s_2)<\cA(s_1)$, which is a contradiction. Hence, $s_2 \leq s_1$.

    Moreover, at an interior minimizer of a differentiable function the derivative vanishes, and we have
    \begin{align*}
        0 &= J_\lambda'(s^*) = \cC_{\rm KL}'(s^*)+\lambda \cF'(s^*) \\
        &= -\frac{1-s^*}{s^*} \E_{y\sim p_c K_{s^*}} \| v(y,1-s^*,c') - v(y,1-s^*,c)\|^2+\lambda\cF'(s^*),
    \end{align*}
    where the first line uses $\cA =\cC_{\rm KL}$, and the second uses Lemma \ref{lemma: mismatch is controlled by W2}. Finally, rearranging gives the balance equation. Together, these complete the proof of the lemma.\qedhere
\end{proof}

So, the curve $\lambda\mapsto s^*(\lambda)$ runs from regeneration ($s^*\to 1$ as $\lambda\to 0$) to no update ($s^*\to 0$ as $\lambda\to\infty$), and \cref{algorithm: backtracking choice of the renoising strength} traces the whole curve in one sweep: the probes give $\hat{\mathcal A}$ and $\hat{\mathcal F}$ on the grid, and each $\lambda$ then selects one probe. In a Gaussian model the curve is explicit.

\begin{lemma}
    [Closed form for Gaussian conditionals] Let $p_c=\mathcal N(a, \gamma^2 I)$ and $p_{c'}=\mathcal N(b,\gamma^2 I)$ on $\mathbb R^d$ with $\gamma>0$ and $\Delta:=\|a-b\|>0$ and exact velocity fields. Define
    \[\rho(s):= \frac{(1-s)\gamma}{\sqrt{(1-s)^2\gamma^2+s^2}}\in[0,1],\] which is a strictly decreasing bijection of $[0,1]$ onto itself. Then, we have that $\mathcal A(s)=\frac{\Delta^2 \rho^2}{2\gamma^2}$ and $\mathcal F(s)=(\Delta^2+d\gamma^2)(1-\rho)^2+d\gamma^2(1-\rho^2)$, and moreover, $J_\lambda$ is strictly convex in $\rho$, and its unique minimizer is given by
    \[\rho^*(\lambda) = \min\left\{1,\frac{2\lambda\gamma^2(\Delta^2+d\gamma^2)}{\Delta^2(1+2\lambda\gamma^2)}\right\},\] with $s^*(\lambda) = \frac{\gamma\sqrt{1-{\rho*}^2}}{\rho^* + \gamma\sqrt{1-{\rho^*}^2}}$. In particular, $s^*$ decreases with $\lambda$ and increases with the distance $\Delta$ between the conditions, and $s^*(\lambda)=0$ (no update is worth making) exactly when $\Delta^2\leq 2\lambda d\gamma^4$.
\end{lemma}
\begin{proof}
    Let $r(t):= \sqrt{t^2\gamma^2+(1-t)^2}$ for flow time $t$. Renoising with strength $s$ lands at flow time $1-s$, so $\rho(s)=\frac{(1-s)\gamma}{r(1-s)}$. 
    
    We begin by pointing out that $\rho$ is a bijection. Specifically, we have 
    \[\rho(s)^2 = \frac{(1-s)^2\gamma^2}{(1-s)^2\gamma^2 + s^2} = \frac{1}{1+(\frac{s}{(1-s)\gamma})^2},\] and $\frac{s}{(1-s)\gamma}$ increases strictly from $0$ to $\infty$ on $[0,1)$, so $\rho$ decreases strictly from $\rho(0)=1$ to $\rho(1)=0$. 
    
    Solving $\rho^2((1-s)^2\gamma^2+s^2)=(1-s)^2\gamma^2$ for $s$, we have
    \begin{align*} & s^2p^2=(1-s)^2\gamma^2(1-\rho^2)\\
    &\iff \frac{s}{1-s}=\frac{\gamma\sqrt{1-\rho^2}}{\rho}\\
    &\iff s=\frac{\gamma\sqrt{1-\rho^2}}{\rho+\gamma\sqrt{1-\rho^2}}.
    \end{align*}
The target path at flow time $t$ is $x_t=tX_1+(1-t)X_0$ with $X_1=b+\gamma\xi$ and $\xi$ and $X_0\sim \cN(0,I)$ independent, so $x_t\sim \cN(tb, r(t)^2I)$. The pair $(\xi,X_0)$ is jointly Gaussian with $x_t$, so Gaussian conditioning gives $\E[\xi|x_t=x] = \frac{t\gamma}{r(t)^2}(x-tb)$ with $\E[X_0|x_t=x] = \frac{1-t}{r(t)^2}(x-tb)$, and each is $\mathrm{Cov}(\cdot,x_t)\mathrm{Cov}(x_t)^{-1}(x-\E x_t)$, so the marginal velocity is
\begin{align*}
    v(x,t,c')&=\E[X_1-X_0|x_t=x]\\
    &= b+\frac{t\gamma^2-(1-t)}{r(t)^2}(x-tb) \\
    &= b+\frac{r'(t)}{r(t)}(x-tb),
\end{align*} by using $X_1-X_0=b+\gamma\xi-X_0$ and $r'(t)=\frac{t\gamma^2-(1-t)}{r(t)}$. Notably, the ODE $\dot x_t = b+\frac{r'(t)}{r(t)}(x_t - tb)$ started at flow time $t_0$ is solved by $x_t = tb+\frac{r(t)}{r(t_0)}(x_{t_0} - t_0 b)$, as differentiating the right side in $t$ shows. At $t=1$, using $r(1)=\gamma$ and $t_0=1-s$, we have $\Phi_{1-s\to 1}^{c'}(y)=b+\frac{\gamma}{r(1-s)}(y-(1-s)b)$.

Now, let $X=a+\gamma\xi$ and $Y=(1-s)X+s\epsilon$ with $\xi',\epsilon\sim \cN(0,I)$ independently. Then, we have that
\begin{align*}
    X' &= b+\frac{\gamma}{r(1-s)}((1-s)a+(1-s)\gamma\xi'+ s\epsilon - (1-s)b) \\
    &= b+\rho(a-b)+\rho\gamma\xi'+\omega\epsilon,
\end{align*} where $\omega:=\frac{\gamma s}{r(1-s)}$. Note here that $\omega^2 = \frac{\gamma^2 s^2}{r(1-s)^2} = \gamma^2(1-\rho^2)$, since $\frac{s^2}{r(1-s)^2} = 1-(1-s)^2\gamma^2/r(1-s)^2$.

Then, $X'$ is Gaussian with $\E X' = b+\rho(a-b)$ with $\mathrm{Cov}(X')=(\rho^2 \gamma^2+\omega^2)I=(\rho^2 \gamma^2 + \gamma^2(1-\rho^2))I = \gamma^2 I$. Here, the covariance adds the independent contributions of $\gamma'$ and $\epsilon$, and then uses $\omega^2 = \gamma^2(1-\rho^2)$. Therefore, 
\begin{align*}
    \cA(s) &= D_{\rm KL}(\cN(b+\rho(a-b),\gamma^2 I) \| \cN(b,\gamma^2 I)) \\
    &= \frac{\|\rho(a-b)\|^2}{2\gamma^2} = \frac{\Delta^2\rho^2}{2\gamma^2},
\end{align*}by the closed form of the KL divergence between Gaussians with equal covariance.

Then, using $X=a+\gamma\xi'$, we have 
\begin{align*}
    \E\|X'-X\|^2 &= \E \| (1-\rho)(b-a) - (1-\rho)\gamma\xi' + \omega\epsilon \|^2 \\
    &= (1-\rho)^2\Delta^2 + (1-\rho)^2\gamma^2 d + \omega^2 d \\
    &= (\Delta^2 + d\gamma^2)(1-\rho)^2 + d\gamma^2(1-\rho^2),
\end{align*} where we used independence, the fact that $\epsilon$ has mean $0$, and $\E\|\xi'\|^2 = \E\|\epsilon\|^2=d$, and $\omega^2 = \gamma^2(1-\rho^2)$.

Then, as a function of $\rho\in[0,1]$, we have that
\begin{equation}
    J_\lambda = \frac{\Delta^2\rho^2}{2\gamma^2} + \lambda\left((\Delta^2+d\gamma^2)(1-\rho)^2+d\gamma^2(1-\rho^2)\right)
\end{equation} with \begin{equation}
    \frac{\mathrm dJ_\lambda}{\mathrm d\rho} = \frac{\Delta^2\rho}{\gamma^2} - 2\lambda(\Delta^2+d\gamma^2)(1-\rho) - 2\lambda d \gamma^2 \rho = \rho\left(\frac{\Delta^2}{\gamma^2}+2\lambda\Delta^2 \right) - 2\lambda(\Delta^2+d\gamma^2),
\end{equation}
    and \begin{equation}
        \frac{\mathrm d^2 J_\lambda}{\mathrm d\rho^2} = \frac{\Delta^2}{\gamma^2} + 2\lambda\Delta^2 > 0,
    \end{equation}
    so we have that $J_\lambda$ is strictly convex and its derivative vanishes at \[\rho^\circ = \frac{2\lambda(\Delta^2+d\gamma^2)}{\Delta^2/\gamma^2+2\lambda\Delta^2} = \frac{2\lambda\gamma^2(\Delta^2+d\gamma^2)}{\Delta^2(1+2\lambda\gamma^2)} \geq 0.\] Now, since a strictly convex function on $[0,1]$  is minimized at the projection of its stationary point, we have that $\rho^* = \min\{1,\rho^\circ\}$. Since $\rho$ is a strictly decreasing bijection, $s^*$ is obtained by inverting it.
    
    Finally, writing $\rho^\circ = \frac{2\lambda\gamma^2}{1+2\lambda\gamma^2}(1+\frac{d\gamma^2}{\Delta^2})$, the first factor increases in $\lambda$ and the second decreases in $\Delta$, so $\rho^*$ increases in $\lambda$ and decreases in $\Delta$. Since $s$ is a decreasing function of $\rho$, we have that $s^*$ decreases in $\lambda$ and increases in $\Delta$. Finally, this gives that $\rho^\circ \geq 1$ if and only if $2\lambda\gamma^2(\Delta^2+d\gamma^2)\geq \Delta^2(1+2\lambda\gamma^2)$, which is true if and only if $2\lambda d\gamma^4 \geq \Delta^2$. So, $\rho^*=1$ (and hence $s^*=0$) exactly when $\Delta^2\leq 2\lambda d\gamma^4$, which completes the proof.\qedhere
\end{proof}

\begin{remark} In Lemma \ref{lemma: structure rules}, each $\lambda$ picks the point of the tradeoff frontier $\{(\mathcal F(s), \mathcal A(s)\}$ at which the frontier's slope is $\frac{\mathrm d\mathcal A}{\mathrm d\mathcal F}=-\lambda$ (wherever the frontier is differentiable and convex). The point of maximum curvature on the frontier is therefore $s^*(\lambda^*)$ for the value $\lambda^*=-\frac{\mathrm d\mathcal A}{\mathrm d\mathcal F}$. In the Gaussian case, both coordinates are explicit in $\rho$, and so we can compute all of the above in closed form (after an appropriate scaling of the axes).\end{remark}

\section{An Optimal Transport View of the Renoise-Denoise Framework}
\label{app: ot}
Renoise-denoise always routes through an intermediate noise level. In this section, we ask the following question: if we wish to sample from a new distribution $c'$ (without concern for the faithfulness to the original sample), is the renoise-denoise detour worth taking? Specifically, if the conditions are very close to each other, generating a sample from scratch might not be as efficient as using a light renoise-denoise. In this section, we compare the cost of moving directly between conditionals with the cost of going through noise, and give the first-order picture of small updates.

\begin{figure}[hbt!]
    \centering
    \includegraphics[width=0.7\linewidth]{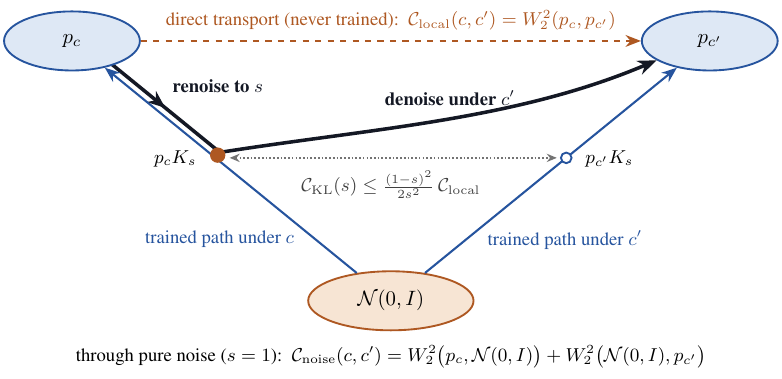}
 \caption{\textbf{Three routes from $p_c$ to $p_{c'}$.} The pretrained model provides the two blue paths, which carry $\mathcal{N}(0,I)$ to each conditional. The direct route (dashed) is the optimal transport between the conditionals, at cost $\mathcal{C}_{\mathrm{local}}(c,c')$, but the model was never trained on it. A route through pure noise, such as regeneration ($s=1$), pays $\mathcal{C}_{\mathrm{noise}}(c,c')$, which we bound from below however close $c$ and $c'$ are. Renoise-denoise (black) turns back at noise level $s$. Renoising moves the law of the source back along the path under $c$ to $p_cK_s$, and denoising then applies the trained flow of $c'$, which expects the law $p_{c'}K_s$. The two paths meet at the noise, so the gap between them, $\mathcal{C}_{\mathrm{KL}}(s)=D_{\mathrm{KL}}(p_cK_s\,\|\,p_{c'}K_s)$, is nonincreasing in $s$ and vanishes at $s=1$, and it is at most $\frac{(1-s)^2}{2s^2}\,\mathcal{C}_{\mathrm{local}}(c,c')$. Under an exact model this gap is the accuracy error of the output, so the closer the two conditionals are, the less noise suffices.}
  \label{fig:routes}
\end{figure}

\subsection{Wasserstein Geometry of Conditional Generation}
$W_2$ reflects the geometry of the sample space, since it measures how far mass must move, which is what faithfulness is about. In general, TV-distance and Hellinger distance saturate for distributions with nearly disjoint supports and do not account for how far apart those supports are. In our setting, ideally the map $c\mapsto p_c$ should be metrically regular in $W_2$: in other words, there should exist $\kappa>0$ such that a condition $c'$ whose output law is close to a target is also close to the set of conditions that realize it, so $\mathrm{dist}(c',\Psi^{-1}(\mu))\leq \kappa W_2(\Psi(c'),\mu)$ with $\Psi(c):=p_c$. We formalize the forward direction of this below:
 \begin{definition} For conditions $c,c'$, the shared-noise coupling $\gamma_{c,c'}^{\mathrm{SN}}$ is the joint law of $(G_\theta(z,c),\, G_\theta(z,c'))$ with $z\sim \cN(0,I)$, and its marginals are $p_c$ and $p_{c'}$.
 \end{definition}
\begin{lemma} If $|G_\theta(z,c)-G_\theta(z,c')|\le L_G|\delta e_{c\to c'}|$ for all $z$, then $W_2(p_c,p_{c'})\le L_G|\delta e_{c\to c'}|$. \label{lemma: shared noise coupling bound}
\end{lemma}
\begin{proof}
Let $X=G_\theta(z,c)$ and $X'=G_\theta(z,c')$ with the same $\cN(0,I)$. Then, $(X,X')$ is a coupling of $p_c$ and $p_{c'}$. Then, 
\begin{align*}
    W_2^2(p_c,p_{c'}) &= \inf_{\pi\in\Pi(p_c,p_{c'})} \E_\pi\|X-X'\|^2 \\
    &\leq \E_z \| G_\theta(z,c) - G_\theta(z,c')\|^2 \\
    &\leq \E_z [L_G^2\| \delta e_{c\to c'}\|^2] = L_G^2\|\delta e_{c\to c'}\|^2,
\end{align*}
where the first line is the definition of $W_2$-distance, the second evaluates the infimum at the shared-noise coupling, and the third applies the Lipschitz assumption pointwise in $z$ and then takes the expectation of a constant. Taking square roots gives the second claim.\qedhere
\end{proof}

We now define the transport costs below.
\begin{definition}
    [Transport costs] For conditions $c,c'$, we have that $\mathcal C_{\rm local}(c,c'):= W_2^2(p_c, p_{c'})$ and $\cC_{\rm noise}(c,c'):= W_2^2(p_c,\cN(0,I)) +W_2^2(\cN(0,I),p_{c'})$.
\end{definition}
Here, $\mathcal C_{\rm local}$ is the cost paid by optimal direct transport in sample space. $\cC_{\rm noise}$ is the cost of the route $p_c\gets \cN(0,I)\to p_{c'}$  that any method passing through pure noise (regeneration, inversion followed by regeneration, control at full noise) must pay.

\begin{lemma}
    [Gelbrich lower bound] For any $\mu$ with mean $m$ and covariance $\Sigma$, we have that
    \[W_2^2(\mu,\cN(0,I)) \geq g(\mu):= \|m\|^2+\mathrm{tr}\,(\Sigma + I - 2\Sigma^{1/2}),\] so $\cC_{\rm noise}(c,c')\geq g(p_c) + g(p_{c'})$, independently of how close $c$ and $c'$ are.
\end{lemma}
\begin{proof}
    Gelbrich's inequality states that for any $\mu,\nu$ with means $m_\mu, m_\nu$ and covariances $\Sigma_\mu,\Sigma_\nu$ that
    \[W_2^2(\mu,\nu)\geq\|m_\mu -m_\nu\|^2+\mathrm{tr}\,(\Sigma_\mu+\Sigma_\nu- 2(\Sigma_\mu^{1/2}\Sigma_\nu\Sigma_\mu^{1/2}))\] with equality when both are Gaussian. Setting $\nu=\cN(0,I)$, so $m_\nu=0$ and $\Sigma_\nu=I$, we have
    \begin{align*}
        W_2^2(\mu,\cN(0,I))&\geq \|m\|^2+\mathrm{tr}\,(\Sigma+I-2(\Sigma^{1/2}I\Sigma^{1/2})^{1/2}) \\
        &= \|m\|^2 + \mathrm{tr}\,(\Sigma+ I-2\Sigma^{1/2}) = g(\mu),
    \end{align*} so the second line uses $(\Sigma^{1/2}\Sigma^{1/2})^{1/2} = \Sigma^{1/2}$ for PSD $\Sigma$. Applying this to $p_c$ and $p_{c'}$ and adding, using the symmetry $W_2(\mathcal N(0,I), p_{c'}) = W_2(p_{c'}, \mathcal N(0,I))$ gives $\cC_{\rm noise}(c,c')\geq g(p_c)+g(p_{c'})$.\qedhere
\end{proof}

\begin{lemma}
    [Crossover radius] Suppose $\|G_\theta(z,c) - G_\theta(z,c')\|\leq L_G\|\delta e_{c\to c'}\|$ for all $z$ and all $c'$ near $c$. Then, $\cC_{\rm local}(c,c')\leq \cC_{\rm noise}(c,c')$ whenever \[\|\delta e_{c\to c'}\|\leq R^*(c,c'):= \frac{\sqrt{g(p_c)+ g(p_{c'})}}{L_G}.\]
\end{lemma}
\begin{proof}
    Assume $\|\delta e_{c\to c'}\|\leq R^*(c,c')$. Then, \begin{align*}
    \cC_{\rm local}&= W_2^2(p_c, p_{c'}) \leq L_G^2 \|\delta e_{c\to c'}\|^2 \\
    &\leq L_G^2(R^*(c,c'))^2 \\
    &= g(p_c)+ g(p_{c'}) \leq \cC_{\rm noise}(c,c'),\end{align*} where we used the Assumption on $\|\delta e\|$, the definition of $R^*$, and the Gelbrich lower bound.
\end{proof}

 So, if each coordinate of $p_c$ has variance $\gamma^2_{\rm data}$ and the mean is $0$, then $g(p_c)=d(1-\gamma_{\rm data})^2$, so the radius scales as $R^*\asymp (1-\gamma_{\rm data})\sqrt{2d}/L_G$:  in high dimensions, small updates are far cheaper to make locally than through noise. So, $R^*$ defines a semantic neighborhood in condition space. In particular, the mismatch at strength $s$ is controlled by $(1-s)^2 \cC_{\rm local}/2s^2$, so the smaller $\cC_{\rm local}$ is, the closer to $s=0$ we can stop.

\begin{lemma}
    [Linearized shared-noise transport]  Suppose that for each $z$ the map $e\mapsto G_\theta(z,e)$ is twice continuously differentiable, with Jacobian $J_e(z):= \partial_e G_\theta(z,e)$ and Hessian bounded by $H$ uniformly in $z$. Then, for $\delta e = \mathrm{Enc}(c') - \mathrm{Enc}(c)$, we have 
    \[G_\theta(z,c') - G_\theta(z,c) = J_e(z)\delta e  + r_z(\delta e),\] with $\|r_z(\delta e)\| \leq \frac{H}{2}\|\delta e\|^2$, and hence $W_2(p_c, p_{c'}) \leq \sqrt{\E_z \| J_e(z)\delta e\|^2} + \frac{H}{2}\|\delta e\|^2$.
\end{lemma}
\begin{proof}
    Fix $z$ and let $\gamma(u):= G_\theta(z,e+u\delta e)$ for $u\in[0,1]$, so $\gamma(0)=G_\theta(z,c)$ and $\gamma(1) = G_\theta(z,c')$. Then, Taylor's theorem with integral remainder gives
    \begin{align*}
        \gamma(1)-\gamma(0) &= \gamma'(0) + \int_0^1(1-u) \gamma''(u) \mathrm du = J_e(z)\delta e + \underbrace{\int_0^1 (1-u)\partial_e^2 G_\theta(z,e+u\delta e)[\delta e, \delta e]\mathrm du}_{=: r_z(\delta e)},
    \end{align*} where we used the chain rule, $\gamma'(0)=J_e(z)\delta e$ and $\gamma''(u)=\partial_e^2 G_\theta[\delta e, \delta e]$, and the fact that the remainder satisfies $\|r_z(\delta e)\|\leq \int_0^1(1-u)H\|\delta e\|^2\,\mathrm du = \frac{H}{2}\|\delta e\|^2$ via triangle inequality and the Hessian bound. For the $W_2$-bound, we have
    \begin{align*}
        W_2(p_c, p_{c'}) &\leq \sqrt{\E_z\|G_\theta(z,c') - G_\theta(z,c)\|^2} \\
        &= \sqrt{\E_z\|J_e(z)\delta e + r_z (\delta e)\|^2} \\
        &\leq \sqrt{\E_z \| J_e(z)\delta e\|^2} + \sqrt{\E_z\|r_z(\delta e)\|^2} \\
        &\leq \sqrt{\E_z\|J_e(z)\delta e\|^2} + \frac{H}{2}\|\delta e\|^2,
    \end{align*}
    where we used the shared-noise bound, Minkowski inequality in $L_2$, and the pointwise remainder bound.
\end{proof}

To first order, a small update moves each sample along $J_e(z)\delta e$,  a direction that depends on the sample. To check when the shared-noise coupling is close to the $W_2$-optimal one, we may use Brenier's theorem which gives that the optimal map is the gradient of a convex function, so a sufficient condition is that $z\mapsto J_e(z)\delta e$ composed with $G_\theta(\cdot,c)^{-1}$ is close to a gradient field with positive semidefinite symmetric part.

\end{document}